\documentclass[final,5p,times,twocolumn]{elsarticle}

\usepackage{amssymb}
\usepackage{amsmath}
\usepackage{graphicx}
\usepackage{booktabs}
\usepackage{longtable}
\usepackage{tabularx}
\usepackage{array}
\usepackage{multirow}
\usepackage{enumitem}
\usepackage{etoolbox}

\usepackage[table]{xcolor}
\definecolor{tablehead}{HTML}{C6D5E8}
\definecolor{tableband}{HTML}{EFF3F9}
\definecolor{tablesum}{HTML}{DDE6F1}
\definecolor{tableheadtext}{HTML}{000000}
\definecolor{tableheat}{HTML}{4F81BD}
\newcommand{\studycount}[1]{\cellcolor{tableheat!\number\numexpr 8+2*#1\relax}#1}
\newcommand{\studyheader}{\toprule\rowcolor{tablehead}}
\newcommand{\tableheading}[1]{\textcolor{tableheadtext}{\textbf{#1}}}
\newcommand{\tablepanel}[2]{\rowcolor{tablesum}\multicolumn{#1}{l}{\textbf{\textit{#2}}}}
\newcommand{\tablelayout}{\footnotesize\setlength{\tabcolsep}{3.5pt}\setlength{\extrarowheight}{0.8pt}%
  \renewcommand{\arraystretch}{1.12}\setlength{\aboverulesep}{0pt}\setlength{\belowrulesep}{0pt}%
  \rowcolors{2}{tableband}{}}
\makeatletter
\def\qml@table{table}
\appto\@floatboxreset{\ifx\@captype\qml@table\tablelayout\fi}
\makeatother
\usepackage{lscape}
\usepackage{placeins}

\extrafloats{30}
\usepackage[hidelinks,plainpages=false,pdfpagelabels]{hyperref}
\makeatletter
\newif\ifqmltwocol
\if@twocolumn\qmltwocoltrue\else\qmltwocolfalse\fi
\makeatother

\makeatletter
\def\elsarticleprelims{%
  \begingroup
  \hypersetup{pageanchor=false}%
  \raggedbottom
  \ifelsprelimpagegrabs\relax
    \thispagestyle{empty}%
    \unvbox\elsarticlegrabsbox
    \pagebreak\clearpage
  \fi
  \ifelsprelimpagehl\relax
    \thispagestyle{empty}%
    \unvbox\elsarticlehighlightsbox
    \pagebreak\clearpage
  \fi
  \endgroup
  \setcounter{page}{1}%
}
\makeatother

\newcolumntype{B}[1]{>{\cellpar\bfseries}p{#1}}
\newcommand{\cellpar}{\raggedright\arraybackslash}
\newcolumntype{Y}{>{\cellpar}X}
\newcolumntype{Z}{>{\cellpar\bfseries}X}
\newcolumntype{P}[1]{>{\cellpar}p{#1}}
\newcolumntype{C}[1]{>{\centering\arraybackslash}p{#1}}

\newcommand{\tuple}{\ensuremath{(P,E,L,T,D,X)}}

\newcommand{\Ncore}{101}
\newcommand{\Nfull}{83}
\newcommand{\Nabs}{18}

\newcommand{\Nreports}{111}
\newcommand{\Nsep}{10}

\newcommand{\NPK}{14}
\newcommand{\NPV}{47}
\newcommand{\NPF}{20}
\newcommand{\NPC}{12}
\newcommand{\NPG}{seven}
\newcommand{\NPO}{one}

\newcommand{\NKrepl}{five}
\newcommand{\NKrb}{one}
\newcommand{\NKrc}{four}

\newcommand{\NVfull}{41}

\newcommand{\NVrepl}{19}
\newcommand{\NVrb}{10}
\newcommand{\NVrc}{three}
\newcommand{\NVrm}{six}

\newcommand{\NFfull}{18}

\newcommand{\NFrepl}{eight}
\newcommand{\NFrb}{five}
\newcommand{\NFrc}{two}

\newcommand{\NChw}{nine}
\newcommand{\NCrepl}{six}

\newcommand{\NCrc}{three}

\newcommand{\NCrw}{two}

\newcommand{\NGrepl}{three}
\newcommand{\NGrb}{two}

\newcommand{\Nhw}{17}
\newcommand{\Nhwann}{10}
\newcommand{\Nhwsc}{six}
\newcommand{\Nhwion}{one}

\newcommand{\Nhwdemo}{two}
\newcommand{\Nhwfull}{13}
\newcommand{\Nhwabs}{four}

\newcommand{\Nsimideal}{29}
\newcommand{\Nsimns}{27}
\newcommand{\Nsimreal}{two}
\newcommand{\Nnx}{12}

\newcommand{\Nrepl}{41}
\newcommand{\Nabl}{17}
\newcommand{\Nother}{21}
\newcommand{\Nnone}{four}
\newcommand{\Nanycmp}{79}
\newcommand{\Ndb}{39}
\newcommand{\Ndc}{19}
\newcommand{\Ndm}{15}
\newcommand{\Ndw}{six}

\newcommand{\Nrb}{19}
\newcommand{\Nrc}{12}
\newcommand{\Nrm}{eight}
\newcommand{\Nrw}{two}
\newcommand{\Nstat}{20}
\newcommand{\Nstatmean}{nine}
\newcommand{\Nstatnone}{54}
\newcommand{\Nreal}{17}
\newcommand{\Ndisj}{14}
\newcommand{\Ncode}{20}
\newcommand{\Nreplstat}{14}
\newcommand{\Nreplstatb}{six}
\newcommand{\Nreplstatc}{six}
\newcommand{\Nreplstatm}{two}

\newcommand{\Nreplstatdisj}{five}
\newcommand{\Nreplstatdisjb}{two}
\newcommand{\Nreplstatdisjc}{three}
\newcommand{\Nallfour}{one}

\newcommand{\NEangle}{43}
\newcommand{\NEqubo}{nine}
\newcommand{\NEreg}{six}
\newcommand{\NEamp}{six}
\newcommand{\NEzz}{five}
\newcommand{\NEtrained}{four}
\newcommand{\NEham}{two}
\newcommand{\NEbasis}{one}

\newcommand{\NEns}{six}

\newcommand{\NEuroSAT}{19}
\newcommand{\Nfusion}{14}

\newcommand{\Nmodms}{31}
\newcommand{\Nmodrgb}{26}
\newcommand{\Nmodhsi}{17}
\newcommand{\Nmodsar}{10}
\newcommand{\Nmodmulti}{10}
\newcommand{\Nmodother}{seven}
\newcommand{\Ncatscene}{43}
\newcommand{\Ncatdense}{33}

\newcommand{\Ncatregress}{five}

\makeatletter
\patchcmd{\fnmark}
  {\comma\fnotenum}
  {\comma\ifnum\fnotenum=1\relax
    \textdagger\else\fnotenum\fi}
  {}{}

\patchcmd{\fntext}
  {\def\thefootnote{\thefnote}}
  {\def\thefootnote{\ifnum\value{fnote}=1\relax
    \textdagger\else\thefnote\fi}}
  {}{}
\makeatother

\begin{document}

\begin{frontmatter}

\title{A Critical Review of Quantum Machine Learning for Remote Sensing: Where Quantum Components Fit and What the Evidence Shows}

\author[inst1]{Md Aminur Hossain\corref{cor1}\fnref{eq1}}
\ead{md.aminurhossain@gmail.com}

\author[inst3]{Rajeev Ranjan Dwivedi\fnref{eq1}}

\author[inst3]{Vinod K. Kurmi}

\author[inst1]{Sanjay K. Singh}

\author[inst2]{Biplab Banerjee}

\affiliation[inst1]{organization={Space Applications Centre, Indian Space Research Organisation},
            city={Ahmedabad},
            country={India}}

\affiliation[inst3]{organization={Department of Data Science and Engineering, Indian Institute of Science Education and Research Bhopal},
            city={Bhopal},
            country={India}}

\affiliation[inst2]{organization={Centre of Studies in Resources Engineering, Indian Institute of Technology Bombay},
            city={Mumbai},
            country={India}}

\cortext[cor1]{Corresponding author}
\fntext[eq1]{These authors contributed equally to this work.}

\begin{abstract}
In remote sensing and Earth observation (EO), classical feature extraction and dimensionality reduction make it difficult to isolate the contribution of quantum machine learning (QML). We review \Ncore\ studies available through November 2026 and identify six families of quantum-executable methods. We classify each study by design philosophy, data encoding, architectural placement, EO task, sensor modality, and execution environment. Of the \Nfull\ studies assessed in full text, \Nrepl\ compare a quantum component with a classical replacement at the same position and on the same inputs. Among these comparisons, \Nrb\ favour the quantum or hybrid model, \Nrw\ favour the classical model, \Nrc\ show comparable results, and \Nrm\ yield mixed results. None establishes quantum advantage under matched information and resource budgets. Of the \Nhw\ studies reporting task results from physical devices, we assessed \Nhwfull\ in full text and \Nhwabs\ from abstracts alone. Quantum annealers account for \Nhwann\ of these studies. At 1,000 shots per evaluation and 10,000 shots per second, the estimated device time for one forward pass over a Sentinel-2 tile is about 50 minutes on a compressed feature grid and 140 days for a per-pixel circuit. Among the \Nfusion\ multisource studies, only one documents direct fusion by a quantum circuit, combining two bands from a single sensor. Under our definition, none documents direct quantum fusion across sensors. We propose a radar--optical flood-mapping benchmark to test whether a quantum circuit improves cross-sensor fusion when a classical operator receives the same features and both are evaluated on geographically held-out events.
\end{abstract}


\end{frontmatter}

\section{Introduction}
\label{sec:intro}

Classical Earth-observation (EO) models already extract spatial and spectral features for mapping, restoration, and multisensor fusion \citep{zhu2017deep,ma2019deep,yuan2020deep,hong2021multimodal}. Quantum machine learning (QML) offers further ways to transform such features, compare observations, or solve a learning problem on a quantum processor \citep{nielsen2010qc,preskill2018nisq,biamonte2017qml,schuld2019hilbert,havlicek2019feature,benedetti2019pqc,cerezo2021vqa}. Because a quantum component on current devices usually operates on a compact classical representation rather than on the observation itself, attributing a performance difference to it requires knowing what information reached the processor and what a classical method achieves with the same information at the same position in the pipeline. Many otherwise promising results leave the second question unresolved.

A cloud-detection study on the Landsat-8 38-Cloud benchmark provides such a comparison \citep{miroszewski2023cloud}. Each superpixel was reduced to a four-dimensional feature representation. A classifier using a four-qubit feature map reached 91.1\% accuracy and a classical kernel on the same features 91.9\%; across twenty training sets the authors could not resolve the difference, so the contribution of the quantum circuit remained undetermined.

The construction of the four-dimensional reduced feature vector is itself a modelling decision. For a hyperspectral pixel, principal-component analysis retains directions of high variance; for an image patch, a pretrained encoder retains patterns learned from other scenes. A circuit receiving a globally pooled scene vector cannot recover spatial information, such as the location of a cloud boundary, that the encoder has discarded. For multisensor fusion, the key question is where the observations first interact. A circuit can process each sensor separately before a classical merge (R1), combine the sensor inputs itself (R2), or act on features already fused classically (R3). Only R2 directly tests quantum fusion. This distinction determines which classical operator should replace the circuit in a controlled comparison (Section~\ref{subsec:fusion}).

\subsection{Contributions}

This review makes five contributions.
\begin{enumerate}[leftmargin=*]
\item \textbf{Historical account.} We trace the field from its early annealing experiments to circuits used for dense prediction, sensor fusion, and self-supervision.
\item \textbf{Design philosophies.} Six design philosophies of quantum-executable methods are distinguished by the computational role assigned to the quantum device; quantum-inspired classical algorithms are treated separately as a contextual branch.
\item \textbf{Six-attribute classification.} We classify each study by design philosophy, encoding, placement, task, modality, and execution environment. For multisource models we also distinguish the level of fusion from the role of the circuit in the merge.
\item \textbf{Resource and control comparisons.} Two comparative analyses make that classification operational. The first holds an EO tile fixed and varies the placement of the circuit, translating each design into circuit calls, shots, and illustrative device-time estimates (Table~\ref{tab:throughput}). The second groups the reported findings by the strongest classical control each study used (Table~\ref{tab:controls}).
\item \textbf{Traceable study-level evidence.} Table~\ref{tab:studies} and the study-level database (supplementary material) link both the technical choices and the evidence assessment to individual sources.
\end{enumerate}

\begin{figure*}[t]
\centering
\includegraphics[width=\linewidth]{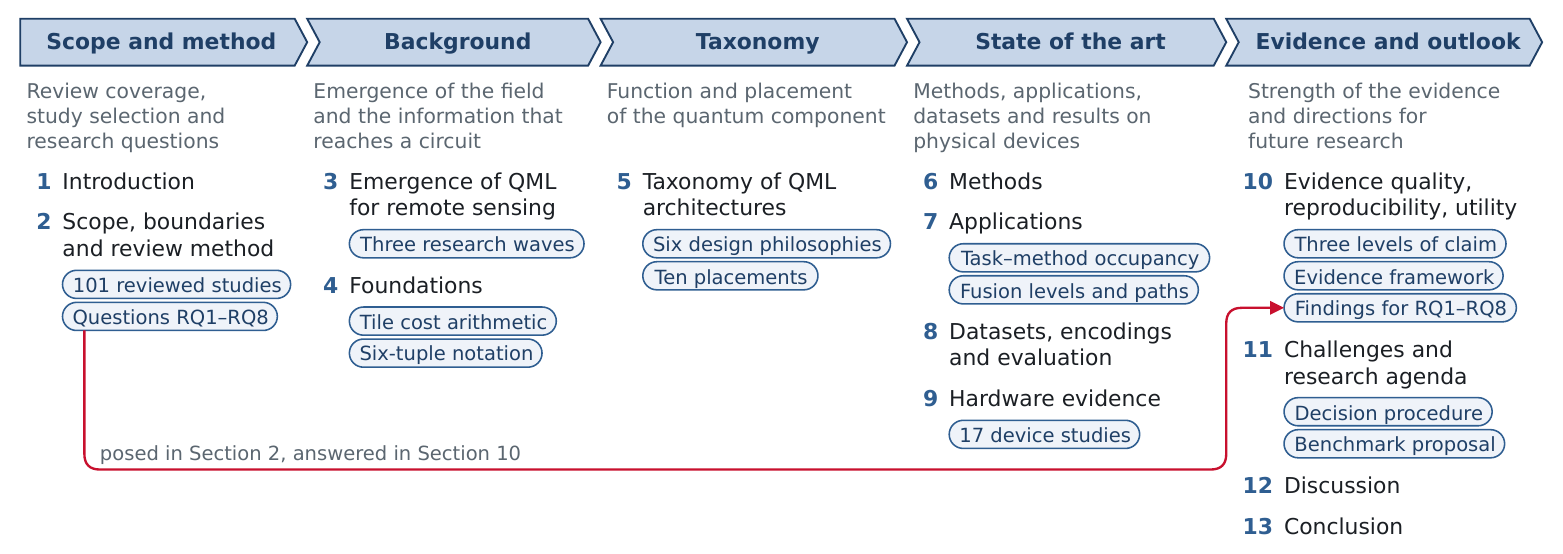}
\caption{Framework of this survey. The thirteen sections form five stages, read from left to right; beneath each stage are its focus, its sections, and the tools each section introduces. The red path links the research questions posed in Section~\ref{sec:scope} to their answers in Section~\ref{sec:evidence}.}
\label{fig:framework}
\end{figure*}

\paragraph{Organisation of this survey} Figure~\ref{fig:framework} shows the organisation: scope, review method, and research questions (Section~\ref{sec:scope}); history and foundations (Sections~\ref{sec:emergence} and~\ref{sec:foundations}); design philosophies and architecture placements (Section~\ref{sec:tree}); methods, applications, datasets, and hardware evidence (Sections~\ref{sec:methods}--\ref{sec:hw}); evidence assessment, replacement tests, and a synthesis by research question (Section~\ref{sec:evidence}); reporting standards, challenges, and the research agenda (Section~\ref{sec:challenges}), including a shared benchmark (Section~\ref{sec:agenda}); and discussion and conclusion (Sections~\ref{sec:discussion} and~\ref{sec:conclusion}).

\section{Scope, boundaries, and review method}
\label{sec:scope}

\subsection{Scope and eligibility criteria}

A method belongs in this survey when it (i) uses satellite, aerial, UAV, or other EO geospatial observations as the primary data, (ii) contains an identifiable quantum-learning, quantum-kernel, quantum-annealing, or other hardware-executable quantum-processing component, and (iii) reports an experiment or a substantive methodological analysis. Journal articles, conference papers, and technically complete preprints are included because the field is moving quickly.

Four neighbouring literatures fall outside the reviewed studies.
\begin{description}[leftmargin=1.2cm,style=nextline]
\item[Quantum sensing without learning.] Gravimetry, magnetometry, and related instruments may eventually supply EO observables, but they are not QML \citep{torta2025space}.
\item[Metaphorical ``quantum'' models.] Algorithms that use the word quantum for attention, fuzzy membership, or dilated convolution without a quantum state, circuit, or annealer are treated as quantum-inspired at most, and only when the authors make the analogy operational.
\item[Generic vision QML without an EO claim.] MNIST-style demonstrations are used as background, not as remote-sensing evidence.
\item[Adjacent problems and data that are not observations of the Earth.] Emergency routing, generic IoT anomaly detection, borehole lithology, laboratory imaging, and tabular environmental records such as river gauges and crop statistics are not remote-sensing observations. Neither are radar echoes of aircraft \citep{martinez2026radar}, RF fingerprints of the satellites themselves \citep{quasar2026}, or forensic hyperspectral scenes \citep{mazur2025annealseg}; these are cited where their design or their result is instructive and are never counted as EO evidence. Satellite sensor planning and bundle adjustment are EO operations and are discussed as an adjacent branch \citep{qsoofield2026,piatkowski2022bundle}.
\end{description}

Quantum-inspired classical algorithms that have been proposed specifically for Earth science and multimodal RS fusion (tensor networks, entangled state-space models, entanglement-style clustering) \citep{otgonbaatar2023tensor,qiemamba2025,zhou2026superpixel} do not meet criterion (ii). They are discussed as a contextual branch outside the quantitative synthesis, because they run on classical hardware and provide no evidence about quantum hardware.

\subsection{Relation to existing reviews}

Earlier reviews established feasibility, bottlenecks, resource requirements, and a first map of EO tasks \citep{zaidenberg2021advantages,miroszewski2023review,otgonbaatar2024review,torta2025space,aburaed2026review,sebastianelli2026review}, and two shorter overviews cover quantum image fusion and quantum annealing for segmentation \citep{miller2024review,delilbasic2024annealing}. Table~\ref{tab:priorreviews} states what each review emphasises and what this article adds. The review of \citet{aburaed2026review} grades the strength of the classical baseline in each study it tabulates; our evidence framework builds on that practice by classifying the type of control. The present review follows each architectural choice through to its evidence: for a given placement, it establishes what the circuit received, how often it ran, and how the result changed when a classical module took its place. Tables~\ref{tab:throughput}, \ref{tab:comparative}, and~\ref{tab:controls} report these properties at the scale of a tile, of an experiment, and of the reviewed literature.

\begin{table*}[t]
\centering
\caption{Which questions earlier reviews addressed and where this survey extends their coverage.}
\label{tab:priorreviews}
\begin{tabularx}{\linewidth}{B{4.1cm}P{5.3cm}Y}
\studyheader
\tableheading{Review} & \tableheading{Principal emphasis} & \tableheading{Extension in this survey} \\
\midrule
\citet{zaidenberg2021advantages}
& Early feasibility and bottlenecks
& Task landscape after 2021, placement, and evidence quality; its EuroSAT experiment is among the reviewed studies. \\
\citet{miroszewski2023review}
& Potential, challenges, kernel behaviour
& Dense prediction, generation, multimodal pretraining, reproducibility. \\
\citet{otgonbaatar2024review}
& Quantum advantage and resources for satellite processing
& Placement-specific controls and a qualitative evidence guide. \\
\citet{torta2025space}
& Selective review of QC for space
& Restriction to learning on EO observations, with sensing kept outside. \\
\citet{aburaed2026review}
& Task-oriented QML for RS
& Architectural placement and same-placement replacement controls; fusion level (where sources meet); device-level hardware assessment; resource and trainability analysis; generative, self-supervised, and regression families. \\
\citet{sebastianelli2026review}
& Broad QML4EO overview and prospects
& Dual philosophy/anatomy map; the placement map refines its early-hybrid, late-hybrid, and fully quantum schemes into placements with matched classical controls; feasibility vs.\ utility vs.\ advantage. \\
\citet{miroszewski2026quovadis}
& Quantum kernel methods for EO, and why results remain inconclusive
& The same critical reading extended beyond kernels to all six design philosophies, with an assessment of control types and with kernel-specific concentration and rank diagnostics in a common evidence framework (Tables~\ref{tab:barriers}, \ref{tab:assessment}); we refer to it for kernel shot, runtime, and energy estimates. \\
\citet{zaman2025survey}, \citet{rodriguezdiaz2025csur}
& General QML surveys
& Domain-specific taxonomy for remote sensing rather than generic QML. \\
\bottomrule
\end{tabularx}
\end{table*}

\subsection{Review design and research questions}

Tasks, datasets, metrics, and circuit resources in this literature are too heterogeneous for effect-size pooling, so no accuracies are aggregated. Instead, each study is characterised on a common set of fields, and the literature is summarised by counts over those fields. The review addresses eight research questions:
\begin{description}[leftmargin=1.2cm,style=nextline]
\item[RQ1] Which design philosophies (what the quantum component is asked to compute) have been applied to remote-sensing data?
\item[RQ2] Which EO tasks, datasets, modalities, and sensors have been studied, and which remain almost empty?
\item[RQ3] How are spatial, spectral, temporal, and polarimetric observations compressed and encoded?
\item[RQ4] Where is the quantum component placed in the hybrid architecture, and how does placement change the scientific claim?
\item[RQ5] What evidence supports utility relative to information- and resource-matched classical alternatives?
\item[RQ6] Which studies use ideal simulation, finite-shot simulation, noise models, annealers, or gate-based hardware?
\item[RQ7] How reproducible are experiments with respect to circuits, splits, seeds, resources, and code?
\item[RQ8] Which directions are most likely to move the field from proof of concept toward realistic EO systems?
\end{description}

\subsection{Literature selection and analysis framework}
\label{sec:selection}

The review covers primary research made available from January 2015 through November 2026. Earlier work on the underlying quantum algorithms \citep{rebentrost2014qsvm,lloyd2014qml,schuld2019hilbert} is cited as background, and the earliest primary EO study is the 2017 annealing work of \citet{boyda2017treecover}. We identified studies through keyword searches and by tracing references in the retrieved papers and earlier reviews (Table~\ref{tab:priorreviews}). We combined terms for quantum learning, kernels, annealing, generative models, and quantum-inspired methods with terms for EO sensors, tasks, and benchmark datasets.

Only English-language publications were considered. Journal articles, conference papers, and technically complete preprints were eligible; stand-alone conference abstracts, posters, patents, theses, and vision papers without an experiment or a substantive methodological analysis were not. A publication was excluded when it had no EO observation as primary data; no quantum-learning, quantum-kernel, or quantum-annealing component; no experiment or methodological analysis; or when it belonged to one of the neighbouring literatures listed in Section~\ref{sec:scope}.

\begin{figure*}[t]
\centering
\includegraphics[width=\linewidth]{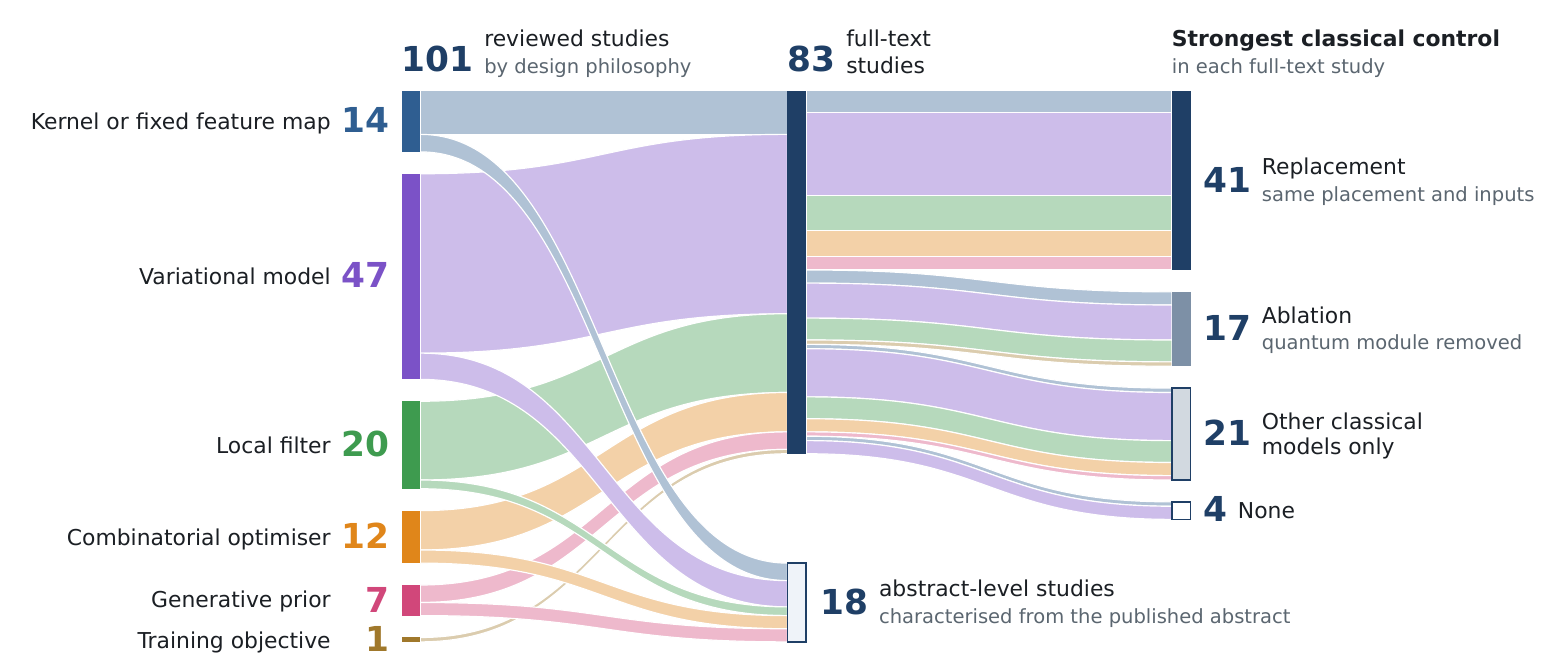}
\caption{Composition of the \Ncore\ reviewed studies. Left: design philosophy (\NPK\ kernel or fixed feature map, \NPV\ variational model, \NPF\ local filter, 12 combinatorial optimiser, 7 generative prior, 1 training objective). Centre: evidence basis (\Nfull\ full-text studies and \Nabs\ abstract-level studies). Right: strongest classical control in each full-text study (\Nrepl\ replacements at the same placement and on the same inputs, \Nabl\ ablations, \Nother\ comparisons with other classical models only, \Nnone\ without a classical comparator). Ribbons keep the colour of the design philosophy, and heights are proportional to the number of studies.}
\label{fig:selection}
\end{figure*}

We applied the same eligibility criteria to all candidate publications. The quantitative synthesis includes \Ncore\ \emph{reviewed studies} of quantum-executable methods reported in \Nreports\ publications. The \Nfull\ \emph{full-text studies} among them support every comparative analysis; the remaining \Nabs\ \emph{abstract-level studies} contribute to the counts of methods, tasks, and hardware use only and are marked with a dagger in Table~\ref{tab:studies}. Three quantum-inspired classical methods are discussed as a contextual branch, and seven items of adjacent literature serve as background; these \Nsep\ entries are listed in the final block of Table~\ref{tab:studies} and are not counted. Earlier reviews, overviews, and position papers were read for context (Table~\ref{tab:priorreviews}); the one that also reports an experiment \citep{zaidenberg2021advantages} is counted among the reviewed studies. Four reviewed studies are co-authored by authors of this review \citep{hossain2026qmc,hossain2026hqunet,hossain2026hqf,hossain2026hqjepa}; they were assessed under the same criteria, and excluding them leaves the hardware counts, the replacement subset, and the conclusions of Section~\ref{sec:evidence} unchanged. Figure~\ref{fig:selection} shows the composition of the reviewed studies.

We classified each study using the fields in \ref{app:fields}. Each record was checked against the full text or published abstract on which it was based. Table~\ref{tab:studies} and the study-level database (supplementary material) give, for every study, the design, inputs, execution, comparison, and available evidence about uncertainty and reproducibility. Logical qubit width, physical qubits after transpilation or embedding, trainable quantum parameters, and repeated circuit instances are kept distinct. An item that the full text does not give is marked \emph{not stated} (\emph{n.s.}), which is a statement about the source. The review uses the primary authors' reported performance measurements; counts over the reviewed studies and illustrative resource estimates were calculated for this review.

We count each study once, grouping preprints, conference papers, and extended articles that report the same study under the most complete version. We record the strongest classical control in each study, in descending order of how closely it isolates the quantum component. A \emph{replacement} substitutes a classical module at the same position with the same inputs. For kernel methods, these inputs are the feature vectors supplied to the kernel after any dimensionality reduction. An \emph{ablation} removes the quantum module. The remaining categories cover comparisons with other classical models only and studies without a classical comparator. A replacement can still differ in capacity. Table~\ref{tab:studies} gives relevant parameter counts where available.

We assign one \emph{direction} per study with a comparator, using the headline metric for the authors' main or best configuration against the strongest control. For accuracy, we generally treat differences of approximately one percentage point or less as comparable. For example, we classify mean accuracies of 94.7 and 93.6 per cent over class pairs as comparable \citep{zaidenberg2021advantages}. We also classify differences within the reported dispersion as comparable. For metrics such as RMSE, PSNR, and FID without dispersion estimates, we use the authors' assessment of similarity. Comparable results therefore include small or unresolved differences and do not establish equivalence.

We classify results as mixed when the reported ranking reverses across datasets, settings, tasks, or headline metrics. For example, on the same features, a quantum classifier achieved lower accuracy than a support vector machine (0.900 vs 0.928) but a larger area under the receiver operating characteristic curve (0.982 vs 0.975) \citep{singh2025hybrid}. A consistent gain is classified as better and a consistent loss as worse. Using the same data to select and evaluate the best-performing configuration may introduce selection bias. Section~\ref{sec:evidence} also reports directions for studies with dispersion estimates or statistical tests. We count test data as disjoint only when separated by geography, time, or sensor. A random holdout of neighbouring pixels does not qualify.

\section{The emergence of QML for remote sensing}
\label{sec:emergence}

\begin{figure*}[t]
\centering
\includegraphics[width=\linewidth]{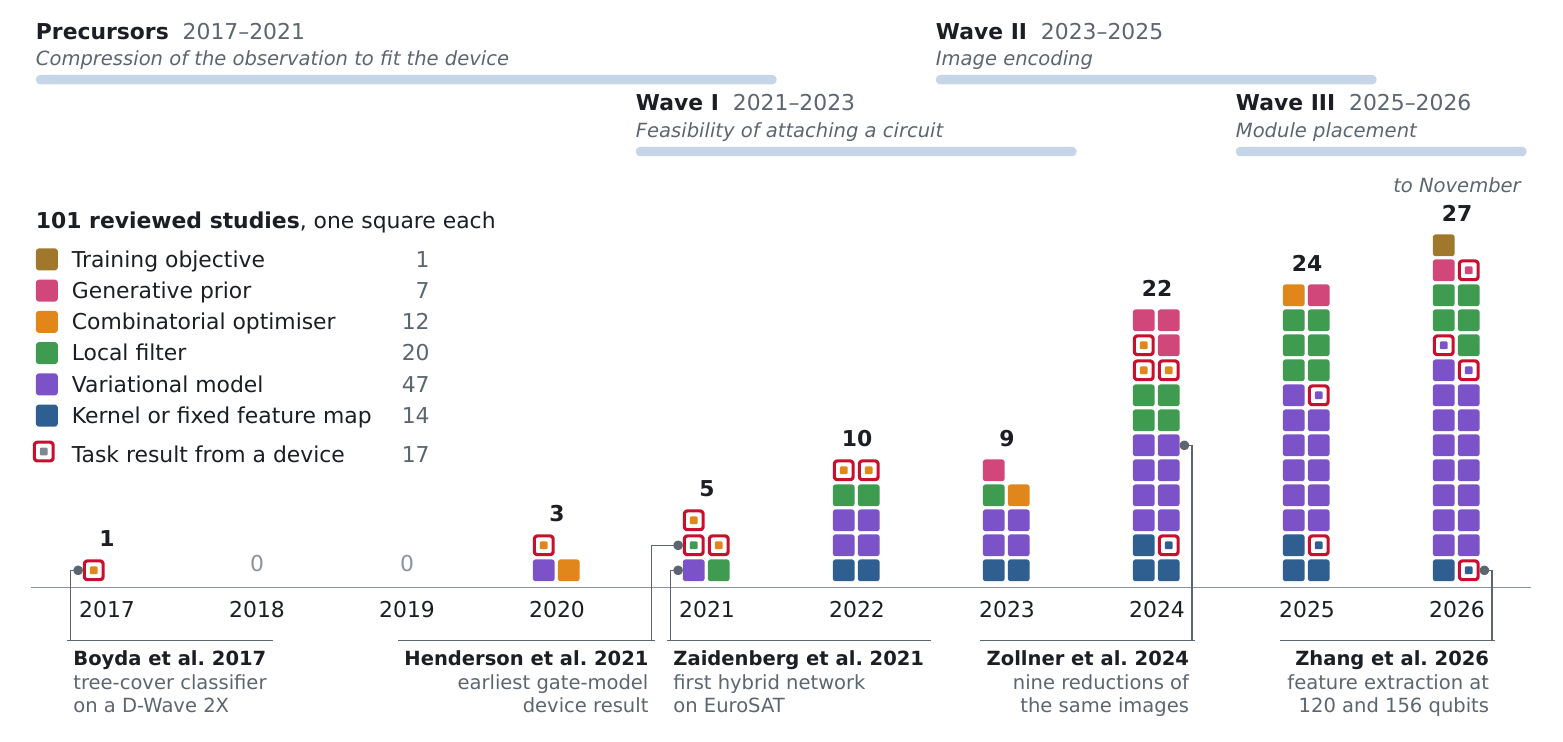}
\caption{The \Ncore\ reviewed studies by year of publication, 2017 to November 2026, one square per study, coloured by design philosophy; a crimson ring marks the \Nhw\ studies that report a task result from a physical device. Bars above the columns give the precursor period and the three waves, whose date ranges share boundary years. Leaders tie five studies named in the text to their squares.}
\label{fig:waves}
\end{figure*}

Figure~\ref{fig:waves} places the reviewed studies by year under the precursor period and the three waves described below.

\subsection{Classical remote-sensing learning and the motivation for quantum machine learning}

Deep networks learn spatial and spectral features that earlier EO systems required to be specified by hand \citep{zhu2017deep,kattenborn2021cnn,ma2019deep,kussul2017deep}. They nevertheless depend on labelled data, must generalise across geographies and sensors, and often have little training data for rare but operationally important classes \citep{yuan2020deep,hong2021multimodal}. These limitations differ from the problems for which kernel and linear-algebra quantum algorithms offer asymptotic speed-ups under strong data-access assumptions \citep{rebentrost2014qsvm,lloyd2014qml,aaronson2015readthefineprint,tang2021dequantizing}, discussed in Section~\ref{subsec:encoding}.

A nearer-term proposal was to modify how a model measures similarity. Quantum feature maps can embed observations in spaces whose inner products can be hard to estimate classically for suitably chosen circuits \citep{schuld2019hilbert,havlicek2019feature,huang2021power,liu2021kernel}. Whether that geometry improves the separation of fields, clouds, or tree species is an empirical question about the data. ESA's QC4EO and QA4EO studies, DLR and $\Phi$-lab programmes, and the IEEE GRSS QUEST technical committee provided opportunities to evaluate such ideas on EO tasks \citep{esa2024qc4eo,esa2024qa4eo,esa2024quest,otgonbaatar2024review}.
\subsection{Precursors (2017--2021): annealers and the first quantum classifiers}

\citet{boyda2017treecover} trained a tree-cover classifier for aerial imagery of California on a D-Wave 2X, with the annealer selecting the voting subset of decision stumps built on texture features and vegetation indices. \citet{cavallaro2020ensemble} brought the same computational model to multispectral image classification, training ensembles of weak SVMs on a D-Wave 2000Q, each on a subset small enough to embed, a strategy that anticipates the coreset arguments of Section~\ref{subsec:anneal}. \citet{delilbasic2021qsvm} then trained an SVM on the larger D-Wave Advantage and set it beside a circuit-based kernel SVM whose results come from a simulator, on a 225-pixel test area. On the gate-model side, \citet{gawron2020multispectral} reported a proof-of-concept quantum neural network for multispectral land-cover classification, and \citet{henderson2021geospatial} ran quanvolutional filters for SAT-4 scene classification on a 25-qubit superconducting processor, the earliest gate-model device result among the reviewed studies. A Markov random field for SAR segmentation was written as an Ising problem for an annealer \citep{otgonbaatar2020sarqa}, and a hybrid network used qubit rotations to represent PolSAR measurements \citep{otgonbaatar2022stokes}.
\subsection{Wave I (2021--2023): classifier-head feasibility}

The first research wave primarily investigated the feasibility of integrating compact quantum classifiers with reduced EO feature representations. \citet{zaidenberg2021advantages} framed advantages and bottlenecks and reported a first hybrid network on EuroSAT. \citet{otgonbaatar2022pqc} trained a parameterised circuit under a 17-qubit budget on thresholded autoencoder features of EuroSAT class pairs. \citet{sebastianelli2022circuit} established circuit-based hybrid CNNs on EuroSAT and showed that the choice of entangling circuit changes the result. Parallel work explored quantum convolution on register-encoded images, fixed circuits as feature extractors and augmenters, and QCNN classifiers on autoencoder features \citep{fan2024tnnls,chalumuri2021qip,chalumuri2022sensors,chang2022qconv}, and a quantum SVM was applied to hyperspectral tree mapping \citep{shaik2022tradeoffs}. By 2023, transfer learning with a quantum head on small-sample scenes \citep{zhang2023transfer,otgonbaatar2023transfer} and the first operationally oriented kernel study, on cloud detection, had appeared \citep{miroszewski2023cloud}. The typical architecture of this wave is a classical compressor followed by a compact quantum decision module.

\subsection{Wave II (2023--2025): encoding, kernels, and hardware-facing optimisation}

The second research wave primarily investigated how the input representation and its encoding affect performance at a fixed circuit budget. One study compared nine reductions of the same images \citep{zollner2024representation}, and multi-channel and superpixel register encodings were designed to keep more of an image inside one circuit \citep{fan2024lcz,fan2025superpixel}. Quantum kernels were applied to clouds, bare soil, solar panels, and later hyperspectral cubes \citep{miroszewski2023cloud,wijata2024soil,rodriguez2024nqk,delilbasic2026kernels}. Annealer-trained support-vector machines grew from binary classifiers to regression, multiclass, and local formulations \citep{pasetto2022qsvr,delilbasic2024qmsvm,delilbasic2024binary,misra2024annealsvm}. Design studies showed that qubit count, circuit depth, software library, and random seed all affect the reported results \citep{sebastianelli2023hyper,papa2024design}. Quanvolution emerged as a local alternative to a global classifier head \citep{sebastianelli2025quanv4eo,henderson2020quanvolution}.

\subsection{Wave III (2025--2026): placement, fusion, dense prediction, generation}

The third research wave primarily investigated the placement of compact quantum modules in architectures for tasks other than single-label classification. Hyperspectral change detection, classification, restoration, and anomaly detection placed quantum components in pixel-level spectral branches, decision modules, and generative cores \citep{lin2024qiegnn,lin2025qgnet,lv2025qscdnet,lin2025hyperking,lin2026had,wang2026queennet}. Segmentation moved the circuit to a U-Net bottleneck, to skip paths, or to a quanvolutional input stage \citep{hossain2026hqunet,hossain2026hqf,qattunet2025,ghosh2025sounder}. Self-supervised and diffusion models used a quantum similarity or a quantum denoiser rather than a classifier \citep{hossain2026hqjepa,defalco2024qldm,mauro2026qcdm}. Multisource fusion, volcanic and fire monitoring, feature extraction on devices with more than a hundred qubits, and a generative change detector trained on trapped ions broadened the range of applications \citep{dixit2026flood,volcanicclouds2026,danish2026hqdl,zhang2026dqfe,sarinsar2026qcbm}, and gate-model devices, named in no reviewed study from 2023 or 2024, returned for inference and feature extraction \citep{siddiqui2025qbn,qucnet2026,rybotycki2025xqml,zhang2026dqfe,gunasekar2026polsar}.

The waves are overlapping shifts of emphasis. Annealing work runs from 2017 to the present; restoration work begins with \citet{lin2023hyperqueen} in Wave~II rather than Wave~III; kernel studies span all three; SAR--optical fusion by per-pixel circuits appeared as early as 2022 \citep{majji2022fusion}. What changes between waves is the predominant experimental question (feasibility of integration, input representation, module placement), not the set of available methods.

\subsection{Remote sensing as a distinctive QML testbed}

Four properties distinguish EO from generic vision benchmarks. First, the observation is often a spectrum or a polarimetric vector attached to a pixel; Hilbert-space feature maps may therefore offer a natural representation of spectral similarity, but only after a justified band reduction. Second, annotation is costly and labels are spatially clustered, so spatial autocorrelation can introduce information leakage when geographically overlapping observations are randomly partitioned into training and test sets. Third, complementary sensors (optical and SAR, HSI and LiDAR, CYGNSS and optical) make fusion a central methodological problem. Fourth, operational applications require calibrated outputs, controlled false-alarm rates, and acceptable runtime in addition to benchmark accuracy.

\section{Foundations of quantum machine learning for remote sensing}
\label{sec:foundations}

\subsection{Information preservation at the classical--quantum interface}
\label{subsec:substrate}

In a high-resolution optical image, the arrangement of shadows, edges, and textures helps distinguish objects. Global spatial pooling can discard location-specific information required for fine-grained spatial inference. Operating on patches or superpixels, or evaluating a circuit on a grid of compressed features, retains part of that local structure \citep{fan2025superpixel,sebastianelli2025quanv4eo,hossain2026hqunet}. A hyperspectral pixel poses the opposite difficulty. Its location is already fixed, but hundreds of contiguous bands describe the material at that location \citep{bioucas2013hsi,campsvalls2014advances}. With one qubit per retained band, the available qubits are exhausted before the spectrum is fully represented. Band selection, principal components, autoencoders, graphs, and band-specific circuits make different compromises about which spectral relationships to keep \citep{otgonbaatar2022coreset,hossain2026qmc,delilbasic2026kernels,wang2026queennet}.

For change detection or crop monitoring, the relationship of interest may extend across acquisition dates. A difference image, two concatenated observations, and an encoded sequence provide the circuit with three different representations of the same temporal history. The reviewed flood, crop, vegetation-index, and urban-change studies mostly use pairs or reduced sequences; few retain a long series at native length \citep{bruzzone2000cd,zhu2017changereview,sun2025qcllnf,xu2024cropland,mahendra2026sprawl}.

Sensor physics is as relevant as array shape. Synthetic aperture radar (SAR) can observe through cloud, but coherent acquisition introduces speckle, and interferometric phase carries information about geometry and deformation \citep{moreira2013sar}. A filter intended to suppress speckle and a detector intended to preserve evidence of change therefore serve different objectives \citep{mauro2024qspeckle,naik2024sar,miller2023saropt,qattunet2025,sarinsar2026qcbm}. Thermal measurements of volcanoes, CYGNSS delay--Doppler maps, and radar sounder traces each impose a distinct measurement geometry on the encoding \citep{graff2023cygnss,volcanicthermal2026,lin2025queen,ghosh2025sounder}.

With two sensors, the placement of the quantum module determines whether their contributions remain separable at the circuit input. Radar backscatter and optical reflectance can be fused at the data level (pixel by pixel), at the feature level (in representations learned by two encoders), or at the decision level (after each stream has produced a decision) \citep{hong2021multimodal}. The reviewed designs include circuits that merge channels and circuits used only to train a representation. Quantum-inspired classical models of the contextual branch also combine modalities, including hyperspectral imagery and LiDAR \citep{majji2022fusion,miller2024qfusion,hossain2026hqjepa,hossain2026hqf,qiemamba2025,dixit2026flood}.

\subsection{Quantum primitives for learning}

A register of $n$ qubits represents a state in a $2^n$-dimensional Hilbert space \citep{schuld2018qmlbook}, although preparing an arbitrary classical vector can cost exponentially many gates in $n$ \citep{aaronson2015readthefineprint}. In hybrid QML a classical feature vector $\mathbf{x}$ is encoded by a unitary feature map $U_{\phi}(\mathbf{x})$:
\begin{equation}
\lvert \psi(\mathbf{x})\rangle = U_{\phi}(\mathbf{x})\lvert 0\rangle^{\otimes n}.
\end{equation}
A trainable circuit $U_{\theta}$ then acts, and an observable $O$ is measured:
\begin{equation}
f_{\theta}(\mathbf{x}) = \langle \psi(\mathbf{x})\rvert U_{\theta}^{\dagger} O U_{\theta}\lvert \psi(\mathbf{x})\rangle.
\label{eq:expectation}
\end{equation}
A classical optimiser updates $\theta$. Gradients may come from parameter-shift evaluations or, in simulation, adjoint differentiation. Gradient-free optimisers use objective evaluations directly \citep{mitarai2018qcl,schuld2019gradients,benedetti2019pqc}. This construction defines a variational quantum circuit.
When $\theta_j$ enters through a single gate $\exp(-\mathrm{i}\theta_j\sigma/2)$ whose generator $\sigma$ is a Pauli operator, the parameter-shift rule gives the exact derivative
\begin{equation}
\frac{\partial f_{\theta}(\mathbf{x})}{\partial\theta_j}=\frac{1}{2}\Bigl[f_{\theta+\frac{\pi}{2}\mathbf{e}_j}(\mathbf{x})-f_{\theta-\frac{\pi}{2}\mathbf{e}_j}(\mathbf{x})\Bigr],
\label{eq:pshift}
\end{equation}
where $\mathbf{e}_j$ is the $j$th unit vector. A gradient over $n_{\theta}$ such parameters therefore costs $2n_{\theta}$ circuit evaluations for every input, each estimated from $S$ shots.

Quantum kernels do not train a complete quantum classifier. For a pure-state fidelity kernel, similarity is estimated from state overlap,
\begin{equation}
k(\mathbf{x},\mathbf{x}') = \left|\langle \psi(\mathbf{x})\mid\psi(\mathbf{x}')\rangle\right|^2,
\label{eq:overlap}
\end{equation}
and a classical SVM or kernel machine uses the resulting matrix \citep{schuld2019hilbert,havlicek2019feature,hubregtsen2022kernel}.
A projected kernel replaces the global overlap by a classical comparison of the one-qubit reduced states $\rho_q(\mathbf{x})=\mathrm{Tr}_{j\neq q}\lvert\psi(\mathbf{x})\rangle\langle\psi(\mathbf{x})\rvert$ \citep{huang2021power},
\begin{equation}
k_{\mathrm{proj}}(\mathbf{x},\mathbf{x}')=\exp\Bigl(-\gamma\sum_{q=1}^{n}\bigl\lVert\rho_q(\mathbf{x})-\rho_q(\mathbf{x}')\bigr\rVert_{\mathrm{F}}^{2}\Bigr),
\label{eq:projected}
\end{equation}
with bandwidth $\gamma>0$ and Frobenius norm $\lVert\cdot\rVert_{\mathrm{F}}$. Each sample is then measured separately, and the pairwise comparisons are computed classically. Annealing methods instead map a learning objective to a QUBO and sample low-energy assignments on a quantum annealer \citep{kadowaki1998qa,delilbasic2024qmsvm}. Generative models sample bitstrings from a parameterised distribution (Born machines, quantum GANs) \citep{benedetti2019born,lloyd2018qgan,zoufal2019qgan}. Self-supervised hybrids use overlap as a loss rather than as a kernel matrix.

These primitives differ in training burden, shot complexity, and the appropriate classical comparator; a ranking by accuracy on incommensurable tasks is therefore not meaningful.

\subsection{Encoding as the classical--quantum interface}
\label{subsec:encoding}

A Sentinel-2 patch may contain tens of thousands of reflectance values. The subset accessible to a circuit depends on the encoding, the available width and depth, and the cost of state preparation. Common maps include basis encoding, angle encoding, amplitude encoding, IQP-style feature maps, and data re-uploading \citep{schuld2021encoding,perezsalinas2020reuploading,larose2020robust}. Re-uploading re-injects features between trainable layers, increasing expressibility at the cost of depth \citep{sim2019expressibility,abbas2021power}. Register encodings of the FRQI family place a whole downscaled image, or its superpixels, in one circuit by entangling a position register with intensity rotations \citep{le2011frqi,zhang2013neqr,fan2024tnnls,fan2025superpixel}; patch-wise, channel-wise, and Hamiltonian strategies are listed in Table~\ref{tab:encoding}.
For a feature vector $\mathbf{x}\in\mathbb{R}^{d}$, the two maps used most often are
\begin{equation}
\begin{aligned}
\lvert\psi_{\mathrm{ang}}(\mathbf{x})\rangle &= \bigotimes_{j=1}^{d}\Bigl(\cos\tfrac{x_j}{2}\lvert 0\rangle+\sin\tfrac{x_j}{2}\lvert 1\rangle\Bigr),\\
\lvert\psi_{\mathrm{amp}}(\mathbf{x})\rangle &= \frac{1}{\lVert\mathbf{x}\rVert_2}\sum_{j=1}^{d}x_j\,\lvert j-1\rangle,
\end{aligned}
\label{eq:encodings}
\end{equation}
on $n=d$ and $n=\lceil\log_2 d\rceil$ qubits, respectively. Amplitude encoding requires $\mathbf{x}\ne\mathbf{0}$. If $d<2^n$, the vector is zero-padded to length $2^n$ before normalisation. The angle map applies $R_Y(x_j)$ to qubit $j$ after the features are rescaled to a chosen rotation range, and $\lvert j-1\rangle$ is a computational basis state.

Two costs are routinely conflated: circuit width and state-preparation complexity. In its parallel form, angle encoding requires a circuit width equal to the number of encoded features, $n=d$, with a single layer of rotations. This form is a design choice: sequential rotations and data re-uploading load the same scalars into a narrower register at the cost of greater circuit depth \citep{perezsalinas2020reuploading}, so every qubit figure quoted for angle encoding below refers to the parallel variant. Amplitude encoding requires only $n=\lceil\log_2 d\rceil$ qubits, but exact preparation of an arbitrary $n$-qubit state requires $\mathcal{O}(2^n)$ CNOT gates in the worst case \citep{shende2006synthesis}, a gate count linear in the number of loaded values. Gate count is not depth: parallelisation depends on the synthesis method and device connectivity, so a synthesis bound and a reported depth are not directly comparable. The exponential compression applies to register width, not to state-preparation cost. Quantum random-access memory would amortise loading across many queries \citep{giovannetti2008qram}, and the asymptotic speed-ups claimed for kernel and linear-algebra primitives assume access of that kind \citep{aaronson2015readthefineprint,tang2021dequantizing}; no device used in the reviewed studies provides it.

A worked example indicates the scale. After resampling the bands to a common grid, a $64\times64\times13$ Sentinel-2 patch holds $53{,}248$ scalars. Amplitude-encoding it needs $n=\lceil\log_2 53{,}248\rceil=16$ qubits and, absent exploitable structure, a generic state-preparation cost of order $2^{16}$ gates. Angle-encoding the same patch in parallel form needs $53{,}248$ qubits; loading it sequentially instead trades that width for a proportional depth that is equally beyond current devices. These costs motivate band selection, local windows, and learned encoders, each of which makes a different part of the original image accessible to the circuit.

Polarimetric SAR offers a physically motivated encoding. \citet{otgonbaatar2022stokes} used normalised Stokes parameters to set qubit rotations, drawing on the correspondence between a fully polarised wave and a pure qubit state. Normalisation is relevant to other sensor data as well. Two spectra that differ only in brightness map to the same amplitude-encoded state; if brightness or absolute radar backscatter helps separate classes, the original norm must be supplied as an additional input. Angle encoding raises the same question in a different form, since the rotation range fixes how the dynamic range of a band is mapped onto the circle.

No encoding is universally superior; the relevant criteria are which information about the observation survives the map and whether a classical module receiving the same information can match the quantum one. Table~\ref{tab:encoding} summarises the strategies used in EO experiments, which a single study may combine. In the six-tuple, each study is assigned one primary encoding $E$: among the \Nfull\ full-text studies, \NEangle\ use angle or rotation encoding, \NEqubo\ a QUBO or Ising embedding, \NEreg\ a register encoding of the FRQI family, \NEamp\ amplitude encoding, \NEzz\ a ZZ-type feature map, \NEtrained\ a trained or re-uploading feature map, \NEham\ Hamiltonian evolution, and \NEbasis\ basis encoding; one generative model loads no data, and \NEns\ studies do not state how the data enter the circuit.

\begin{table*}[t]
\centering
\caption{Classical--quantum data representation and processing strategies in remote sensing, grouped by design dimension. The strategies are not mutually exclusive: a quanvolutional filter, for example, may combine angle encoding, data re-uploading, and channel-wise processing. Qubit cost and circuit cost differ.}
\label{tab:encoding}
\rowcolors{2}{}{}
\begin{tabularx}{\linewidth}{P{1.75cm}B{2.8cm}P{4.0cm}P{3.0cm}Y}
\studyheader
\tableheading{Dimension} & \tableheading{Strategy} & \tableheading{Typical resource trade-off} & \tableheading{What it preserves} & \tableheading{Characteristic EO uses} \\
\midrule
\rowcolor{tableband}State encoding & Angle / rotation & One (or a few) qubits per feature; shallow & Selected scalars, not images & Most hybrids: classifier layers, quanvolution filters, bottlenecks \citep{sebastianelli2022circuit,qucnet2026,hossain2026hqunet} \\
\rowcolor{tableband} & Amplitude & $n$ qubits for $2^n$ amplitudes; deep preparation & Normalised vectors after reduction & Classifiers and change detectors on reduced features \citep{rybotycki2025xqml,priyanka2024hsi,xu2024cropland} \\
\rowcolor{tableband} & Basis & One qubit per binary feature & Thresholded features only & Energy-based classifier on autoencoder bits \citep{otgonbaatar2022pqc} \\
\rowcolor{tableband} & Register (FRQI, NEQR, multi-channel, superpixel) & $\log_2 N$ position qubits plus intensity or feature qubits; multi-controlled rotations & Whole downscaled image, or its superpixels, in one circuit & Quantum convolution on $8\times8$ images \citep{le2011frqi,zhang2013neqr,fan2024tnnls,fan2024lcz,fan2025superpixel,wang2026queennet} \\
Feature-map construction & IQP / ZZ & Polynomial feature interactions; concentration risk & Pairwise products of features & Projected kernels and small classifier layers \citep{havlicek2019feature,wijata2024soil,volcanicclouds2026} \\
 & Parameterised / trained & Small $n$; rotation and entangling layers tuned by kernel-target alignment or end to end & Task-adapted similarity on a few components & Cloud-detection kernels, neural quantum kernels \citep{miroszewski2023cloud,rodriguez2024nqk} \\
 & Hamiltonian / data-dependent & Sample-specific dynamics after reduction & Features set by the evolution & Feature extraction on devices; projected features \citep{zhang2026dqfe,gupta2025potential} \\
\rowcolor{tableband}Repeated encoding & Data re-uploading & Small $n$, extra depth & Repeated injection of the same features & Compact classifiers and kernel embeddings \citep{perezsalinas2020reuploading,rodriguez2024nqk,otgonbaatar2023transfer} \\
Spatial processing & Patch / quanvolution & Many circuit calls, few qubits & Local spatial context & Scene classification, SAR filtering and recognition \citep{sebastianelli2025quanv4eo,mauro2024qspeckle,naik2024sar} \\
\rowcolor{tableband}Feature organisation & Channel-wise / data-aware & One small circuit per band or statistic & Band heterogeneity & QMC-Net \citep{hossain2026qmc} \\
Optimisation formulation & QUBO / Ising embedding & Logical variables minor-embedded on the annealer graph & The optimisation problem, not the data & Annealer-trained SVMs, boosting, regression \citep{boyda2017treecover,delilbasic2024qmsvm,pasetto2022qsvr} \\
\bottomrule
\end{tabularx}
\end{table*}

\subsection{Resource arithmetic: shots, circuit calls, and tile-level processing requirements}
\label{subsec:resources}

For a common cost unit and a specified workload, the following accounting groups the principal costs:
\begin{equation}
C_{\mathrm{total}} = C_{\mathrm{pre}} + C_{\mathrm{encode}} + C_{\mathrm{circuit}} + C_{\mathrm{measure}} + C_{\mathrm{optimise}},
\label{eq:cost}
\end{equation}
where classical preprocessing includes feature extraction. A frozen backbone still incurs inference cost. For a sampled circuit, the number of measurement settings and the number of input units can dominate device time.

\paragraph{Measurement} For an observable with outcomes in $[-1,1]$ and expectation $f$, the mean $\hat{f}$ of $S$ independent shots has standard error
\begin{equation}
\mathrm{se}(\hat{f})\le\sqrt{\frac{1-f^{2}}{S}}\le\frac{1}{\sqrt{S}},\qquad
\mathrm{se}(\hat{f}_1-\hat{f}_2)\le\sqrt{\frac{2}{S}},
\label{eq:shotnoise}
\end{equation}
with equality in the first bound for a $\pm1$-valued observable; the second holds for two independently estimated means with $S$ shots each. To bound the standard error of the difference by $\delta$ in the worst case, $S\ge 2/\delta^{2}$ shots per mean suffice. For $\delta=0.01$, this gives $20{,}000$ shots per mean. Lower variances reduce the required budget, while a prescribed confidence level or statistical power changes it. Prediction errors also depend on how close the test observations lie to a decision boundary. A finite-shot performance curve on fixed test data shows how much of the ideal-simulation result survives sampling. Training adds the shifted evaluations of Equation~\eqref{eq:pshift}. Estimating many observables jointly can change the measurement budget \citep{huang2020shadows}.

\begin{figure*}[t]
\centering
\includegraphics[width=\linewidth]{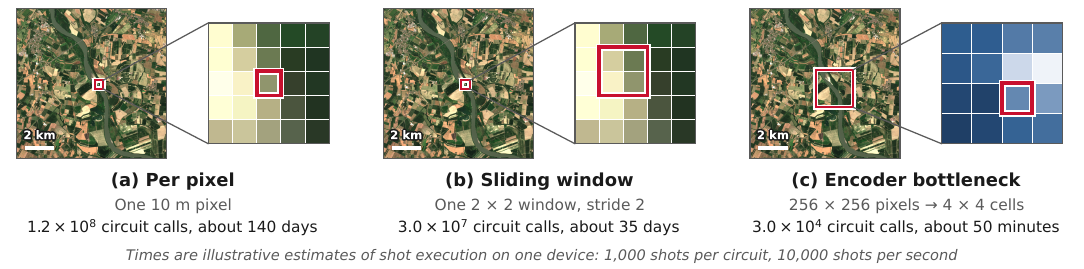}
\caption{Three ways to process the same Sentinel-2 tile, shown on a 10.24\,km true-colour crop of the Po river near Cremona, Italy (Sentinel-2A L2A product, 16 July 2024, on the same tile grid as L1C; contains modified Copernicus Sentinel data 2024). In each inset the outline marks the input to one circuit call. Designs (a) and (b) read image pixels; their insets show the $5\times5$ native 10\,m pixels around the marked location, and the marker on the crop is enlarged for visibility. In (c), a classical encoder compresses a $256\times256$-pixel patch, outlined to scale on the crop, to a $4\times4$ feature grid before it is passed to the circuit; the inset shades each cell by the first principal component of ImageNet-trained ResNet-50 \citep{he2016resnet} features pooled to $4\times4$. Times are rounded, illustrative shot-execution estimates for one pass at 1,000 shots per call and 10,000 shots per second on one device, not measured processing times.}
\label{fig:tile-placement}
\end{figure*}

\begin{table*}[t]
\centering
\caption{Illustrative shot-execution estimates for processing one Sentinel-2 tile; these are not measured processing times. The last row gives the separate, one-off cost of constructing a training kernel.}
\label{tab:throughput}
\begin{tabularx}{\linewidth}{B{1.75cm}P{3.45cm}Y rr}
\studyheader
\tableheading{Device time} & \tableheading{Placement} & \tableheading{Unit of one evaluation} & \tableheading{Circuit calls} & \tableheading{Shots} \\
\midrule
\tablepanel{5}{Inference on one tile} \\
38 years & Pixel-wise kernel & One pixel paired with one of 100 support vectors. & $1.2\times10^{10}$ & $1.2\times10^{13}$ \\
140 days & Per-pixel circuit & One pixel at native 10\,m resolution. & $1.2\times10^{8}$ & $1.2\times10^{11}$ \\
35 days & Local filter & One $2\times2$ window at stride 2. A hardware study used a lookup for windows it could not run. & $3.0\times10^{7}$ & $3.0\times10^{10}$ \\
50 minutes & Bottleneck & One cell in a $4\times4$ latent grid for each $256\times256$ patch. & $3.0\times10^{4}$ & $3.0\times10^{7}$ \\
Zero & Training-only objective & The trained encoder runs classically. & 0 & 0 \\
\tablepanel{5}{Training cost paid before inference} \\
58 days & Kernel construction & One distinct pair among $10^4$ training samples. & $5.0\times10^{7}$ & $5.0\times10^{10}$ \\
\bottomrule
\end{tabularx}
\par\smallskip{\footnotesize\raggedright Estimates assume a $10{,}980\times10{,}980$-pixel L1C tile, 1,000 shots per evaluation, and a sustained 10,000 shots per second on one device; device time scales linearly with shots per evaluation and inversely with the shot rate. Queueing, data transfer, transpilation, and calibration would add to elapsed time.\par}
\end{table*}

\paragraph{Circuit calls} A Sentinel-2 L1C tile has $10{,}980\times10{,}980$ pixels at $10$\,m. A circuit evaluated at every pixel requires over 4,000 times as many calls as one evaluated on the cells of a compressed feature grid (Fig.~\ref{fig:tile-placement}), at the cost of any spatial detail the encoder does not retain (Section~\ref{subsec:substrate}). Table~\ref{tab:throughput} extends the calculation to kernels and training-only objectives. For $N_{\mathrm{u}}$ evaluation units, $G$ measurement settings per unit and $S$ shots per setting, the shot-execution time on one device at rate $R$ is $N_{\mathrm{u}}GS/R$; with $K$ identical devices, ideal load balancing reduces it by a factor of $K$. The resulting device times are illustrative estimates under the stated assumptions, not measured processing times. A tenfold change in $S$ or $R$ shifts every entry tenfold, whereas the ratios between placements, which are set by the number of circuit evaluations, are unchanged: at 100 shots per circuit, or 100,000 shots per second, the per-pixel estimate falls from about 140 to 14 days and the bottleneck estimate from about 50 to 5 minutes. The bottleneck estimate uses $43\times43$ non-overlapping patches, including padded edges, and 16 latent cells per patch. Both estimates assume one measurement setting and one forward pass; differences between placements in circuit depth, measurement settings, or spatial overlap would change their ratio.

For a fidelity-kernel SVM that estimates each overlap on the device, the training Gram matrix needs order $N^2$ pair evaluations for $N$ samples. At inference, each new sample needs one overlap per retained support vector. With 100 support vectors, a pixel-wise cloud mask therefore needs 100 times the evaluations of the per-pixel circuit (Table~\ref{tab:throughput}). An explicit feature map can instead measure each sample once and compute similarities classically. \citet{shaik2022tradeoffs} report 47 and 87 minutes to predict 400 pixels after training on 20 and 50 samples, respectively; the abstract does not state the backend for these timings.

\subsection{Trainability, concentration, and classical simulability}
\label{subsec:trainability}

Different designs are subject to different theoretical limits. A variational classifier can suffer from vanishing gradients, whereas a fixed fidelity kernel, although it has no trainable parameters, can lose contrast between inputs. Table~\ref{tab:barriers} maps the barriers onto the design philosophies of Section~\ref{sec:tree}.

\emph{Barren plateaus.} For circuits expressive enough to approximate a $2$-design over their parameters, the variance of a gradient component for a bounded cost can shrink exponentially with qubit count at random initialisation, $\mathrm{Var}[\partial_\theta \langle O\rangle] \in \mathcal{O}(2^{-n})$, so that resolving the gradient by measurement requires exponentially many shots \citep{mcclean2018barren}. Observable locality is also relevant: global observables induce plateaus even at shallow depth, whereas local cost functions admit gradients that decay only polynomially at $\mathcal{O}(\log n)$ depth, for the ansatz class and initialisation analysed \citep{cerezo2021cost}. Neither result is a guarantee for an arbitrary shallow EO circuit, and neither justifies the converse inference that a shallow local-cost model is free of plateaus; what determines the regime is the symmetry and Lie-algebraic structure of the particular ansatz \citep{holmes2022connecting,ragone2024lie}, and hardware noise induces plateaus of its own \citep{wang2021noiseinduced}. The favourable gradient scaling proved for quantum convolutional networks \citep{pesah2021absence} applies to the specific convolution-and-pooling construction analysed there; it does not transfer automatically to every hybrid described as a QCNN, and in particular not to the non-pooling variants used at EO bottlenecks.

\emph{The classical-simulability constraint.} The structure that guarantees trainability at scale is frequently the same structure that permits efficient classical simulation of the circuit \citep{cerezo2023simulability}; a measurable gradient therefore says little about the cost of reproducing the circuit output classically. Four questions are distinguished here: whether classical simulation is \emph{feasible} (memory); whether it is \emph{efficient}, which also depends on depth, gate structure, numbers of input samples and gradient evaluations, and measurement requirements; whether a \emph{practical} quantum computational advantage is attained at the operating point; and whether an \emph{asymptotic} advantage exists. Three factors affect the cost of classically simulating EO circuits. First, angle encoding followed only by single-qubit rotations, with no entangling gate, prepares a product state, and the expectation of a tensor product of local observables factorises into single-qubit expectations, so simulation is efficient at any width. Second, circuits of up to about seventeen qubits, which covers almost every trained circuit in Table~\ref{tab:studies}, can feasibly be simulated as state vectors on a workstation ($2^{17}$ double-precision complex amplitudes occupy about two megabytes). Most of these experiments ran on classical simulators and cannot demonstrate a practical hardware speed-up. Simulating small instances does not rule out an asymptotic advantage. Third, tensor-network simulation can remain efficient at much greater widths when the circuit admits an efficient contraction. The widest kernel study used this structure to simulate one qubit per spectral band, up to several hundred qubits; its authors note that this simulability undermines a robust advantage from such kernels \citep{delilbasic2026kernels}. At larger device widths, the 48-qubit nearest-neighbour feature circuits of \citet{siddiqui2025qbn} were also simulated classically by their authors, whereas the 120- and 156-qubit Hamiltonian feature extraction of \citet{zhang2026dqfe} was not simulated at full width, although tensor-network simulators have reproduced device experiments of comparable size for short-time dynamics read out through low-weight observables \citep{tindall2024tn}. A claim of asymptotic advantage requires evidence that the cost of the quantum method grows more slowly with problem size than that of the best classical alternative at matched accuracy and data access. For trainable circuits, the claim also requires evidence of trainability at scale.

\emph{Kernel concentration.} Under the conditions identified by \citet{thanasilp2024concentration} (expressive embeddings, high effective feature dimension, global measurements, or noise), fidelity kernel values concentrate exponentially: off-diagonal entries converge to a constant and the Gram matrix approaches $(1-\mu)\mathbf{I} + \mu\mathbf{J}$. Such concentration can lead to memorisation and poor generalisation.
Formally, over pairs of inputs drawn from the data distribution,
\begin{equation}
\mathrm{Var}_{\mathbf{x},\mathbf{x}'}\bigl[k(\mathbf{x},\mathbf{x}')\bigr]\le\beta,\qquad \beta\in\mathcal{O}(b^{-n}),\quad b>1,
\label{eq:concentration}
\end{equation}
so that, by Chebyshev's inequality, an entry departs from the mean $\mu$ by $\delta$ or more with probability at most $\beta/\delta^{2}$. Concentration is a regime, not a property of every fidelity kernel, and the diagnostic is empirical rather than theoretical: the spread of the off-diagonal entries at the operating point.
The cost appears in the shot budget. Without device noise, an entry estimated by the compute--uncompute test from $S$ shots is a binomial proportion with variance $k(1-k)/S$, and Chebyshev's inequality keeps the probability of an error of $\delta$ or more below $\eta$ once
\begin{equation}
S\ge\frac{k(1-k)}{\eta\,\delta^{2}}\sim\frac{1}{\eta}\,2^{(2\alpha_{\delta}-\alpha_{k})n}.
\label{eq:kernelshots}
\end{equation}
The second form assumes $k\sim2^{-\alpha_{k}n}$ and a resolution $\delta\sim2^{-\alpha_{\delta}n}$ set by the spread of the Gram entries, and it grows exponentially whenever $2\alpha_{\delta}>\alpha_{k}$ \citep{miroszewski2024shots,miroszewski2026quovadis}; Haar-random embeddings have $\alpha_{k}=\alpha_{\delta}=1$. Bandwidth control \citep{shaydulin2022bandwidth,delilbasic2026kernels} and kernel-target alignment \citep{hubregtsen2022kernel} are the principal remedies proposed, with the caveat that alignment is itself an estimated quantity and can concentrate along with the kernel. Bandwidth tuning has also been reported to make kernels efficiently simulable classically, because bandwidth-tuned quantum kernels can closely resemble classical kernels \citep{miroszewski2026quovadis,ablan2025bandwidth}; \citet{miroszewski2026quovadis} also note that projected kernels concentrate by a different mechanism: tracing out most of a highly entangled state leaves reduced states close to the maximally mixed state whatever the data. Kernel spectral decay, effective dimension and alignment with the target function provide complementary diagnostics of sample efficiency and generalisation \citep{kubler2021inductive}: a nearly flat spectrum over an exponentially large feature space provides no useful inductive bias for a modest sample, but rapid decay is not sufficient without alignment, and a higher effective rank is not harmful in itself when the target depends on many directions and data suffice.

\emph{Dequantisation.} Where data admit low-rank structure and sampling access, classical algorithms match the asymptotics of their quantum counterparts \citep{tang2021dequantizing}. The EO relevance is concrete but conditional: a pipeline that reduces a hyperspectral cube to sixteen principal components has made its \emph{input} low-rank by hand, which does not by itself make the nonlinear quantum Gram matrix built from that input low-rank or classically reproducible. Consequently, classical simulability should be evaluated empirically rather than inferred solely from the dimensionality of the reduced input: the numerical rank and condition number of the reduced feature matrix \emph{and} of the Gram matrix should be reported before a quantum similarity is claimed to do work that a classical one cannot. Broader QML benchmarking supports the same caution \citep{bowles2024benchmark}, and it has been argued that advantage should not be the primary goal of near-term work \citep{schuld2022advantage}.

\begin{table*}[t]
\centering
\caption{Theoretical barriers by design philosophy, with the diagnostic that resolves each for a given study. A barrier that does not apply is not a strength of the method; it usually means a different barrier takes its place.}
\label{tab:barriers}
\begin{tabularx}{\linewidth}{B{2.4cm}P{8.9cm}Y}
\studyheader
\tableheading{Barrier} & \tableheading{Applies to} & \tableheading{Diagnostic a study should report} \\
\midrule
Barren plateaus & Any philosophy with trained circuit parameters: variational models, trainable filters, trained feature maps, quantum generative cores, circuit-based training objectives. Not fixed kernels, annealers, or quantum-inspired models. & Gradient-variance scaling in $n$ and depth for the actual ansatz, with the observable's locality stated. \\
Classical simulability & Claims of practical or asymptotic speed-up from quantum circuits in kernels, variational models or generative priors. Quantum-inspired methods are classical by construction. & Report the feasibility and cost of classical simulation at the tested size. For asymptotic claims, compare how quantum and classical costs scale at matched accuracy, including training where applicable. \\
Kernel concentration & Fidelity kernels, and equally any fidelity or overlap used as a loss, which is the training-objective philosophy. & Spread of the off-diagonal Gram entries at the operating width and bandwidth. \\
Dequantisation & Kernel and linear-algebra claims, and any pipeline whose quantum step follows an aggressive classical reduction. & Numerical rank and condition number of the reduced features \emph{and} of the Gram matrix. \\
Embedding overhead & Combinatorial optimisers. This is the annealer's analogue of the barriers above, and it constrains end-to-end claims equally. & Logical and physical variable counts, chain-break statistics, and total access time against a modern classical QUBO solver. \\
\bottomrule
\end{tabularx}
\end{table*}

\subsection{Unified notation: a six-tuple}
\label{sec:anatomy}

Every method in this survey is characterised as
\begin{equation}
\mathcal{M} = (P, E, L, T, D, X),
\label{eq:tuple}
\end{equation}
where $P$ is one of the six design philosophies (kernel, variational model, local filter, combinatorial optimiser, generative prior, training objective) or the contextual quantum-inspired branch, $E$ is the primary encoding, $L$ is the architectural placement, $T$ is the EO task, $D$ is the sensor modality, and $X$ records the execution environment. This includes ideal, finite-shot, or noisy simulation, gate-based hardware, annealers, and classical computation for the contextual quantum-inspired methods. We distinguish an unreported execution environment from simulation with unspecified settings (Section~\ref{subsec:execution}). Methods with the same $P$ can differ on every other axis, and methods with different $P$ that share a task need not be comparable by a single accuracy number.

\begin{table}[t]
\centering
\caption{Notation used throughout.}
\label{tab:notation}
\begin{tabularx}{\linewidth}{B{1.15cm}Y}
\studyheader
\tableheading{Symbol} & \tableheading{Meaning} \\
\midrule
$\mathcal{M}$ & Anatomy of a method, $\mathcal{M}=\tuple$ \\
$P$ & Design philosophy (Fig.~\ref{fig:philosophies}) \\
$E$ & Primary encoding (Table~\ref{tab:encoding}) \\
$L$ & Architectural placement (Table~\ref{tab:fourworks}) \\
$T$, $D$ & EO task and sensor modality \\
$X$ & Execution environment (Section~\ref{subsec:execution}) \\
$n$ & Logical qubits in the register \\
$S$ & Shots per estimated expectation \\
$\delta$ & Precision of an estimated expectation or difference \\
$U_{\phi},\,U_{\theta}$ & Encoding and trainable unitaries \\
$O$ & Measured observable \\
$k(\cdot,\cdot)$ & Quantum kernel, Equation~\eqref{eq:overlap} \\
$C_{\mathrm{total}}$ & End-to-end pipeline cost, Equation~\eqref{eq:cost} \\
\bottomrule
\end{tabularx}
\end{table}

\section{Taxonomy of quantum machine-learning architectures for Earth observation}
\label{sec:tree}

The taxonomy has two complementary views: design philosophy groups studies by the computational role of the quantum component (Section~\ref{subsec:philosophies}), and architectural placement locates that component in the EO pipeline (Section~\ref{subsec:placement}). Studies within one philosophy can still differ substantially, for instance in whether a variational circuit classifies a pooled scene vector or transforms local features throughout an image; the six attributes of Section~\ref{sec:anatomy} record such differences. Three categories of literature are kept distinct: quantum-executable methods (the \Ncore\ reviewed studies, in six design philosophies; quantitative synthesis), quantum-inspired classical methods (three studies, one contextual branch; contextual discussion only), and other adjacent literature (seven entries; background and methodological context).

\subsection{Design philosophies}
\label{subsec:philosophies}

\paragraph{Philosophy 1: quantum as kernel or fixed feature map}
The circuit defines a feature map, and the downstream learner is trained classically. The map may be used through state overlaps, as in QSVMs, fidelity kernels, and neural quantum kernels \citep{miroszewski2023cloud,rodriguez2024nqk,delilbasic2026kernels}, or through measured expectation values that feed a classical learner, as in projected kernels and in Hamiltonian or Bayesian-network feature extraction \citep{wijata2024soil,gupta2025potential,zhang2026dqfe,siddiqui2025qbn}. It is suited to tasks in which a compact spectral vector is available and a classical SVM or tree ensemble is already a credible baseline. It is limited by pairwise cost, shot noise, and kernel concentration \citep{thanasilp2024concentration,huang2021power}.

\paragraph{Philosophy 2: quantum as trainable variational model}
A parameterised unitary is trained end-to-end with classical layers, so the circuit is a learned transformation of its inputs rather than a fixed one. This is the largest philosophy: compact circuit heads on reduced or pretrained features, hybrid CNN layers, quantum convolution on register-encoded images, multi-circuit banks, pixel-level spectral branches beside classical graph networks, bottlenecks and skip modules for dense prediction, and quantum attention \citep{otgonbaatar2022pqc,sebastianelli2022circuit,zhang2023transfer,fan2024tnnls,qucnet2026,lin2024qiegnn,hossain2026hqunet,hossain2026hqf,wang2025hqsan}. A recurring difficulty is that spatial structure is modelled by the classical network, leaving the circuit as an insufficiently controlled nonlinearity.

\paragraph{Philosophy 3: quantum as local filter}
A small circuit, trained or fixed, is applied to patches, pixels, or neighbourhoods in the manner of a convolution \citep{henderson2020quanvolution,henderson2021geospatial,sebastianelli2025quanv4eo,lin2025mangrove,hossain2026qmc}. Parameter counts can be very small while circuit-call counts become very large.

\paragraph{Philosophy 4: quantum as combinatorial optimiser}
Learning or inference is written as a QUBO or Ising problem and submitted to an annealer, or to a gate-model optimiser such as QAOA \citep{boyda2017treecover,delilbasic2024qmsvm,otgonbaatar2022coreset,kashtan2025qaoa}. This philosophy has the most physical-hardware evidence, and its wall-clock claims are the most sensitive to embedding overhead.

\paragraph{Philosophy 5: quantum as generative prior}
A quantum sampler, generator, discriminator, or denoiser sits at the core of a generative or restoration model, while classical layers emit images or restored cubes \citep{lin2025hyperking,defalco2024qldm,mauro2026qcdm,sarinsar2026qcbm}. Evaluation should therefore cover both reconstruction quality and downstream utility.

\paragraph{Philosophy 6: quantum as training objective}
The circuit is a loss, regulariser, or similarity used during training, and the model that is deployed contains no circuit. One reviewed study takes this form, a SWAP-test fidelity between student and teacher latents used as one term of a cross-modal pretraining objective \citep{hossain2026hqjepa}; this computational role has an antecedent in quantum metric learning, where an embedding is trained to separate classes by state overlap \citep{lloyd2020embeddings}. It differs from placing a trained circuit inside a self-supervised encoder, which is philosophy~2 at a pretraining placement \citep{jaderberg2022qssl,defonte2023contrastive}. The scientific question is whether quantum overlap adds information beyond cosine, RBF, CKA, or a learned bilinear head.

\paragraph{Contextual branch: quantum-inspired classical computation}
Tensor networks, entangled state-space models, and entanglement-style similarity measures reproduce quantum structure without a QPU \citep{otgonbaatar2023tensor,qiemamba2025,zhou2026superpixel}. They run on classical hardware and provide no evidence about quantum hardware.

\begin{figure*}[t]
\centering
\includegraphics[width=\linewidth]{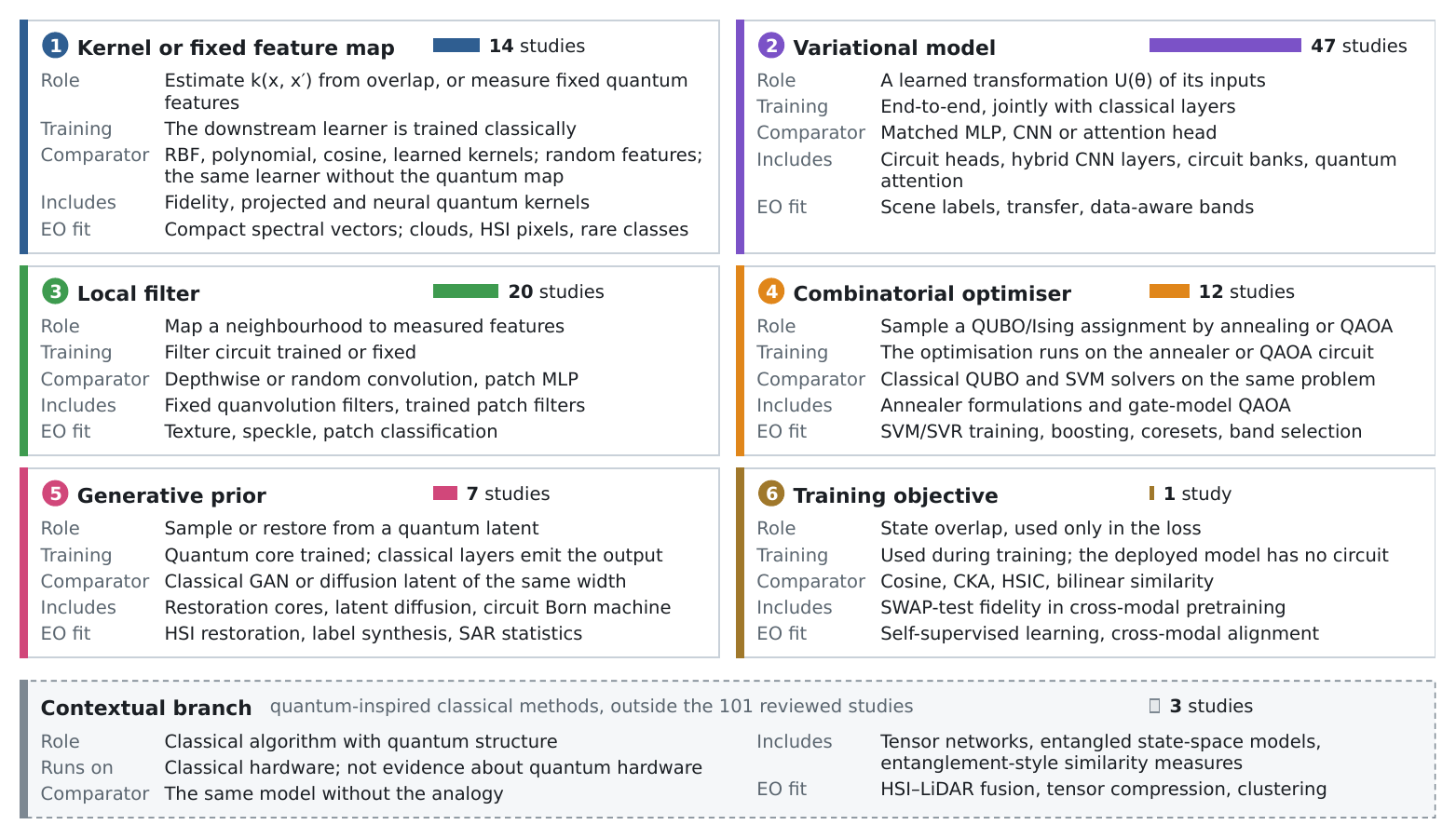}
\caption{The six design philosophies of the \Ncore\ reviewed studies and the contextual quantum-inspired branch, characterised by the computational role of the quantum component. Each card gives that role, where training takes place, the required classical comparator, what the philosophy includes, and the Earth-observation (EO) problems it fits; bar length and the adjacent number give the study count on a common scale. A study is assigned to the philosophy that carries its principal claim; where two could apply, the six-tuple of Section~\ref{sec:anatomy} is authoritative. The quantum-inspired branch (3 studies) lies outside the \Ncore\ reviewed studies and is not one of the six philosophies.}
\label{fig:philosophies}
\end{figure*}

Figure~\ref{fig:philosophies} summarises the six design philosophies and the contextual quantum-inspired branch.

\subsection{Overlaps between design philosophies}
\label{subsec:archetypes}

The six design philosophies contain the \Ncore\ reviewed studies (\NPV\ variational, \NPF\ local-filter, \NPC\ combinatorial, \NPK\ kernel or feature-map, \NPG\ generative, and \NPO\ training-objective); the contextual quantum-inspired branch contains three separately listed studies. The philosophies are regions of the design space, not a mathematical partition. Three are defined by what the circuit computes (feature map, variational model, generative prior), two by where it sits (local filter, training objective), and one by the computational model on which it runs (combinatorial optimiser); the contextual branch is defined by the absence of a quantum device. Considered solely as a classification of computational roles, the philosophies overlap, and the overlaps are structural rather than accidental:

\begin{itemize}[leftmargin=*]
\item A SWAP test used in a pretraining loss estimates the squared overlap of Equation~\eqref{eq:overlap} (the object of philosophy~1) at the placement of philosophy~6 \citep{hossain2026hqjepa}.
\item A trained quanvolution filter computes the expectation of Equation~\eqref{eq:expectation} (the object of philosophy~2) at the placement of philosophy~3 \citep{lin2025mangrove,mahendra2026qcnn}; an untrained one computes a fixed feature map (the object of philosophy~1) and calls for a different control \citep{sebastianelli2025quanv4eo,naik2024sar}.
\item Some studies combine two computational roles and are assigned to the one that carries the principal claim: an annealer-trained SVM set beside a circuit kernel is assigned to the optimisers \citep{delilbasic2021qsvm}, and a hybrid CNN that follows a fixed augmentation circuit to the local filters \citep{chalumuri2022sensors}.
\item Quantum-inspired models assign no computational role to a quantum device; they are distinguished by the execution attribute, $X$ being classical \citep{otgonbaatar2023tensor,qiemamba2025,zhou2026superpixel}.
\end{itemize}

The six-tuple of Section~\ref{sec:anatomy} resolves these cases. The philosophies follow the groupings used in the literature; the six-attribute representation enables systematic characterisation and comparison of heterogeneous QML architectures, including those assigned to different philosophies. Two rules keep the two consistent: a study is assigned to the philosophy carrying its principal claim, and where philosophy and construction disagree, the tuple is authoritative. Assignment by principal contribution nonetheless introduces some subjectivity into the per-philosophy counts, since studies at the boundaries listed above could defensibly be assigned to a neighbouring philosophy. Statements about hybrid quantum--classical pipelines concern the six design philosophies only.

As a complement for future reporting, we propose four descriptive attributes, recorded independently of the philosophy, that would disambiguate such cases: \emph{computational primitive} (fidelity or overlap estimation, expectation-value model, sampling, or annealing); \emph{parameterisation} (fixed or trainable circuit); \emph{spatial support} (global feature vector or local patch); and \emph{execution stage} (training, inference, both, or pretraining only). A SWAP-test objective and a fidelity kernel would then share a primitive and differ in stage, and trained and untrained quanvolution filters would share primitive and support and differ in parameterisation. The descriptors complement the six-tuple: primitive and parameterisation describe the circuit that follows the encoding $E$, spatial support refines the placement $L$, and execution stage records when a circuit is used, whereas $X$ records where it runs. They are not applied to the reviewed studies here.

\subsection{Architecture placement}
\label{subsec:placement}

Placement determines what a reported result can support. After classical reduction, the quantum component may act as an input filter, a classifier head or kernel, a bottleneck, a skip or fusion operator, a spectral branch, a generative core, a training objective, or an optimiser. A classifier head is the simplest to implement and acts on features already shaped classically, whereas a quantum objective affects training only; these placements are incommensurable if they are ranked solely by accuracy. At any of them, a result can be assessed through a \emph{fair replacement}, in which only the quantum module is exchanged for a classical module at the same placement, with features, split, and training procedure held fixed. Such a replacement enables the assessment of hybrid utility; demonstrating utility additionally requires the classical module to be matched in capacity and computational budget (Section~\ref{sec:evidence}).

\begin{figure*}[t]
\centering
\includegraphics[width=\linewidth]{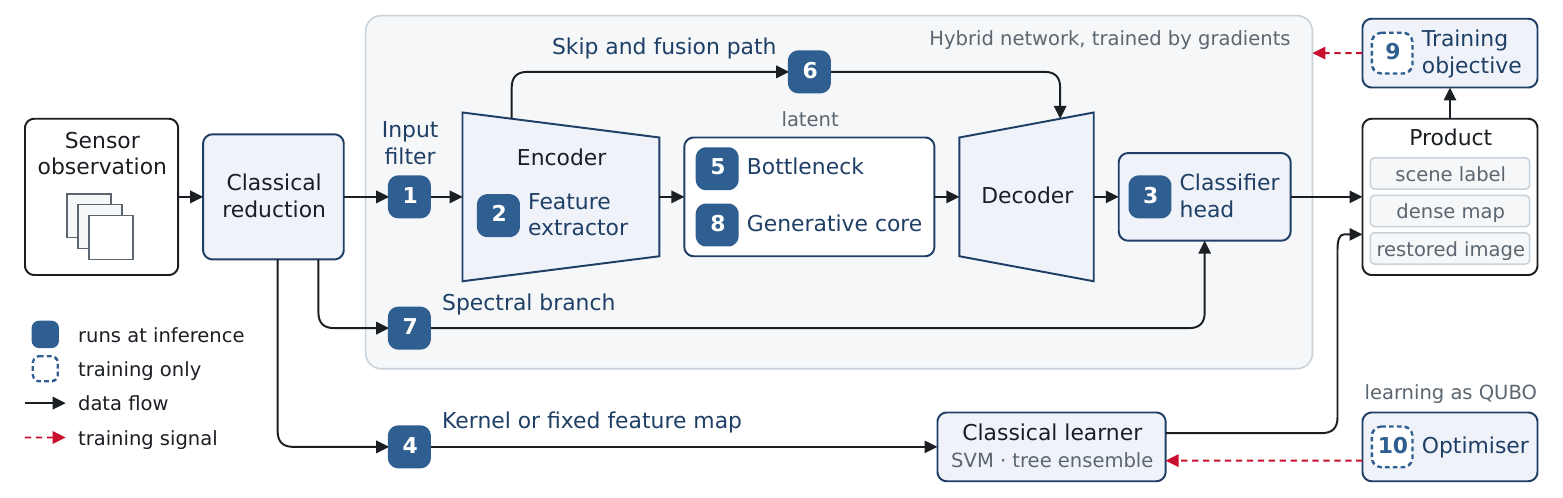}
\caption{Candidate placements of a quantum component in a hybrid Earth-observation network. The numbers 1 to 10 mark the placements of Table~\ref{tab:fourworks}, in the order of its rows. Filled markers run a circuit at inference; dashed markers (9 and 10) act in training only, so the deployed model is classical.}
\label{fig:placementmap}
\end{figure*}

Figure~\ref{fig:placementmap} locates the ten placements in one schematic network. Table~\ref{tab:fourworks} lists the placements that recur across the reviewed studies, what each provides, the studies that occupy it, and the control that attribution requires there; the training-objective placement is occupied by a single study.

\begin{table*}[tp]
\centering
\caption{Recurring architectural placements in hybrid EO networks, the studies that occupy them, and the controls required before a result at that placement can be attributed to the quantum component. Row numbers match Fig.~\ref{fig:placementmap}.}
\label{tab:fourworks}
\scriptsize
\begin{tabularx}{\linewidth}{B{2.3cm}P{5.1cm}P{3.9cm}Y}
\studyheader
\tableheading{Placement $L$} & \tableheading{Studies at this placement} & \tableheading{What the placement provides} & \tableheading{Evidence required for attribution} \\
\midrule
1.~Input filter on patches, pixels or bands
& Quanv4EO \citep{sebastianelli2025quanv4eo}; SAR despeckling and recognition \citep{mauro2024qspeckle,naik2024sar}; mangrove mapping \citep{lin2025mangrove}; QMC-Net \citep{hossain2026qmc}; building segmentation \citep{qattunet2025}
& Local spatial or per-band structure survives the classical reduction.
& Classical convolution or patch MLP of equal width in the same position; random-feature filters where the circuit is untrained; circuit calls per image; finite shots. \\
2.~Feature extractor on a register-encoded image
& Quantum convolution on FRQI-type encodings \citep{fan2024tnnls,fan2024lcz,fan2025superpixel,multitask2026hq}; QueenNet \citep{wang2026queennet}
& A whole downscaled image, or its superpixels, is convolved inside one circuit.
& A CNN of equal parameter count and output size in the same pipeline; sensitivity to the downscaling; state-preparation cost; finite shots. \\
3.~Classifier layer or head
& Layers in a CNN \citep{sebastianelli2022circuit,volcanicthermal2026}; heads on reduced or pretrained features \citep{otgonbaatar2022pqc,zhang2023transfer,zollner2024representation}; a defuzzifier for anomaly detection \citep{lin2026had}
& A compact nonlinear decision module on features already shaped classically.
& Parameter-matched MLP, bilinear and random-feature heads on identical frozen features. \\
4.~Kernel or fixed feature map
& Fidelity and projected kernels \citep{miroszewski2023cloud,rodriguez2024nqk,delilbasic2026kernels,wijata2024soil}; feature extraction on devices \citep{zhang2026dqfe}
& The downstream learner is trained classically. The quantum component supplies similarity estimates or feature representations.
& RBF, polynomial and learned kernels, and the same learner without the quantum map, on identical features; Gram-matrix diagnostics. \\
5.~Bottleneck or circuit bank
& HQ-UNet \citep{hossain2026hqunet}; QuCNet \citep{qucnet2026}; waterbody detection \citep{lin2025queen}; radargram segmentation \citep{ghosh2025sounder}; HQSAN \citep{wang2025hqsan}
& A small latent is transformed without a circuit per pixel (Table~\ref{tab:throughput}).
& Parameter-matched MLP, low-rank adapter, attention and convolutional blocks in the same position; class-wise metrics; runtime per megapixel. \\
6.~Skip and fusion path
& HQF-Net \citep{hossain2026hqf}; cross-attention quanvolution for flood change \citep{dixit2026flood}; pixel-level SAR--optical fusion with fixed circuits \citep{majji2022fusion,miller2024qfusion}
& Multi-scale or multimodal interaction becomes an explicit operator rather than a concatenation.
& Identical backbone with classical skip, mixture-of-experts and cross-attention replacements; unimodal and missing-modality baselines. \\
7.~Spectral branch
& Pixel-level branches beside classical graph networks, QUEEN-G and QGNet \citep{lin2024qiegnn,lin2025qgnet}; QSCDNet \citep{lv2025qscdnet}
& Band interactions are modelled where the spectral signal still exists.
& Spectral attention, low-rank mixing and graph kernels on the same reduced cube; sweep over retained components. \\
8.~Generative core
& HyperKING \citep{lin2025hyperking}; latent and conditioned diffusion \citep{defalco2024qldm,mauro2026qcdm}; QCBM \citep{sarinsar2026qcbm}
& Distributional structure is shaped in a small latent while classical layers supply resolution.
& Classical module of identical width in the same position; reconstruction metrics \emph{and} downstream utility; geographic bias of generated data. \\
9.~Training objective
& HQ-JEPA \citep{hossain2026hqjepa}
& Inference remains entirely classical. The quantum cost is confined to pretraining.
& Cosine, RBF, CKA, HSIC, bilinear and learned similarities under the same protocol; pretraining cost accounted. \\
10.~Optimiser (learning as QUBO)
& Boosting \citep{boyda2017treecover}; SVM and SVR training \citep{delilbasic2024qmsvm,delilbasic2024binary,misra2024annealsvm,pasetto2022qsvr}; coresets \citep{otgonbaatar2022coreset}
& Training is posed as a sampling problem rather than solved by gradient descent; the deployed model is classical.
& The same problem under simulated annealing and modern classical solvers; logical and physical variables; embedding cost and total access time. \\
\bottomrule
\end{tabularx}
\end{table*}

\subsection{Execution environment}
\label{subsec:execution}

Ideal state-vector simulation omits shot noise, connectivity, transpilation, calibration drift, and queue time; finite-shot and noisy simulation omit fewer of these effects, and device runs provide direct evidence about execution under physical noise. Of the \Nfull\ full-text studies, \Nhwfull\ obtained reported results on a physical device, \Nsimideal\ state that their results come from ideal or noiseless simulation, \Nsimreal\ use finite-shot or noise-model simulation, \Nsimns\ report simulation without specifying shots or noise, and \Nnx\ do not report how their circuits were executed. Section~\ref{sec:hw} examines the device runs.

\section{Quantum machine-learning methods}
\label{sec:methods}

\subsection{Quantum kernels, support-vector machines, and fixed feature maps}
\label{subsec:kernels}

\subsubsection{Fidelity and projected kernels for spectral tasks}
Quantum SVMs offer a comparison that is unusually easy to interpret: both versions of the classifier can use the same spectral inputs and differ only in how the kernel measures similarity \citep{rebentrost2014qsvm}. On the 38-Cloud Landsat-8 benchmark, four-qubit feature maps tuned by kernel-target alignment reached 0.911 accuracy against 0.919 for an RBF SVM on the same four features, a difference that the authors' test over twenty training sets does not resolve; for small training sets the classical kernel was ahead \citep{miroszewski2023cloud}. Bare-soil detection with a projected kernel on four vegetation indices gives the same picture, 0.882 against 0.904 under spatially separated folds \citep{wijata2024soil}. Fidelity kernels with one qubit per band, computed by tensor-network contraction, carry the comparison across the spectrum up to 426 bands, the largest spectral width of any reviewed kernel study; at the 50- and 75-band settings that the authors tabulate, with the bandwidth optimised, the quantum kernel is above the RBF kernel in the mean and inside its dispersion, and without that optimisation it overfits \citep{delilbasic2026kernels,thanasilp2024concentration}.

A quantum SVM has also been used to pseudo-label hyperspectral pixels for classical classifiers, with no classical labeller for comparison \citep{shaik2022pseudo}. Three further kernel studies are characterised from their published abstracts: a quantum SVM for mapping holm oak in PRISMA scenes, with a reported five per cent gain over a classical SVM at fifty training samples and no backend specified for that comparison \citep{shaik2022tradeoffs}; a quantum SVC on six texture features of a multispectral image, described as comparable to its classical counterpart \citep{pai2023qsvm}; and a run-time analysis of projected kernels on hyperspectral data, which finds that the cost of resolving concentrated kernel values depends strongly on the data \citep{miroszewski2024utility}.

\subsubsection{Neural quantum kernels}
Fixed feature maps may be too restrictive. Neural quantum kernels first train a small data re-uploading circuit and then use it as the embedding of a kernel. On solar-panel detection in high-resolution satellite imagery the resulting kernels match a classical SVM and a random forest on two U-Net-derived components (86.5 against 86.2 and 87.2 per cent) and fall behind when a third component is added, with constructions up to eight qubits \citep{rodriguez2024nqk}. This approach remains a kernel method because the trained circuit supplies the kernel for a classical SVM. Fitting a standard SVM with a fixed positive semidefinite Gram matrix is a convex problem. Learning the quantum feature map can involve non-convex optimisation \citep{thanasilp2024concentration}. Studies should specify whether the map is fixed or learned, since learning it raises the trainability issues discussed in Section~\ref{subsec:trainability}.

\subsubsection{Fixed quantum feature maps}
A second group measures a fixed circuit and passes the expectation values to a classical learner. Projected features from Trotterised Hamiltonian evolution on four principal components of Sentinel-2 pixels lower SVM accuracy from 0.93 to 0.68 on the original land-cover labels and raise it from 0.68 to 0.91 only on labels constructed to favour the quantum map, a design the authors use to show what a favourable dataset would look like \citep{gupta2025potential}. Hamiltonian feature extraction on IBM devices at 120 and 156 qubits gives a random forest 86.0 and 87.0 per cent on two devices at 120 qubits and 81.0 per cent at 156, on a five-genus subset of TreeSatAI, against 84.0 and 79.5 per cent for the same forest on the ResNet features that parameterise the circuits; these are single values on 200 test samples, reported without dispersion, and at fifteen simulated qubits the quantum features are one point above the same forest and half a point below the ResNet-50 classifier itself \citep{zhang2026dqfe}. A 48-qubit quantum Bayesian-network stage, also run on a 127-qubit device, lowers the AUC of all six classical classifiers it feeds \citep{siddiqui2025qbn}, and a 16-qubit ZZ-type map between a CNN and a dense network is compared only with classical classifiers whose inputs are not described \citep{raut2024cyclone}. The appropriate controls are the same learner without the quantum map and with a classical random-feature map of the same output size.

\subsubsection{Bandwidth and the classical comparison}
Kernel studies should report kernel-target alignment, a sweep against RBF, polynomial, cosine, and learned classical kernels, bandwidth or regularisation sensitivity, and scaling with $N$ and $n$. A margin over a linear SVM \citep{li2014indian} does not distinguish a quantum feature map from any other nonlinear one and is therefore not evidence for a quantum kernel. Two further diagnostics from Section~\ref{subsec:trainability} add negligible cost: the spread of the off-diagonal Gram entries, which exposes concentration before it is mistaken for a modelling result, and the numerical rank and condition number of the reduced feature and Gram matrices, on which a dequantisation argument would depend.

Larger benchmarks outside remote sensing provide context. Across more than $20{,}000$ trained fidelity and projected quantum-kernel models on 64 datasets, quantum and classical kernels tracked one another, and the feature-scaling parameter, which acts as the quantum kernel's bandwidth, was the hyperparameter most strongly associated with performance \citep{schnabel2025scrutiny}; a benchmark of twelve quantum models on 160 datasets found out-of-the-box classical models ahead \citep{bowles2024benchmark}. In \NKrc\ of the \NKrepl\ EO kernel studies with a same-placement control, the headline differences fall within the reported dispersion \citep{miroszewski2023cloud,wijata2024soil,rodriguez2024nqk,delilbasic2026kernels}. The fifth reports a gain of 3.6 percentage points on a single vessel-classification test split \citep{tanner2025maritime} (Section~\ref{sec:maritime}). A review of quantum kernel methods for EO reports comparable performance on real multispectral and hyperspectral imagery and an advantage on relabelled data that may differ from unmodified real-world data \citep{miroszewski2026quovadis}.

Two questions remain open for fixed-feature approaches: whether the TreeSatAI gain on a device is reproducible over repeated runs, and whether projected features that helped on specially constructed labels also help on operational land-cover labels. Both can be tested with the downstream classifier held fixed.

\subsection{Variational quantum models and hybrid neural networks}
\label{subsec:vqc}

\subsubsection{Circuit layers in convolutional networks}
\citet{zaidenberg2021advantages} placed a single quantum node in a small CNN and reported 94.7 against 93.6 per cent mean accuracy over EuroSAT class pairs. \citet{sebastianelli2022circuit} remains the reference architecture paper: a four-qubit layer inside a CNN on ten-class EuroSAT, with the same network and a dense layer in its place as the control. The result depends on the circuit: 0.92 with a real-amplitudes circuit, 0.84 with a Bell-type circuit, and 0.79 without entanglement, against 0.83 for the classical layer. Follow-up studies showed how sensitive such numbers are. A search over two to ten qubits and one to nine layers selected an eight-qubit, seven-layer circuit \citep{sebastianelli2023hyper}, while ten seeds of a single-qubit layer in CNN and ViT classifiers gave differences of less than one point in either direction \citep{papa2024design}. The same layer design has been applied to volcanic clouds and volcanic thermal activity with dense layers of matched size as controls; the four-qubit model is ahead in-domain and behind eight of nine classical variants when moved from Sentinel-2 to Landsat-9 \citep{volcanicclouds2026,volcanicthermal2026}. A replication on EuroSAT reports figures on which its text and its table disagree \citep{duchal2024qdl}.

\subsubsection{Circuit classifiers on reduced features}
\citet{otgonbaatar2022pqc} made the qubit budget explicit: seventeen qubits, sixteen thresholded autoencoder features, and a dense layer on the same features as the control, which is ahead on three of four class pairs. \citet{zollner2024representation} compared nine reductions to sixteen values under four circuit designs against a 37-parameter dense baseline over five runs; the best hybrid is behind on both EuroSAT pairs and slightly ahead on both RESISC45 pairs, and the authors conclude that the hybrids reach similar accuracies at far higher loss values. An eight-qubit classifier on autoencoder latents is below an RBF SVM in accuracy and above it in AUROC \citep{singh2025hybrid}; QCNN classifiers on autoencoder features report no classical model \citep{chang2022qconv}; amplitude-encoded classifiers on principal components of hyperspectral pixels are ahead of a small dense network in single runs \citep{priyanka2024hsi}; and an automated circuit search for change detection ends level with an MLP in the same position over dozens of runs \citep{rybotycki2026aqml}. In these experiments small circuits act as nonlinear classifiers of compressed inputs, on which the classical layer is often competitive.

\subsubsection{Quantum convolution on register-encoded images}
Fan and collaborators developed a sustained line in which a downscaled image is loaded into one circuit by an FRQI-type register encoding and convolved by multi-controlled rotations: QC-CNN on $8\times8$ greyscale images \citep{fan2024tnnls}, multi-channel variants for Sentinel-2 local climate zones \citep{fan2024lcz}, superpixel encodings that load learned patch features \citep{fan2025superpixel}, and a multitask extension \citep{multitask2026hq}. These are the reviewed studies that most consistently pair a classical replacement of matched parameter count with repeated runs, and against that replacement they report gains of one to six points; in the two papers that also run deeper classical networks, the margins against those fall to within one point on seven of eight datasets \citep{fan2024tnnls,fan2025superpixel}. The main results of all four come from noiseless simulation of images reduced to $8\times8$ pixels or to 64 superpixels. QueenNet applies a related controlled-gate encoding to hyperspectral patches and reports gains of 0.6 to 2.5 points over classical networks in single runs \citep{wang2026queennet}.

\subsubsection{Transfer-learning heads}
When labelled EO data are scarce, a pretrained classical backbone with a quantum head is a natural hybrid \citep{mari2020transfer}. On frozen VGG16 features the choice of ansatz moves accuracy by more than ten points, and no classical head is reported \citep{otgonbaatar2023transfer}. On ResNet-34 features a four-qubit head is compared with other networks rather than with a classical head on the same features \citep{zhang2023transfer}. Amplitude-encoded layers on four pretrained backbones are ahead of the plain backbone on two and behind on two \citep{khalid2025fusion}, and a tensor-network circuit on ResNet-18 features is compared with ResNet-18 itself on a three-class subset \citep{li2025bitcut}. The backbone may then account for most of the performance; attribution requires a matched classical head on the same frozen features, which none of the four provides. On EuroSAT, \citet{mia2026effectivedimension} varied the circuit width after a frozen backbone. The accuracy increase from four to twelve qubits does not isolate the circuit contribution because the study lacks a classical bottleneck control.

\subsubsection{Circuit banks, bottlenecks, and attention}
QuCNet places sixteen parallel four-qubit circuits with cyclic weight sharing between a lightweight encoder and the classifier. With the bank the model gains 0.5 to 3.5 points over the same network without it on seven scene datasets; when the trained circuits are run on two IBM devices at inference, accuracy falls 9 to 13 points below the noiseless value (on AID, 77.5 and 76.2 per cent on the devices, 88.8 in simulation, and 86.3 without the bank) \citep{qucnet2026}. A bank of the same size refines transformer features of CYGNSS delay--Doppler maps and is three points of F1 above a depthwise-convolution block in its place \citep{lin2025queen}. HQSAN combines a quantum processing layer with a quantum self-attention layer and reports 98 per cent scene-classification accuracy in noiseless simulation, above the CNN and ViT figures it cites and below the Swin figures \citep{wang2025hqsan}. For dense prediction the circuit sits at a U-Net bottleneck or on skip paths \citep{hossain2026hqunet,hossain2026hqf}, which Section~\ref{sec:apps} discusses. Parallelism of small circuits is a NISQ-realistic alternative to widening a single register. The comparator is then a bank of small classical modules with the same sharing pattern, not a large ResNet.

\subsubsection{Spectral and temporal modules}
The QUEEN family places four-qubit circuits in a pixel-level feature branch and in the classifier of networks whose graph learning remains classical, for hyperspectral change detection. On Hyperion scene pairs the hybrids are 0.1 to 0.5 points above the best classical network, and the first of them is 0.1 to 0.3 points above its own ablation without the quantum modules, as means of ten runs without dispersion \citep{lin2024qiegnn,lin2025qgnet}; a dual-branch network fuses a quantum spectral-change branch with a CNN branch \citep{lv2025qscdnet}. A four-qubit defuzzifier adds 0.002 AUC to a classical fuzzy detector of hyperspectral anomalies \citep{lin2026had}. In time-series models, an eight-qubit stage after a CNN--LSTM changes RMSE from 0.0714 to 0.0710 in NDVI forecasting \citep{sun2025qcllnf}; a sliding two-qubit circuit classifies cropland from index series with far fewer parameters than a 1D CNN or an LSTM and with results on either side of them \citep{xu2024cropland}; and quantum neurons inside small MLPs are slightly ahead of the same MLPs on both crops and behind three tree ensembles on one of them, on Sentinel-1 and Sentinel-2 parcel features \citep{liliopoulos2025agri}. A hybrid QCNN for multitemporal urban-sprawl mapping is compared with other quantum and classical networks, not with a classical module in its place \citep{mahendra2026sprawl}.

\subsubsection{Robustness of gains across circuits and seeds}
For this philosophy, the relevant same-placement replacements are an equal-parameter MLP, a bilinear layer, a low-rank adapter, and a random-feature model \citep{schuld2020circuit}, data-aware wherever the circuit is, with a modern vision transformer as baseline where long-range mixing is claimed \citep{dosovitskiy2021vit}; the general protocol is given in Section~\ref{sec:evidence}.

Of the \NVfull\ full-text variational studies, \NVrepl\ included a same-placement replacement. The hybrid gained in \NVrb, was comparable in \NVrc, and gave mixed results in \NVrm; the repeated-run gains cluster in the register-encoded series above. Two full-text studies and one abstract-level study report lower classification accuracy on gate-model devices than in simulation \citep{qucnet2026,rybotycki2025xqml,gunasekar2026polsar}. In the change-detection study, a weight-loading fault left the quantum layer untrained. The authors reproduced those same weights in simulation, so the reported gap concerns the untrained model \citep{rybotycki2025xqml}.

\subsection{Quanvolution and local quantum filters}
\label{subsec:quanv}

Quanvolution applies a circuit to local windows and passes measured responses to a classical network \citep{henderson2020quanvolution}. Quanv4EO systematises the idea for Earth observation with untrained sixteen-qubit filters and compares the resulting feature maps with classical convolution feature maps in the same clustering, AutoML and AutoDL pipelines (0.96 against 0.94, 0.91 against 0.89, and 0.93 against 0.88) \citep{sebastianelli2025quanv4eo}; the same group's nine-qubit filter in front of a despeckling CNN raises PSNR from 19.2 to 21.7\,dB \citep{mauro2024qspeckle}. On MSTAR targets a fixed random four-qubit filter and a classical convolution in the same position are level over repeated runs, 0.95 against 0.96 \citep{naik2024sar}. In front of VGG16 on Sentinel-1 patches a random filter lowers test accuracy from 0.725 to below 0.60 \citep{miller2023saropt}, and in front of an Attention U-Net for building segmentation it gives up 1.1 to 1.5 points of accuracy for a sixteen-fold reduction in trainable parameters \citep{qattunet2025}.

Trained local filters appear as a branch parallel to a CNN for mangrove mapping, where a CNN branch in place of the quantum branch is 1.3 points lower in overall accuracy and the CNN track alone 0.8 points lower \citep{lin2025mangrove}; as band-specific patch filters whose width and depth are set from image statistics such as entropy and spectral flatness in QMC-Net \citep{hossain2026qmc}; and as quantum convolution on FRQI-encoded patches for land-use mapping \citep{mahendra2026qcnn}. A parameterised filter whose training is not described runs as a branch beside a vision transformer for flood detection \citep{maity2026qvit}. Fixed circuits have also been applied row by row or block by block to extract or augment features for a classical network \citep{chalumuri2021qip,chalumuri2022sensors}, and at pixel level as fusion operators (Section~\ref{subsec:fusion}). For radar-sounder segmentation, fixed filters and a bottleneck variant were compared with classical counterparts over ten experiments at 512 shots. The best quantum variant is within 1.2 accuracy points of its corresponding classical configuration in the four single-site and two pooled-site experiments, and 0.3 to 6.1 points ahead in the four transfers between ice sheets; only the bottleneck variant has a classical layer in the same position, and across ice sheets its margins are 5.7 and 0.3 points \citep{ghosh2025sounder}. Despite the term \emph{quantum-inspired} in their title, \citet{singh2026pseudolabels} simulate six-qubit circuits on local feature averages. On five DFC2020 classes, replacing classical convolutional blocks raises mIoU from 0.5998 to 0.6434 while reducing the parameter count from about two million to 170,000.

A local filter evaluates a circuit afresh on each window. A full quantum convolutional neural network instead performs convolution and pooling within a quantum computation \citep{cong2019qcnn,pesah2021absence}. The per-window cost accumulates: on the arithmetic of Table~\ref{tab:throughput}, a stride-2 filter over a single Sentinel-2 tile requires about $3\times10^{7}$ circuit calls, which plausibly explains why only one reviewed local-filter study reports a task result from a device. That study ran five QAOA-structured filter circuits on a 25-qubit Rigetti processor over $5\times5$ blocks of four-band SAT-4 patches, processed as many blocks as its access window allowed, and mapped every other block to its nearest processed neighbour; the resulting network and a CNN with a convolution and pooling layer in place of the quanvolution layer both reached about 70 per cent, the CNN slightly ahead, as means of ten networks \citep{henderson2021geospatial}. Two others ran a demonstration circuit on a five-qubit processor \citep{chalumuri2021qip,chalumuri2022sensors}. A quanvolution stage in front of a regression model for coastal turbidity is reported to lower RMSE by 7.3 per cent with far fewer parameters \citep{mauro2025water}.

\subsubsection{Scaling from patches to whole images}
Studies of local filters should report patches per image, total circuit calls, shots per call, and whether the filters are trained or fixed. A randomly initialised filter calls for a classical random-feature control and a deliberately constructed filter for a control matched to its design; suitable comparators include depthwise convolution, random convolutional features, and equal-dimensional patch MLPs at the same output width.

Of the \NFfull\ full-text local-filter studies, \NFrepl\ tested a classical filter in the same position. The quantum filter gained in \NFrb, was comparable in \NFrc, and gave mixed results in one. For full-scene application, the missing quantity is often the number of windows the device actually processed.

\subsection{Combinatorial optimisation: annealing, QUBO, and QAOA}
\label{subsec:anneal}

An annealer moves optimisation onto the device and returns the fitted weights to a classical classifier.
The objective is a quadratic function of $m$ binary variables, which the substitution $z_i=(1+s_i)/2$ turns into an Ising energy over spins $s_i\in\{-1,+1\}$ \citep{kadowaki1998qa}:
\begin{equation}
\min_{\mathbf{z}\in\{0,1\}^{m}}\mathbf{z}^{\top}Q\,\mathbf{z}
=\min_{\mathbf{s}\in\{-1,+1\}^{m}}\Bigl(\sum_{i}h_is_i+\sum_{i<j}J_{ij}s_is_j\Bigr)+c,
\label{eq:qubo}
\end{equation}
with $Q$ symmetric, $h_i=\tfrac12\sum_jQ_{ij}$, $J_{ij}=\tfrac12Q_{ij}$ and $c$ a constant. For an SVM with one $K$-bit dual coefficient per training sample, $N$ samples give $m=KN$ \citep{cavallaro2020ensemble}. Depending on connectivity, a logical variable may map to a single physical qubit or a chain. \citet{boyda2017treecover} selected the voting weights of a boosted tree-cover classifier on a D-Wave 2X; simulated annealing on the same embedded problem found equally good solutions, and the paper claims a viable classifier, not a speed-up. \citet{cavallaro2020ensemble} trained ensembles of SVMs on a D-Wave 2000Q, each on a subset small enough to embed, a response to limited device capacity that coreset methods later formalised for hyperspectral and PolSAR data \citep{otgonbaatar2022coreset,otgonbaatar2021assembly}.

On the D-Wave Advantage, an annealer-trained binary SVM matched a classical SVM on fifty training pixels \citep{delilbasic2021qsvm}; a single-step multiclass formulation reached, at best over five runs, 0.88 and 0.78 accuracy against 0.91 and 0.86 for a one-versus-one SVM trained on all samples, with a shorter run time \citep{delilbasic2024qmsvm}; local models trained on the annealer were within three points of classically trained local models in most settings and six points behind in one \citep{delilbasic2024binary}; and annealer-trained support-vector regression was worse than the classical solver in the mean of ten runs in its conference report \citep{pasetto2022qsvr}, while the letter version of the same study, which adds a hybrid solver, describes the results as comparable and in some cases better \citep{pasetto2022grsl}. A cloud-detection SVM trained on an Advantage system is reported 3.7 points above a classical SVM on one test image, without the QUBO size or the number of reads \citep{misra2024annealsvm}. An SVM solved with a D-Wave annealing solver whose device is not named is above the best of sixteen classical algorithms on nine of sixteen benchmark sets and below it on seven \citep{liu2023annealsvm}.

Fitting classifier weights is only one use of the annealer. Band selection and boosting for hyperspectral classification have been posed as QUBOs as well \citep{otgonbaatar2021bands}, as has a Markov random field for SAR segmentation \citep{otgonbaatar2020sarqa}. An annealer has also served as a sampler of random features that approximate a kernel for chlorophyll regression, with results reported as comparable on average to classical kernel regression \citep{pasetto2024kernelapprox}. Beyond the reviewed studies, an annealer-trained RBM for hyperspectral segmentation shows the same training-only computational role on forensic scenes \citep{mazur2025annealseg}, and bundle adjustment and sensor planning lie at the operational margin of the philosophy \citep{piatkowski2022bundle,qsoofield2026}; in the former, the annealer returned worse energies than simulated and digital annealing on every instance.

Wall-clock comparisons depend on minor embedding, chain length, broken-chain handling, programming overhead, queueing, and the classical QUBO solver used as baseline; a nearly constant annealing time does not imply an end-to-end speed-up. Only the earliest study states the physical qubits it used, having truncated its problem to one variable per qubit \citep{boyda2017treecover}; the others do not report the size of the embedding.

Annealing is not the only route to this computational role. The quantum approximate optimisation algorithm expresses the same Ising objective as a depth-$p$ gate-model circuit with $2p$ variational parameters \citep{farhi2014qaoa}, trading the annealer's minor-embedding overhead for circuit depth and for a classical outer loop that inherits the trainability problems of Section~\ref{subsec:trainability}. One reviewed study uses it, a circuit drawn with six qubits that optimises the infrared-channel weights in a fusion of WorldView-3 channels, reported without saying how the circuit was executed \citep{kashtan2025qaoa}. Every QUBO written for an annealer (SVM and SVR training, boosting, coreset and band selection) is also a QAOA instance by construction, and no reviewed study runs both. Running both solvers on the same EO objective, with the same data and a shared classical baseline, would let researchers compare the cost of embedding on an annealer with the cost of circuit depth on a gate-model device.

\subsubsection{Embedding overhead and classical baselines}
Studies in this philosophy should report logical and physical variables, minor-embedding cost, chain-break statistics, and total access time rather than annealing time alone, with a modern classical QUBO solver as baseline or, for a learning problem, the standard solver for that problem rather than a weakened variant.

Annealers have the longest history of hardware use among the reviewed studies: of the \NPC\ combinatorial studies, \NChw\ used an annealer. Among the \NCrepl\ full-text studies that also solved the same problem classically, \NCrc\ reported comparable results and \NCrw\ favoured the classical solver; the one gain was obtained on a single test image.

\subsection{Generative priors and restoration cores}
\label{subsec:gen}

In hyperspectral restoration a small circuit has a different role: it shapes a compact representation from which a classical decoder reconstructs the full cube. HyperQUEEN introduced a quantum deep network for blind hyperspectral restoration \citep{lin2023hyperqueen}, HyperQUEEN-MF extended it with multi-scale feature fusion for super-resolution \citep{hsu2024hyperqueenmf}, and quantum adversarial learning added a quantum discriminator, with the qubit budget and the measurement-collapse problem treated as the design constraints \citep{lin2024qal}. HyperKING is the largest-scale model on that line: a hybrid quantum--classical GAN that restores $128\times128$ cubes of 172 bands and is 2.8\,dB above the best classical method it is compared with on mixed noise \citep{lin2025hyperking}. Because the four come from one research group and share a design, they are better read as one developing architecture than as four independent confirmations.

Generation poses a related problem. Quantum latent diffusion replaces the denoiser of a latent diffusion model by ten-qubit circuits and is compared with a dense denoiser of the same size, with FID 20.1 against 30.6 on two EuroSAT classes \citep{defalco2024qldm}. A class-conditioned variant places twelve-qubit circuits at the bottleneck of the denoising U-Net and as a quanvolutional layer in its encoder \citep{mauro2026qcdm}. Compared with a classical U-Net of similar size, the hybrid model improves FID (2.57 vs 7.22) and KID (0.0008 vs 0.0034) but has a lower Inception Score (1.77 vs 1.88). With the bottleneck circuits alone, FID is 7.60.

For radar change detection, a quantum circuit Born machine in copula space estimates the background distribution in SAR and InSAR data. It was trained and run on trapped-ion hardware at 20 qubits: on sparse amplitude data it is above two classical estimators (maximum F1 0.32 on the device and 0.41 in simulation, against 0.16 and 0.24), and on Gaussianised SAR and on InSAR coherence the three are level \citep{sarinsar2026qcbm}.

A classical decoder can supply spatial resolution while a small quantum latent model shapes the distribution from which it draws \citep{goodfellow2014gan,ho2020ddpm}. Of the \NGrepl\ studies comparing quantum and classical modules at the same position, \NGrb\ favour the quantum or hybrid model. The result for class-conditioned diffusion is mixed under the criteria in Section~\ref{sec:selection}. Such comparisons permit an assessment of hybrid utility but do not by themselves demonstrate it (Section~\ref{sec:evidence}); they also leave open whether training on more realistic generated satellite images improves maps of geographically separate areas. A matched classical latent module, spectral angle and reconstruction metrics for restoration, and downstream task scores for synthetic training data would connect image fidelity to that use.

\subsection{Quantum training objectives and self-supervision}
\label{subsec:ssl}

HQ-JEPA uses an 11-qubit SWAP-test fidelity between student and teacher latents as a pretraining term on paired Sentinel-1 and Sentinel-2 BigEarthNet data and evaluates the pretrained encoder, which contains no circuit, on GEO-Bench tasks \citep{hossain2026hqjepa,assran2023ijepa}. It is above its own ablation without the quantum term on every task and best of the tabulated foundation models on three of six. Two neighbouring self-supervised designs belong to other philosophies. Quantum contrastive learning for segmentation places an eight-qubit QCNN-style circuit in the representation head of a contrastive encoder and is level with a dense layer in its place, F1 0.63 against 0.64, better on one class and worse on two \citep{defonte2023contrastive}. Semi-supervised pseudo-labelling uses a quantum-kernel SVM to label hyperspectral pixels for classical classifiers \citep{shaik2022pseudo}.

Let $F$ be the overlap of Equation~\eqref{eq:overlap}. In a standard SWAP test the ancilla $Z$ expectation equals $F$, so a loss $1-\langle Z_{\mathrm{anc}}\rangle$ is a fidelity loss; $(1+\langle Z_{\mathrm{anc}}\rangle)/2$ is the ancilla-zero probability. Reviews and papers should keep these quantities distinct.

\subsubsection{Contribution of the quantum pretraining term}
Removing the fidelity term lowers downstream scores in the reported experiment. Replacing it with cosine similarity, a bilinear map, RBF or polynomial similarity, CKA, HSIC, or a learned similarity of matched capacity would test what the quantum overlap contributes. Because the deployed encoder has the same cost in either case, the comparison can focus on downstream quality for a given pretraining budget; the single reviewed study in this philosophy does not report it.

\subsection{Quantum-inspired classical methods}
\label{subsec:inspired}

Tensor-network decompositions inspired by quantum many-body representations compress hyperspectral cubes by factors of 60 to 140 \citep{otgonbaatar2023tensor}. Quantum-inspired entangled Mamba architectures have been used for HSI--LiDAR classification, with the authors arguing for mutual-information gains from a superposition-style fusion \citep{qiemamba2025}. An entanglement-style similarity between superpixels drives an unsupervised land-cover classifier that is above $k$-means and below supervised classical methods \citep{zhou2026superpixel}. These methods can scale on GPUs and may become operationally relevant before fault-tolerant QML is available; because they run entirely on classical hardware, they form the contextual branch and are excluded from the quantitative synthesis and from the analyses of hardware evidence and quantum advantage.

\subsubsection{Testing the classical representation}
For a complex-valued fusion block, a real-valued mixer of the same size gives the comparison a clear interpretation. For a matrix-product representation, the analogous control is a conventional tensor factorisation. Both experiments can run entirely on classical hardware and isolate the modelling choice that motivated the quantum analogy.

\section{Remote-sensing applications}
\label{sec:apps}

Organised by primary task, the reviewed studies are unevenly distributed. Of \Ncatscene\ studies that classify scenes, patches, or individual samples, 27 use variational circuits (Table~\ref{tab:occupancy}). All four larger method families cover scene classification, pixel-wise mapping and regression. Variational models account for two regression studies and the other three families for one each. Change detection, restoration and generation, and representation learning are sparsely populated, and several method families have no reviewed study in these tasks. By modality, \Nmodms\ studies use multispectral data, \Nmodrgb\ optical RGB or greyscale imagery, \Nmodhsi\ hyperspectral cubes, \Nmodsar\ SAR or radar, \Nmodmulti\ multiple sensors or imagery with flight data, and \Nmodother\ other observables (GNSS reflectometry, thermal infrared, index time series, and pre-extracted features).

\begin{table*}[t]
\centering
\caption{Reviewed studies by primary task and method family, classified as in Table~\ref{tab:studies}. Darker cells indicate more studies within a task--method combination. A dash marks a combination that no reviewed study occupies.}
\label{tab:occupancy}
\rowcolors{2}{}{}
\begin{tabularx}{\linewidth}{ZC{1.65cm}C{1.65cm}C{1.65cm}C{2.2cm}C{1.65cm}C{1.65cm}C{0.7cm}}
\studyheader
\tableheading{Primary task} & \tableheading{Kernel or feature map} & \tableheading{Variational model} & \tableheading{Local filter} & \tableheading{Combinatorial optimiser} & \tableheading{Generative prior} & \tableheading{Training objective} & \tableheading{All} \\
\midrule
Scene, patch and sample classification & \studycount{6} & \studycount{27} & \studycount{9} & \studycount{1} & -- & -- & 43 \\
Pixel-wise classification, segmentation and detection & \studycount{7} & \studycount{12} & \studycount{5} & \studycount{9} & -- & -- & 33 \\
Change detection & -- & \studycount{6} & \studycount{1} & -- & \studycount{1} & -- & 8 \\
Restoration, fusion and generation & -- & -- & \studycount{4} & \studycount{1} & \studycount{6} & -- & 11 \\
Regression and forecasting & \studycount{1} & \studycount{2} & \studycount{1} & \studycount{1} & -- & -- & 5 \\
Representation learning & -- & -- & -- & -- & -- & \studycount{1} & 1 \\
\midrule
\rowcolor{tablesum}All tasks & 14 & 47 & 20 & 12 & 7 & 1 & 101 \\
\bottomrule
\end{tabularx}
\end{table*}

\subsection{Scene and land-cover classification}

This is the most populated application, plausibly because a scene label tolerates aggressive compression to a short feature vector. Approaches include circuit layers and heads, quantum convolution on register-encoded images, transfer heads, circuit banks, quanvolution filters, and quantum attention \citep{otgonbaatar2022pqc,sebastianelli2022circuit,fan2024lcz,zhang2023transfer,fan2025superpixel,qucnet2026,hossain2026qmc,wang2025hqsan,mahendra2026qcnn,chalumuri2021qip}. EuroSAT alone appears in \NEuroSAT\ of the \Ncore\ studies, usually as a subset of classes, a class pair, or a downscaled version; other benchmarks include SAT-6, Overhead-MNIST, So2Sat LCZ42, PatternNet, RSI-CB, UC Merced, AID, and NWPU-RESISC45 \citep{helber2019eurosat,basu2015deepsat,neumann2020so2sat,xiong2017patternnet,li2016whu}.

The dominance appears to reflect methodological convenience more than operational demand. Many studies use random splits that permit spatial leakage, report accuracy on balanced multiclass sets, and compare against older CNNs rather than modern pretrained EO models, and \citet{aburaed2026review} observe that the gains reported for quantum and hybrid classifiers are more reliable in binary or few-class problems than in large multiclass ones. Because classical pretrained backbones exceed $98\%$ overall accuracy on EuroSAT, the remaining headroom is comparable to seed-to-seed variation that most hybrid studies do not report, so a hybrid result inside that band is uninformative about utility. Progress therefore requires a harder benchmark (Section~\ref{sec:community-benchmark}) or a different claim, such as parameter or label efficiency, measured with the rigour usually reserved for accuracy.

\subsection{Agriculture, vegetation, and environmental monitoring}

In crop monitoring, the seasonal trajectory of the observations carries much of the class information. One study used a sliding circuit on vegetation-index series to map cropland \citep{xu2024cropland}. Another inserted an eight-qubit stage into a CNN--LSTM to forecast NDVI; removing that stage changed RMSE only in the fourth decimal \citep{sun2025qcllnf}. \citet{altareslopez2026sequential} forecast NDVI 20 days ahead from Sentinel-2 observations. Full-image mean absolute percentage error was 17.0\% against 24.2\% for random forest and 25.8\% for gradient boosting, although the three models had similar $R^2$ on the balanced test set. These controls compare whole predictors. For parcel classification, tree ensembles outperformed the hybrid on cotton in a study that also applied quantum neurons to rice \citep{liliopoulos2025agri}. A mangrove-mapping study tested in countries other than those used for training \citep{lin2025mangrove}, which, unlike a random parcel split, tests transfer to unseen regions.

\subsection{Clouds, gases, fire, volcanoes, and rare events}

In UAV fire detection, adding quantum layers to a MobileViT backbone raised accuracy and recall while lowering precision \citep{danish2026hqdl}: the hybrid detected a larger share of the fires, but a smaller fraction of its alarms corresponded to fires. For operational response both figures are needed beside the accuracy score. Experiments with two- and four-qubit layers cover volcanic clouds in SEVIRI imagery and thermal activity in Sentinel-2 imagery \citep{volcanicclouds2026,volcanicthermal2026}.

Cloud masking has been addressed with different computational roles for the same product: one group estimated a quantum kernel from Landsat-8 observations \citep{miroszewski2023cloud}, and another trained an SVM on an annealer for nanosatellite imagery \citep{misra2024annealsvm}. Other applications include eruption and flood detection \citep{sebastianelli2023hyper,maity2026qvit}, cyclone-intensity classification from infrared images \citep{raut2024cyclone}, and detection of oil spills or methane signatures \citep{siddiqui2025qbn,delilbasic2026kernels}. False-alarm rate, precision--recall, and localisation error relate these comparisons to missed and false detections.

\subsection{Hyperspectral classification, change, and anomaly detection}

The loading problem is most acute for hyperspectral imagery, in which each pixel can carry hundreds of band measurements. Every full-text gate-model hyperspectral study feeds a reduced representation to circuits at most sixteen qubits wide, except the tensor-network kernels, which assign one qubit per band, are simulated up to several hundred bands, and report their main results at 50 and 75 \citep{delilbasic2026kernels}. Classification studies include QueenNet \citep{wang2026queennet}, amplitude-encoded classifiers on principal components \citep{priyanka2024hsi}, an annealer-trained SVM on a coreset \citep{otgonbaatar2022coreset}, annealer-selected bands with boosted classifiers \citep{otgonbaatar2021bands}, bare-soil kernels \citep{wijata2024soil}, kernel pseudo-labelling \citep{shaik2022pseudo}, and a quantum SVM for PRISMA scenes whose abstract names both an IBM processor and a simulator \citep{shaik2022tradeoffs}. Change detection is addressed by graph networks with pixel-level quantum branches and by QSCDNet \citep{lin2024qiegnn,lin2025qgnet,lv2025qscdnet}, and anomaly detection by a quantum defuzzifier \citep{lin2026had}. Blind unmixing of four-band images has been attempted by placing four-qubit circuits in a spectral super-resolution network ahead of a convex-geometry solver; the whole algorithm is ahead of two classical unmixing methods, and no variant isolates the circuits \citep{lin2025prime}.

Evaluation should use multiple scenes, strict spatial separation, class-specific F1, and a sweep over the number of retained components, with quantum modules compared against spectral attention, low-rank mixing, and graph kernels on the same reduced cube.

\subsection{Semantic segmentation and dense prediction}

Dense prediction tests whether quantum modules can be used beyond the classifier head, against a mature classical state of the art \citep{yuan2021segreview}. Per-pixel circuits inside deep models are unlikely to be practical in the near term, so published systems compress first or classify reduced per-pixel features. HQ-UNet places a 16-qubit non-pooling QCNN at a U-Net bottleneck on LandCover.ai \citep{hossain2026hqunet,boguszewski2021landcover,ronneberger2015unet}. HQF-Net adds quantum skip paths and a routed mixture of quantum experts guided by frozen DINOv3 features \citep{simeoni2025dinov3}, with results on LandCover.ai, OpenEarthMap, and SeasoNet \citep{hossain2026hqf,xia2023openearthmap}; removing its quantum modules lowers mIoU from 0.86 to 0.78, which is an ablation and not a replacement. Quanvolutional preprocessing before an Attention U-Net for Sentinel-1 buildings \citep{qattunet2025}, fixed filters and a quantum bottleneck for radargram segmentation \citep{ghosh2025sounder}, a circuit in the head of a contrastive encoder for unsupervised segmentation \citep{defonte2023contrastive}, three hybrid quantum CNNs compared with a CNN and a U-Net \citep{kumar2024qip}, and a hybrid QCNN for building segmentation \citep{kashtan2025building} complete the deep-network set. For SVM-based segmentation, a fidelity kernel may need a new circuit evaluation for each pixel--support-vector pair (Section~\ref{subsec:resources}), whereas an annealer that fits the coefficients of a classical SVM leaves pixel classification entirely classical \citep{miroszewski2023cloud,delilbasic2021qsvm,delilbasic2024qmsvm,delilbasic2024binary}. A closely related design, evaluated on a forensic rather than an EO dataset, is an RBM for hyperspectral segmentation whose weights are fitted on a D-Wave Advantage and which is then classical at inference \citep{mazur2025annealseg}; its computational role, an annealer used only to train a dense predictor, is not tested by any reviewed segmentation study.

A quantum bottleneck requires comparison with a parameter-matched MLP, low-rank adapter, attention bottleneck, tensor layer, and classical mixture of experts, and mean IoU should be accompanied by class-wise IoU, boundary F1, calibration, and runtime per megapixel.

\subsection{SAR, InSAR, and radar}\label{sec:maritime}

Because speckle suppression can also remove boundaries, a quantum despeckling filter \citep{mauro2024qspeckle} requires comparison with non-local, convolutional, and self-supervised methods \citep{deledalle2012sar} on edge preservation, radiometric bias, the equivalent number of looks, and a downstream detector. Filters used to recognise targets or classify scenes face a different test, since recognition can improve even if the output resembles the original image less closely \citep{naik2024sar,miller2023saropt}.

Radar supplies information that optical imagery cannot. The reviewed studies include building segmentation from Sentinel-1 \citep{qattunet2025}, radar--optical fusion and flood mapping \citep{majji2022fusion,miller2024qfusion,dixit2026flood}, and a generative model trained on trapped ions for SAR and interferometric change detection \citep{sarinsar2026qcbm}. Other groups segmented radar sounder profiles \citep{ghosh2025sounder}, formulated SAR segmentation for an annealer \citep{otgonbaatar2020sarqa}, or encoded polarimetric measurements directly as qubit states \citep{otgonbaatar2022stokes}. For SARFish vessel classification, \citet{tanner2025maritime} report test accuracies of 89.2\% with the simulated Ry1DSt kernel and 85.6\% with the RBF kernel. Both use an SVM on the same 12 principal components of real-valued chips, with regularisation tuned separately. Only this pair in their Tables~I and~III matches both the input features and the classifier type. The Laplacian kernel reached 88.4\% with nine components and kernel ridge classification. For fishing activity, the RyRz1DAlt and Laplacian kernels each reached 90.4\%, using 11 and 12 components respectively. The complex-valued encoding overfit. The observation target sets the boundary of this review. Aircraft-echo classification, where three classical models outperformed the circuit on the full test set \citep{martinez2026radar}, and RF fingerprinting of SAR satellites \citep{quasar2026} concern the aircraft or spacecraft itself.

\subsection{Restoration, enhancement, and generation}

Hyperspectral restoration is addressed by the QUEEN line, from blind restoration \citep{lin2023hyperqueen} through multi-scale super-resolution \citep{hsu2024hyperqueenmf} and adversarial training \citep{lin2024qal} to HyperKING \citep{lin2025hyperking}. Quantum image fusion with circuits of a few qubits has been proposed for band and channel merging \citep{kashtan2025fusion,kashtan2025qaoa,miller2024qfusion}, and a survey covers the area \citep{miller2024review}. Diffusion-based generation of EO imagery is class-conditioned in one study, which aims at the label bottleneck \citep{mauro2026qcdm}, and unconditional in the other \citep{defalco2024qldm}. Claims should specify the role of the quantum latent representation and test whether generated data improve a downstream model without amplifying geographic bias.

\subsection{Multisource fusion and cross-modal representation learning}
\label{subsec:fusion}

\begin{figure*}[t]
\centering
\includegraphics[width=\linewidth]{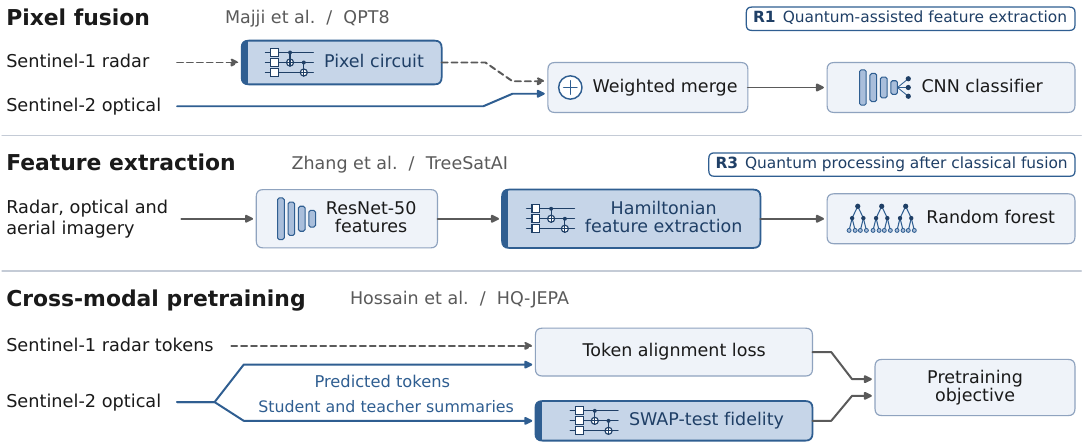}
\caption{Position of the quantum circuit in three multisensor pipelines, tagged with the fusion role of Equation~\eqref{eq:fusion-roles}; boxes with a heavy left edge mark quantum operations. QPT8 (R1): the circuit processes Sentinel-1 radar alone before the weighted pixel merge with Sentinel-2 \citep{majji2022fusion}. TreeSatAI (R3): the circuit acts on ResNet-50 features of the multisensor imagery, so any combination of the channels, whose assembly the authors do not specify, precedes it \citep{zhang2026dqfe}. HQ-JEPA (untagged): a classical loss aligns radar and optical tokens, and the fidelity circuit compares Sentinel-2 student and teacher summaries only as a pretraining objective outside the fusion path \citep{hossain2026hqjepa}. No pipeline in the figure exemplifies R2.}
\label{fig:fusion-paths}
\end{figure*}

The \Nfusion\ studies cover fusion across sensors, bands, dates, and spatial scales, as well as fusion of UAV imagery with auxiliary flight data. Only one documents a circuit that directly merges inputs, in this case two bands from a single sensor \citep{kashtan2025fusion}. Figure~\ref{fig:fusion-paths} traces three published pipelines, and Table~\ref{tab:fusion} classifies the studies by fusion level and by whether the quantum operator performs the fusion.

\begin{table*}[t]
\centering
\caption{Fusion studies by modality pair, fusion level, and fusion role (Equation~\eqref{eq:fusion-roles}): R1, quantum-assisted feature extraction; R2, direct quantum feature fusion; R3, quantum processing after classical fusion; n.d., not determined from the source description; obj., training objective only (outside R1--R3); n.a., no quantum circuit (contextual quantum-inspired branch). A dagger marks an abstract-level study. The final row marks a cell that no reviewed study occupies.}
\label{tab:fusion}
\begin{tabularx}{\linewidth}{B{3.1cm}P{2.3cm}P{4.3cm}P{2.0cm}Y}
\studyheader
\tableheading{Modalities} & \tableheading{Fusion level} & \tableheading{Quantum operation} & \tableheading{Studies by fusion role} & \tableheading{Obligatory control} \\
\midrule
Two multispectral bands; visible and infrared channels & Pixel / image (early) & A per-pixel circuit performs the merge (3--4 qubits), or a QAOA circuit chooses the infrared-channel weights & R2 \citep{kashtan2025fusion}; n.d.\ \citep{kashtan2025qaoa} & Classical pansharpening or band stacking, judged on spectral fidelity and spatial sharpness of the product, not only on downstream accuracy. \\
SAR + optical & Pixel / image (early) & Fixed circuits process the SAR channel, or SAR and optical pixels, before a merge and a deep classifier & R1 \citep{majji2022fusion,miller2024qfusion} & The identical classifier on classically fused pairs and on each sensor alone. \\
SAR + optical & Feature (intermediate) & Separate filters, filters on joint features, or relation tokens guiding attention & R1 \citep{dixit2026flood}, R3 \citep{singh2026pseudolabels}, n.d.\ \citep{ghosh2026refkunqnet}$^{\dagger}$ & Replace the filters or token generator at equal width. Include unimodal baselines. \\
Aerial + satellite, SAR + optical, two dates, or UAV frames + flight data & Feature (intermediate) & Circuit acts on classically extracted features & R3 \citep{zhang2026dqfe,liliopoulos2025agri,khalid2025fusion,rawal2026quantumfederated}, n.d.\ \citep{rybotycki2026aqml} & The same learner on the fused vector and a classical mixer of the same width on the separate streams. \\
Encoder scales, single modality & Multi-scale skip (intermediate) & Quantum modules on skip paths and routed quantum experts at the bottleneck, beside a frozen backbone & n.d.\ \citep{hossain2026hqf} & Shared frozen backbone, with classical MoE or cross-attention in place of the quantum modules. \\
Sentinel-1 + Sentinel-2 & Representation (pretraining only) & SWAP-test fidelity between student and teacher latents as a regulariser, beside a classical cross-modal alignment loss; no circuit at inference & obj.\ \citep{hossain2026hqjepa} & The classical similarity battery in place of the fidelity, with missing-modality and pairing-ratio tests. \\
HSI + LiDAR & Feature (intermediate), run classically & Superposition-style complex representation, no QPU & n.a.\ \citep{qiemamba2025} & Classical cross-attention and state-space fusion; evidence concerns inductive bias only. \\
Any & Decision (late) & Quantum combination of per-modality decisions & R2: no reviewed study & A test could encode each modality's class scores and compare the circuit with a calibrated classical combiner. \\
\bottomrule
\end{tabularx}
\end{table*}

\paragraph{Target-relevant complementarity}
For two sources $\mathbf{x}^{(1)},\mathbf{x}^{(2)}$ (sensors, dates, or encoder scales) and a target $y$, the criterion adopted here for when fusion, quantum or classical, can help is target-relevant complementarity: the information about $y$ that the second source adds to the first. If $y$ is conditionally independent of $\mathbf{x}^{(2)}$ given $\mathbf{x}^{(1)}$, the Bayes-optimal prediction from both sources equals that from $\mathbf{x}^{(1)}$ alone under any loss, so a population-level gain from fusion requires a positive conditional mutual information $I(y;\mathbf{x}^{(2)}\mid\mathbf{x}^{(1)})$; finite-capacity models can depart from this, which is one reason to compare them at fixed capacity. Mutual information, canonical correlation, or CKA \emph{between} two modality latents measures interdependence or similarity between the streams, not this quantity, and the two can point in opposite directions: two independent, uniformly distributed bits have zero mutual information with each other yet determine a target that is their exclusive-or, so that all of the information is synergistic \citep{williams2010pid}. Sentinel-1 backscatter and Sentinel-2 reflectance, which respond to different physics, can likewise have weakly correlated latents and still be highly informative together; a between-stream similarity therefore cannot decide whether fusion is meaningful. Four measurements bear on target-relevant complementarity: comparing joint and unimodal models tests whether a second stream helps; shuffling pairs at fixed capacity, with class and site distributions preserved, tests sensitivity to correspondence; withholding a modality at inference tests how the trained model handles its absence; and conditional predictive value, what the second modality adds given the first, estimates its non-redundant contribution, whose unique and synergistic parts can be separated only by a decomposition such as partial information decomposition \citep{williams2010pid}, which no reviewed study attempts. These tests establish whether fusion contributes beyond parameter growth, not what the quantum operator contributes, still less that entanglement is the mechanism: removing entangling gates changes the model family, so a gain under that ablation alone cannot identify entanglement as the physical cause, and a separable circuit and a classical mixer on the same inputs provide two controls.

\paragraph{Fusion level and fusion role}
Mapped onto the conventional fusion taxonomy \citep{hong2021multimodal}, the reviewed placements are an early-fusion merge at pixel or image level, two varieties of intermediate fusion at feature and multi-scale level, and a representation-level pretraining objective that is not fusion at inference at all. The fusion level is determined by the representation at which the sources are combined. Equation~\eqref{eq:fusion} illustrates the three levels when the quantum map $f_{\theta}$ performs the merge, with encoders $e_1,e_2$, per-source classifiers $g_1,g_2$ and a classical head $g$.
\begin{equation}
\hat{y}=
\begin{cases}
g\bigl(f_{\theta}(\mathbf{x}^{(1)},\mathbf{x}^{(2)})\bigr) & \text{early},\\[2pt]
g\bigl(f_{\theta}(e_1(\mathbf{x}^{(1)}),e_2(\mathbf{x}^{(2)}))\bigr) & \text{intermediate},\\[2pt]
f_{\theta}\bigl(g_1(e_1(\mathbf{x}^{(1)})),g_2(e_2(\mathbf{x}^{(2)}))\bigr) & \text{decision}.
\end{cases}
\label{eq:fusion}
\end{equation}
In the pretraining placement the circuit enters only the loss, and the deployed model is $g(e_1(\mathbf{x}^{(1)}),e_2(\mathbf{x}^{(2)}))$. No reviewed study performs quantum \emph{decision-level} fusion, in which a quantum operator combines independent per-modality classifiers, although compact class-score vectors would make this placement testable on hardware.

More generally, the circuit can act before, during, or after the merge. Writing $\mathbf{u}^{(s)}$ for source $s$ at the level considered ($\mathbf{x}^{(s)}$, $e_s(\mathbf{x}^{(s)})$, or $g_s(e_s(\mathbf{x}^{(s)}))$) and $m$ for a classical merge (stacking, concatenation, weighted sum, or attention), three computational roles of the circuit with respect to fusion (fusion roles) are distinguished:
\begin{equation}
\hat{y}=
\begin{cases}
g\bigl(m(f_{\theta}(\mathbf{u}^{(1)}),\mathbf{u}^{(2)})\bigr) & \text{R1},\\[2pt]
g\bigl(f_{\theta}(\mathbf{u}^{(1)},\mathbf{u}^{(2)})\bigr) & \text{R2},\\[2pt]
g\bigl(f_{\theta}(m(\mathbf{u}^{(1)},\mathbf{u}^{(2)}))\bigr) & \text{R3}.
\end{cases}
\label{eq:fusion-roles}
\end{equation}
In R1 (quantum-assisted feature extraction) $f_{\theta}$ processes one source, or each source separately, before a classical merge. In R2 (direct quantum feature fusion) $f_{\theta}$ acts jointly on representations of two or more sources that no classical operation has combined, and its output is the fused representation; this is quantum-mediated fusion. In R3 (quantum processing after classical fusion) $f_{\theta}$ acts on a representation already fused by $m$, concatenation included, since concatenation is the baseline classical feature-level fusion. Each role can occur at any level of Equation~\eqref{eq:fusion} ($g$ being the identity for R2 at decision level), and the three are not equivalent evidence: R1 and R3 test quantum processing of multimodal data within a classical fusion pipeline, and only R2 tests quantum fusion as such. A circuit that enters only a training objective lies outside R1--R3.

In Table~\ref{tab:fusion}, only the circuit merging two bands of one sensor qualifies as R2 \citep{kashtan2025fusion}. Three radar--optical pipelines process one or both streams separately before a classical merge (R1) \citep{majji2022fusion,miller2024qfusion,dixit2026flood}. The filters of \citet{singh2026pseudolabels} receive features from a common classical encoder (R3). The HQ-JEPA fidelity enters only the training objective \citep{hossain2026hqjepa}. The role remains undetermined for a circuit selecting merge weights \citep{kashtan2025qaoa}, two-date circuit search \citep{rybotycki2026aqml} and HQF-Net \citep{hossain2026hqf}. In Ref-KUNQnet, a quantum neural network generates relation tokens for cross-attention \citep{ghosh2026refkunqnet}. The abstract does not identify the first optical--SAR merge or specify whether the circuit parameters are trained. We therefore leave the fusion role undetermined and treat the variational classification as provisional.

\subsubsection{Pixel- and image-level fusion}
Fixed circuits have been used to merge two WorldView-3 bands pixel by pixel \citep{kashtan2025fusion} and to process a SAR channel before a weighted merge with optical channels \citep{miller2024qfusion}. \citet{majji2022fusion} tested several orders of processing. Their best variant, QPT8, processed Sentinel-1 pixels with a circuit, merged the result with Sentinel-2 colour bands, and passed the image to a CNN. Test accuracy reached 95.4 per cent, compared with 83.9 per cent for wavelet fusion and 83.8 per cent for weighted averaging. Neither classical baseline preserved the same RGB merge, so the comparison does not isolate the contribution of the SAR circuit. Another study used a QAOA circuit to choose the infrared-channel weights in a fusion of visible and infrared channels \citep{kashtan2025qaoa}. Because the claim concerns the merge, product quality must be evaluated (Table~\ref{tab:fusion}); where it is reported the picture is mixed, with gains in gradient-based sharpness or in MSE and losses in PSNR or SSIM against wavelet and high-pass methods.

\subsubsection{Feature-level quantum--classical fusion}
The circuit receives features from a classical encoder. Quanvolution with cross-attention between Sentinel-1 and Sentinel-2 streams for flood change mapping \citep{dixit2026flood}, Hamiltonian feature extraction on IBM hardware from ResNet-50 embeddings of TreeSatAI imagery \citep{zhang2026dqfe}, quantum neurons on concatenated SAR backscatter and optical features \citep{liliopoulos2025agri}, an automated circuit search that treats two acquisition dates as two sources \citep{rybotycki2026aqml}, and amplitude-encoded layers on combined pre- and post-event backbone features in a magazine article on fusion intelligence for satellite--ground networks \citep{khalid2025fusion} belong here. In the federated AU-AIR experiment, a classical gate combines image features and flight data before the circuit \citep{rawal2026quantumfederated}. Where the inputs are concatenated or combined before encoding (R3), the controls are a classical learner of the same size on that fused vector and a classical mixer of identical width (bilinear pooling, gated fusion, or a small MLP) on the separate reduced streams.

\subsubsection{Multi-scale skip and expert fusion}
Dense predictors fuse encoder scales. HQF-Net places quantum modules on the skip paths of a U-Net and local, global, and diagonal quantum experts at its bottleneck \citep{hossain2026hqf}. Attribution is difficult whenever a large pretrained backbone is frozen: the backbone must be shared with the classical replacement.

\subsubsection{Cross-modal self-supervised pretraining}
HQ-JEPA pretrains an encoder on paired Sentinel-1 and Sentinel-2 imagery \citep{hossain2026hqjepa}. A classical token-level loss carries the cross-modal alignment; the quantum term, a SWAP-test fidelity between the student and teacher summaries of the Sentinel-2 branch, is a regulariser used only in pretraining. The circuit is therefore a single-source similarity inside a cross-modal objective, not a fusion operator and not the cross-modal similarity itself. A fidelity placed directly between the two modalities, compared with the classical alignment loss it would replace, would test quantum-mediated cross-modal alignment during pretraining. Such a training-only objective remains distinct from R2 fusion at inference. Tests should vary the pairing ratio, assess robustness to missing modalities, and compare several classical similarity measures.

\subsubsection{Quantum-inspired multimodal entanglement}
QIE-Mamba, a contextual quantum-inspired study outside the \Nfusion\ fusion studies, encodes HSI and LiDAR in a superposition-style complex representation and reports overall accuracies on Houston2013, MUUFL, and Augsburg together with a mutual-information improvement over classical fusion \citep{qiemamba2025}. Because the computation is classical, the result is evidence about inductive bias, not about quantum processors, and calls for comparison with classical cross-attention and state-space fusion models.

\subsubsection{Fusion challenges in the reviewed architectures}
The reviewed architectures address the standard difficulties of multisensor fusion only partially. \emph{Missing modalities:} \citet{rawal2026quantumfederated} masks all but one input at a time. The AU-AIR ablation table and accompanying text give different F1 scores for the full model, so the gain over the best single input is uncertain. \emph{Misregistration:} no reviewed fusion study reports registration accuracy or sensitivity to misalignment, to which pixel-level merges are the most exposed. \emph{Heterogeneous resolutions:} explicit multi-scale fusion appears only across encoder scales of one modality \citep{hossain2026hqf}; the TreeSatAI study does not describe how its aerial, Sentinel-2, and Sentinel-1 channels are assembled \citep{zhang2026dqfe}. \emph{Conflicting observations:} Ref-KUNQnet models optical--SAR disagreement through relation tokens \citep{ghosh2026refkunqnet}. No study combines conflicting modality decisions with a circuit. \emph{Temporal mismatch:} time differences enter as the signal of bitemporal change detection \citep{rybotycki2026aqml,dixit2026flood,khalid2025fusion}, not as a nuisance, and no reviewed study reports the acquisition interval between paired sensors. \emph{Sensor reliability:} learned modality weights alone do not establish robustness to degradation of one sensor. \emph{Uncertainty propagation:} no reviewed study propagates source or measurement uncertainty to the fused output, although an R2 operator evaluated with finite shots adds estimation error to the fused representation. \emph{Cross-modal generalisation:} HQ-JEPA evaluates its cross-modally pretrained encoder on six GEO-Bench tasks \citep{hossain2026hqjepa}, a transfer across tasks rather than sensors or regions; sensor transfer is evaluated in one non-fusion study, where it reverses the ranking of two circuit widths \citep{volcanicthermal2026}.

\subsection{Regression, geometry, and planning}

Regression is addressed by \Ncatregress\ studies: annealer-trained support-vector regression of chlorophyll concentration \citep{pasetto2022qsvr}, kernel approximation on an annealer for the same variable \citep{pasetto2024kernelapprox}, a quanvolution stage for coastal turbidity \citep{mauro2025water}, and two studies of NDVI forecasting \citep{sun2025qcllnf,altareslopez2026sequential}. Bundle adjustment \citep{piatkowski2022bundle}, sensor-planning representations \citep{qsoofield2026}, and a reinforcement-learning concept for steering the spotlight beams of a cognitive SAR \citep{meyer2024cognitive}, adjacent to the reviewed studies, illustrate EO problems that are not label maps. Satellite mission planning, to which \citet{sebastianelli2026review} note that quantum algorithms have been applied \citep{rainjonneau2023mission}, is a further adjacent use case. These lines of work are thin; they suggest that combinatorial structure (matching, assignment, coverage) may suit quantum optimisation, although the one available comparison found classical QUBO solvers ahead of the annealer \citep{piatkowski2022bundle}.

\subsection{Applications with limited evidence in the reviewed literature}

The reviewed literature provides limited evidence for object detection, instance segmentation, large-scale retrieval, pansharpening, geometric registration as a learning problem, native long time-series forecasting, and foundation-model adaptation with quantum adapters. Some of these tasks are likely to be poor near-term candidates because they require dense high-resolution processing. Others, such as proposal ranking, latent matching, compact multimodal fusion, and combinatorial assignment, may be well matched to small quantum modules.

\emph{Quantum reservoir computing} feeds a sequence into the natural dynamics of a fixed quantum system and trains only a classical readout \citep{fujii2017qrc}; because no circuit parameter is optimised, it avoids the gradient-based trainability problem of Section~\ref{subsec:trainability}, and it is a candidate for long EO time series, which the reviewed studies rarely model at native length (Section~\ref{subsec:substrate}). \emph{Federated quantum learning} \citep{chen2021qfl} has been proposed for satellite--ground networks \citep{park2024qfl}. On AU-AIR, \citet{rawal2026quantumfederated} reports higher mean accuracy with a six-qubit layer than with a classical MLP (0.452 vs 0.437) but lower F1 (0.174 vs 0.263). Both trail the majority-class accuracy of 0.626. \emph{Adversarial robustness of quantum classifiers} \citep{lu2020adversarial} is relevant to operational deployment and is not evaluated by any reviewed study, although spectral perturbation and sensor drift are common in this domain. \citet{sebastianelli2026review} point to a further direction: probabilistic inversion for biophysical parameter retrieval and uncertainty quantification, inference problems that they find underrepresented beside classification.

\FloatBarrier
\section{Datasets, encodings in practice, and evaluation protocols}
\label{sec:data}

\subsection{Dataset families}

A EuroSAT patch carries one scene label, whereas a hyperspectral benchmark may assign a label to each pixel of a single scene; even when both studies report overall accuracy, their scores answer different questions.
\begin{itemize}[leftmargin=*]
\item \textbf{Small optical scenes.} EuroSAT and SAT-6 dominate feasibility studies \citep{helber2019eurosat,basu2015deepsat}, EuroSAT rarely at full size and with all ten classes.
\item \textbf{Larger scene-recognition sets.} PatternNet, RSI-CB, UC Merced, AID, NWPU-RESISC45, and So2Sat LCZ42 support more classes and urban taxonomies \citep{xiong2017patternnet,neumann2020so2sat,li2016whu}.
\item \textbf{Multisource labelled archives.} BigEarthNet and GEO-Bench-style collections, SEN1-2, SEN12-FLOOD, Ombria, DFC2020, and TreeSatAI support Sentinel-1/2 pairing and geographic diversity \citep{sumbul2019bigearthnet,geobench2023}.
\item \textbf{Dense prediction.} LandCover.ai, OpenEarthMap, SeasoNet, SemCity Toulouse, ISPRS Potsdam, 38-Cloud, and the ONERA change pairs \citep{boguszewski2021landcover,xia2023openearthmap,ruder2023seasonet}.
\item \textbf{Hyperspectral scenes.} Indian Pines, Pavia, Salinas, WHU-Hi, Hyperion change pairs, and methane-detection spectra appear as pixel-classification and change-detection beds \citep{delilbasic2026kernels,lin2024qiegnn,wang2026queennet}.
\item \textbf{SAR, geostationary, and other observables.} Capella SAR and InSAR pairs, Sentinel-1 scenes, SARFish chips, MSTAR targets, SEVIRI volcanic clouds, CYGNSS delay--Doppler maps, and radar-sounder profiles \citep{sarinsar2026qcbm,naik2024sar,tanner2025maritime,volcanicclouds2026,lin2025queen,ghosh2025sounder}.
\end{itemize}

Table~\ref{tab:datasets} relates each family to the design philosophies of the reviewed studies that use it.

\begin{table*}[t]
\centering
\caption{Dataset families and the design philosophies of the reviewed studies that use them. Entries describe the reviewed studies, not the field as a whole.}
\label{tab:datasets}
\begin{tabularx}{\linewidth}{B{6.0cm}P{3.4cm}Y}
\studyheader
\tableheading{Dataset family} & \tableheading{Typical studies} & \tableheading{Dominant $P$ / $P$ not identified} \\
\midrule
EuroSAT, SAT-6, Overhead-MNIST
& \citep{sebastianelli2022circuit,fan2024tnnls,zollner2024representation,qucnet2026}
& Variational layers and heads dominate; kernels, annealing, and device runs are rare. \\
LCZ42, PatternNet, RSI-CB, UC Merced, AID, NWPU-RESISC45
& \citep{fan2024lcz,wang2025hqsan,zhang2023transfer,chalumuri2021qip}
& Scene recognition; one leave-one-city-out test. \\
BigEarthNet, SEN1-2, SEN12-FLOOD, Ombria, DFC2020, AU-AIR
& \citep{hossain2026hqjepa,miller2024qfusion,maity2026qvit,dixit2026flood,singh2026pseudolabels,rawal2026quantumfederated}
& Pretraining, pixel-level fusion, local filters on joint features and a circuit after gated fusion. \\
LandCover.ai, OpenEarthMap, SeasoNet, Toulouse, Potsdam
& \citep{hossain2026hqunet,hossain2026hqf,delilbasic2024qmsvm,delilbasic2024binary}
& Bottleneck and skip circuits; annealer-trained SVMs on pixel features; no reviewed quantum-kernel study. \\
Indian Pines, Pavia, Hyperion pairs, methane spectra
& \citep{delilbasic2026kernels,wang2026queennet,lin2024qiegnn,otgonbaatar2022coreset}
& Kernels, variational modules, and annealers; no reviewed gate-model device run on these benchmarks. \\
Sentinel-1, SARFish, Capella, MSTAR, SEVIRI, CYGNSS
& \citep{mauro2024qspeckle,sarinsar2026qcbm,naik2024sar,tanner2025maritime,volcanicclouds2026,lin2025queen}
& Filters, a generative model on trapped ions, task-specific circuits and simulated kernels on maritime SAR chips. \\
\bottomrule
\end{tabularx}
\end{table*}

\subsection{Splits, leakage, and metrics}

Overlap between a held-out patch and a neighbouring training patch places test pixels in the training data. Even without overlap, patches from a single scene share acquisition conditions that may not hold in another region. Fitting principal components or an autoencoder before splitting introduces a third problem: test observations then help determine the features passed to the circuit. A geographic-generalisation claim therefore requires a held-out region, a spatial buffer, and a reduction refitted in each training fold; a claim about future observations requires a temporal holdout.

For paired sensors, misregistration and genuine change can both displace a boundary between images, so the registration accuracy, the interval between acquisitions, the resampling used to reconcile resolutions, and any cloud mask that affects only one stream should be reported (Section~\ref{subsec:fusion}).

The metric should match the scale of the decision: macro-F1 or balanced accuracy for imbalanced classification; class-wise IoU and boundary F1 for segmentation, since mean IoU can hide errors; precision--recall and localisation for rare-event detection; PSNR, SSIM and spectral angle for restoration; and retrieval or a linear probe for representations. Section~\ref{sec:agenda} combines these choices in a proposed suite spanning geographic transfer, hyperspectral imagery, dense prediction, fusion, and device execution, with a small classification track for continuity.

\subsection{Software}

Researchers use PennyLane, Qiskit, TensorFlow Quantum, and D-Wave Ocean \citep{bergholm2018pennylane,qiskit2024,broughton2020tfq,dwave2024}. A dense state-vector simulator stores one complex amplitude for every computational basis state, so its memory requirement doubles with each added qubit. Tensor-network simulators extend the feasible width for restricted circuits and change the computational assumptions, as in large-scale HSI kernels \citep{delilbasic2026kernels}. Papers should name the simulator, precision, and whether expectations are analytic or sampled.

\section{Hardware evidence and execution realism}
\label{sec:hw}

\begin{table*}[t]
\centering
\caption{Physical devices represented in the \Nhw\ hardware studies. The counts refer to studies. Table~\ref{tab:hardware} identifies the device and the scale reported in each source.}
\label{tab:devices}
\begin{tabularx}{\linewidth}{B{3.3cm}r P{6.3cm}Y}
\studyheader
\tableheading{Device class} & \tableheading{Studies} & \tableheading{Example from the reviewed studies} & \tableheading{What to report} \\
\midrule
Superconducting gate model & 6 & Fixed patch filters on Rigetti Aspen, feature extraction and classifier inference on IBM devices. & Active qubits, native two-qubit gates after routing, shots, and elapsed device time. \\
Trapped-ion gate model & 1 & Training a Born machine for change detection on SAR and InSAR data. & Circuit evaluations across optimiser steps, shots per setting, and the device and simulator results on the same task. \\
Quantum annealer & 10 & Boosting, SVM training, band selection, and sampling features for regression on D-Wave devices. & Logical variables, physical embedding, number of reads, anneal duration, and total access time. \\
\bottomrule
\end{tabularx}
\end{table*}

Execution on a physical device changes what a result can show: a hardware run measures the combined effects of finite sampling, device noise, and implementation choices, provided the authors attribute the task result to that run. Of the \Ncore\ studies, \Nhw\ report task results that the source attributes to a named physical device or device maker: \Nhwann\ on annealers, \Nhwsc\ on superconducting gate-model processors, and \Nhwion\ on a trapped-ion processor (Table~\ref{tab:hardware}); \Nhwabs\ of them are abstract-level studies. A further \Nhwdemo\ studies executed a demonstration circuit on a five-qubit device without reporting task results from it \citep{chalumuri2021qip,chalumuri2022sensors}, and one names a D-Wave annealing solver without naming a device \citep{liu2023annealsvm}. Two other hardware studies lie outside the review scope (Section~\ref{sec:selection}) \citep{mazur2025annealseg,piatkowski2022bundle}.

The role of the device differs by model of computation. Most annealer studies use the device to select variables or fit model weights, leaving inference classical. One instead samples features on a D-Wave processor for subsequent classical kernel regression \citep{pasetto2024kernelapprox}. On superconducting devices, the studies used circuits for feature extraction or inference. Fixed feature or filter circuits were executed on the samples \citep{henderson2021geospatial,zhang2026dqfe,siddiqui2025qbn}, and classifiers were run at inference \citep{qucnet2026,rybotycki2025xqml,gunasekar2026polsar}. One of these studies calls its device run training, but its circuit has no trainable parameters \citep{siddiqui2025qbn}. The trapped-ion Born machine was trained on the device over 300 SPSA iterations \citep{sarinsar2026qcbm}. None of the \Nfull\ full-text studies reports a supervised gate-model classifier trained on hardware.

Two further studies name an IBM processor without attributing an EO result to it: one identifies an IBM Armonk run on synthetic data but not the backend of its PolSAR results \citep{otgonbaatar2022stokes}, and the other does not distinguish its simulator and device results \citep{shaik2022tradeoffs}.

\begin{figure*}[t]
\centering
\includegraphics[width=\linewidth]{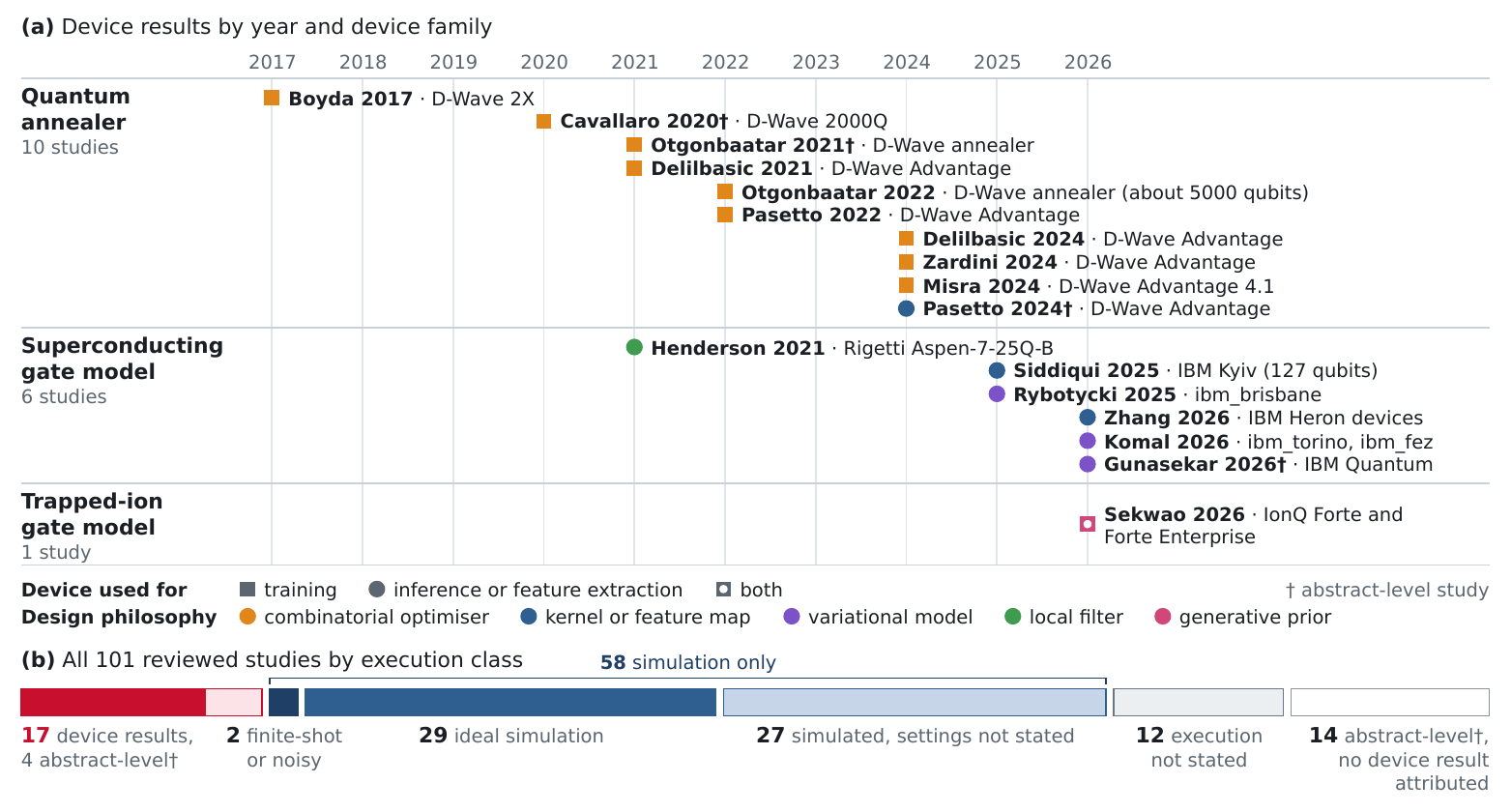}
\caption{Device results in the reviewed studies. (a) The \Nhw\ studies that report an Earth-observation result from a physical quantum device, by publication year and device family (10 annealer, 6 superconducting, 1 trapped-ion); marker shape gives the use of the device and colour the design philosophy. (b) All \Ncore\ reviewed studies by execution class, drawn to scale; $\dagger$ marks abstract-level studies, and the 14 such studies at the right have no device result attributed to them.}
\label{fig:ledger}
\end{figure*}

The three device classes in Table~\ref{tab:devices} count resources differently. A gate-model circuit can gain depth when mapped to the device topology, while one logical variable in an annealing problem may require a chain of physical qubits. Figure~\ref{fig:ledger} places every device result by year and device family and sets them against the execution class of all \Ncore\ studies.

\subsection{Location of the quantum processor}

All devices in the reviewed studies are ground-based. An onboard cloud screener that calls a remote processor must fit the downlink, queue, computation, and return trip into the time available to act. An offline codebook can remove that round trip if it covers the needed inputs, as in the nearest-block lookup of \citet{henderson2021geospatial}. Fitting the weights of a classical predictor on an annealer or using a quantum loss during training makes new predictions entirely classical \citep{otgonbaatar2022coreset,hossain2026hqjepa}.

Energy claims require similar care. Joules per shot measure only part of the cost. An end-to-end comparison should state how it allocates cooling or vacuum-system energy to the job and include the accompanying classical computation. For kernels, \citet{miroszewski2026quovadis} found fidelity-kernel values for a pair of random vectors, estimated on the 127-qubit \texttt{ibm\_brisbane} processor at 2 to 11 qubits, too inaccurate for reliable kernel estimation; their extrapolated comparison of a noiseless device with supercomputer simulation, for a projected kernel on two Indian Pines classes, places the energy crossover near 16 qubits and the runtime crossover near 30, a scale at which they describe both approaches as prohibitively costly.

The evidential value of a hardware experiment depends on its classical control, its accounting of transpiled depth and shots, and its repetition across calibration cycles. Error mitigation recovers signal at the cost of additional circuit executions \citep{temme2017em,endo2021mitigation}, and noise-induced barren plateaus limit the benefit of deeper ansatzes (Section~\ref{subsec:trainability}). Table~\ref{tab:hardware} lists the \Nhw\ studies with device results, the data that reached each device, and the task measurement obtained from it.

\begin{table*}[tp]
\centering
\caption{Reviewed studies with results from a physical quantum device, in chronological order, with the role of the device, the scale and settings each source states, and the result obtained on the device. \emph{n.s.}: not stated in the source; $\dagger$: characterised from the published abstract. Logical size is the QUBO variable count for annealers and the qubit count for gate-model devices.}
\label{tab:hardware}
\begin{tabularx}{\linewidth}{B{2.1cm}P{2.8cm}P{2.4cm}P{4.4cm}Y}
\studyheader
\tableheading{Study} & \tableheading{Device and its role} & \tableheading{Task and data} & \tableheading{Stated scale and settings} & \tableheading{Result obtained on the device} \\
\midrule
\citet{boyda2017treecover}
& D-Wave 2X; trains boosting weights
& Tree cover, NAIP aerial
& 108 and 508 variables, one qubit per variable after truncating couplings; 500--2000 anneals of $30\,\mu$s
& Validation error 9.0\% with 108 variables, level with simulated annealing on the same embedded problem, and 8.3\% with 508; 16\% and 10.0\% on a held-out tile. \\
\citet{cavallaro2020ensemble}$^{\dagger}$
& D-Wave 2000Q; trains weak SVMs
& Multispectral image classification
& ---
& Ensembles of SVMs trained on disjoint subsets small enough to embed. \\
\citet{henderson2021geospatial}
& Rigetti Aspen-7-25Q-B; evaluates fixed filter circuits
& Scene classification, SAT-4
& 25 qubits; five QAOA-structured filters, $p{=}1$, depth about 40; shots n.s.; blocks not processed in the access window are mapped to the nearest processed block
& About 70\% for both the quanvolutional network and a CNN with a convolution layer in its place, the CNN slightly ahead; means of ten networks. \\
\citet{otgonbaatar2021bands}$^{\dagger}$
& D-Wave annealer; band selection and boosted classifiers
& HSI classification, Indian Pines
& ---
& Accuracy reported as on a par with conventional classifiers, better in some instances. \\
\citet{delilbasic2021qsvm}
& D-Wave Advantage; trains a binary SVM
& Building classification, SemCity Toulouse
& 100 logical variables (50 samples); reads and embedding size n.s.
& OA 0.874, F1 0.734 against 0.876, 0.697 for the classical SVM. \\
\citet{otgonbaatar2022coreset}
& D-Wave annealer (about 5000 qubits); trains a weighted SVM
& HSI class pairs, Indian Pines
& Coresets of 33--125 points on two principal components; variables and reads n.s.
& Same accuracy as the classical solver on five of six class pairs, 0.92 against 0.90 on the sixth. \\
\citet{pasetto2022qsvr}
& D-Wave Advantage; trains a support-vector regressor
& Chlorophyll regression, SeaBAM
& 150 logical variables (25 samples); 40 solutions per run combined; ten runs
& Test MSE 10.7--11.4 against 8.4 for the classical regressor; the letter version, with a hybrid solver added, describes the results as comparable and in some cases better. \\
\citet{delilbasic2024qmsvm}
& D-Wave Advantage; trains a multiclass SVM
& Land cover, Toulouse and Potsdam
& 60 samples per QUBO; 1000 reads; $200\,\mu$s anneal; embedding size n.s.
& Best accuracy over five runs 0.880 / 0.781 against 0.912 / 0.856 for a one-vs-one SVM on all samples. \\
\citet{delilbasic2024binary}
& D-Wave Advantage; trains local SVMs
& Land cover, Toulouse and Potsdam
& 144 and 160 logical variables per model; 1000 reads; $200\,\mu$s anneal
& Between 6.0 points below and 0.6 points above classically trained local SVMs. \\
\citet{misra2024annealsvm}
& D-Wave Advantage 4.1; trains an SVM
& Cloud detection, INS-2B
& n.s.
& OA 0.922 against 0.885 for a classical SVM on one test image. \\
\citet{pasetto2024kernelapprox}$^{\dagger}$
& D-Wave Advantage; samples features that approximate a kernel
& Chlorophyll regression, two datasets
& ---
& On average comparable to classical kernel regression and to classical random features. \\
\citet{siddiqui2025qbn}
& IBM Kyiv (127 qubits); evaluates a fixed feature circuit
& Oil-spill patches
& 48 qubits; two transpiler optimisation levels; shots n.s.
& The circuit alone gives accuracy 0.96--0.97 and AUC 0.58 on the device, against 0.95 and 0.58 on the simulator. \\
\citet{rybotycki2025xqml}
& \texttt{ibm\_brisbane}; inference on 1815 samples
& Change detection, ONERA
& 8 qubits; depth 44 and 21 ECR gates after transpilation; 1024 shots; 14 hours of device time
& After relabelling, 56.7\% on device against 67.4\% in simulation using the same untrained quantum layer. The authors estimate the run at 82{,}000 USD at list prices. \\
\citet{zhang2026dqfe}
& IBM Heron devices; feature extraction for every sample
& Tree genus, TreeSatAI subset
& 120 of 156 qubits, and all 156; one circuit per sample; shots n.s.
& 86.0--87.0\% at 120 qubits and 81.0\% at 156, against 84.0\% and 79.5\% for a random forest on the classical features. \\
\citet{qucnet2026}
& \texttt{ibm\_torino}, \texttt{ibm\_fez}; inference with circuits trained in simulation
& Scene classification, AID and two further sets
& 16 circuits of 4 qubits; depth 43 after transpilation; 512 shots per image
& AID 77.5\% and 76.2\% on the devices against 88.8\% in noiseless simulation and 86.3\% without the circuits. \\
\citet{sarinsar2026qcbm}
& IonQ Forte and Forte Enterprise; training and inference
& SAR change detection, Capella pair
& 20 qubits; 50 one- and 28 two-qubit gates; 300 SPSA iterations at 5000 shots; $10^{5}$ shots at inference
& Maximum F1 0.32 against 0.16 and 0.24 for two classical estimators; 0.41 in ideal simulation. \\
\citet{gunasekar2026polsar}$^{\dagger}$
& IBM Quantum; frozen model at inference
& Vehicle recognition, polarimetric SAR
& 4 qubits for local relations and 6 for global context, 20 held-out chips
& Accuracy 75\% on hardware and 80\% in exact simulation on the same chips, a difference of one correct prediction. \\
\bottomrule
\end{tabularx}
\end{table*}

Table~\ref{tab:hardware} distinguishes device measurements from the corresponding simulations. Annealer-trained models match or trail their classical counterparts on the same reduced problem; where one is ahead, it is on a single test image or a single class pair. All three variational classifiers lost accuracy on gate-model devices relative to simulation \citep{qucnet2026,rybotycki2025xqml,gunasekar2026polsar}. One comparison used identical untrained weights on both backends \citep{rybotycki2025xqml}. The trapped-ion Born machine kept its lead over two classical estimators at a lower maximum F1 than in ideal simulation \citep{sarinsar2026qcbm}; one fixed feature circuit gave the same reported AUC and slightly different accuracy on device and simulator \citep{siddiqui2025qbn}; and the one quanvolutional network run on a device was level with, or slightly behind, its convolutional counterpart \citep{henderson2021geospatial}. Reporting of device settings varies: the number of shots is missing in three of the six full-text gate-model and trapped-ion studies, the number of reads in three of the seven full-text annealer studies, and the size of the minor embedding in all of those but the earliest.

\section{Evidence quality, reproducibility, and quantum utility}
\label{sec:evidence}

\subsection{Three levels of claim}

\begin{figure*}[t]
\centering
\includegraphics[width=\linewidth]{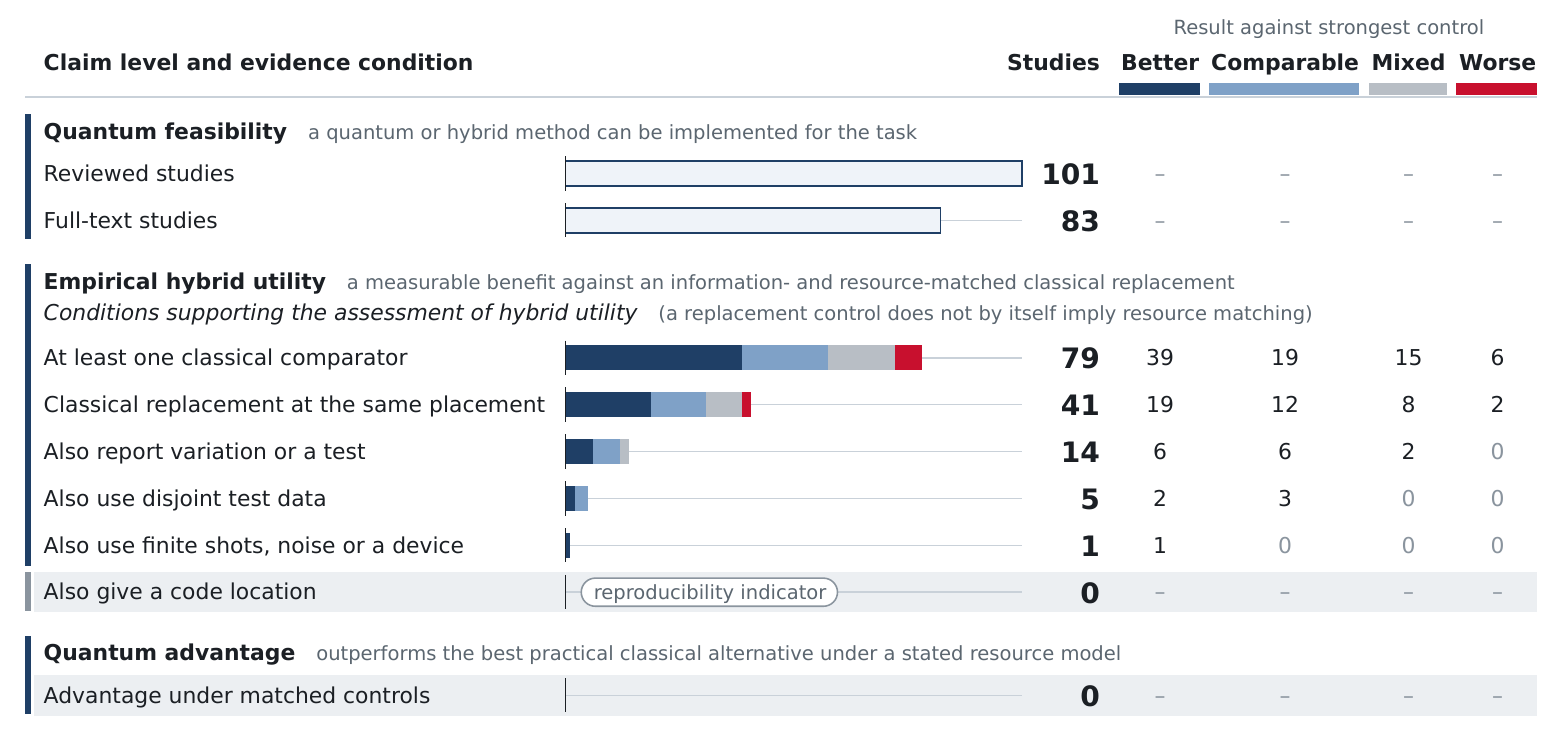}
\caption{The three levels of claim and the number of reviewed studies that remain as the evidence conditions are applied in turn. The conditions grouped under empirical hybrid utility support its assessment but do not demonstrate it: a same-placement replacement does not by itself imply matched capacity or resources, and a code location indicates reproducibility rather than a scientific precondition for utility or advantage. Bar length is proportional to the count; from the first classical comparator downwards each bar is divided by the reported result against the study's strongest control. Variation or a test refers to dispersion or a statistical test across repeated runs or folds. No study satisfying all the preceding cumulative evidence conditions also provides a code location, and no reviewed comparison establishes quantum advantage under matched controls.}
\label{fig:ladder}
\end{figure*}

\emph{Quantum feasibility} means a quantum or hybrid method can be implemented for the task. \emph{Empirical hybrid utility} means the quantum component provides a measurable benefit under a fair design: accuracy, parameter efficiency, robustness, or another relevant property, against an information- and resource-matched classical replacement. \emph{Quantum advantage} requires outperforming the best practical classical alternative under a stated resource model \citep{huang2021power,huang2022theory,liu2021kernel,otgonbaatar2024review}. The reviewed studies establish feasibility for every branch; the evidence for utility depends on the control behind each reported comparison, which this section assesses. Table~\ref{tab:status} summarises the evidence by design philosophy and Table~\ref{tab:controls} by the strength of the control. Figure~\ref{fig:ladder} shows how many studies remain as each evidence condition is added. These conditions support the assessment of hybrid utility but do not demonstrate it: a same-placement replacement permits attribution to the quantum component without by itself matching capacity or resources (Section~\ref{sec:selection}), and a code location indicates reproducibility rather than a scientific precondition for utility or advantage.

\begin{table*}[t]
\centering
\caption{Hardware execution, classical comparisons, and reported outcomes by method family.}
\label{tab:status}
\rowcolors{3}{}{tableband}
\begin{tabularx}{\linewidth}{Z *{10}{r}}
\studyheader
 & \multicolumn{2}{c}{\tableheading{All studies}} & \multicolumn{4}{c}{\tableheading{Full-text studies}} & \multicolumn{4}{c}{\tableheading{Result against strongest control}} \\
\cmidrule(lr){2-3}\cmidrule(lr){4-7}\cmidrule(lr){8-11}
\rowcolor{tablehead}
\tableheading{Method family} & \tableheading{Total} & \tableheading{Device} & \tableheading{Total} & \tableheading{Swap} & \tableheading{Repeat} & \tableheading{Realism} & \tableheading{Better} & \tableheading{Similar} & \tableheading{Mixed} & \tableheading{Worse} \\
\midrule
Kernel or fixed feature map & 14 & 3 & 10 & 5 & 5 & 2 & 3 & 4 & 2 & 0 \\
Variational model & 47 & 3 & 41 & 19 & 11 & 3 & 20 & 9 & 8 & 1 \\
Local filter & 20 & 1 & 18 & 8 & 2 & 4 & 11 & 3 & 2 & 2 \\
Combinatorial optimiser & 12 & 9 & 9 & 6 & 1 & 7 & 1 & 3 & 2 & 3 \\
Generative prior & 7 & 1 & 4 & 3 & 1 & 1 & 3 & 0 & 1 & 0 \\
Training objective & 1 & 0 & 1 & 0 & 0 & 0 & 1 & 0 & 0 & 0 \\
\midrule
\rowcolor{tablesum}All & 101 & 17 & 83 & 41 & 20 & 17 & 39 & 19 & 15 & 6 \\
\bottomrule
\end{tabularx}
\par\smallskip{\footnotesize\raggedright Each entry counts studies (Table~\ref{tab:studies}). A swap uses a classical replacement at the same position on the same inputs. Repeat requires multiple runs or folds with dispersion or a test. Realism requires finite shots, a noise model, or device results. The four outcome columns cover only studies with a classical comparator.\par}
\end{table*}

\begin{table*}[t]
\centering
\caption{Classical controls and reported outcomes in the \Nfull\ full-text studies.}
\label{tab:controls}
\begin{tabularx}{\linewidth}{Z rrrrr}
\studyheader
\tableheading{Strongest control} & \tableheading{Studies} & \tableheading{Better} & \tableheading{Comparable} & \tableheading{Mixed} & \tableheading{Worse} \\
\midrule
Classical replacement at the same placement & 41 & 19 & 12 & 8 & 2 \\
Ablation removing the quantum module & 17 & 7 & 4 & 5 & 1 \\
Other classical models only & 21 & 13 & 3 & 2 & 3 \\
No classical comparator & 4 & -- & -- & -- & -- \\
\midrule
\rowcolor{tablesum}All full-text studies & 83 & 39 & 19 & 15 & 6 \\
\bottomrule
\end{tabularx}
\par\smallskip{\footnotesize\raggedright Each study enters the table total once. The \Nnone\ studies without a classical comparator have no direction of comparison.\par}
\end{table*}

A stronger encoder or a larger optimisation budget can raise accuracy even if the quantum module contributes nothing. Two comparisons separate these effects: the first holds the input and placement fixed and replaces the circuit with a classical module; the second compares the complete model with the strongest practical classical pipeline under the deployment budget. A quantum bottleneck may outperform a small multilayer perceptron in the first comparison while a different classical architecture outperforms it in the second.
The hybrid model is written as $g\circ f_{\theta}\circ e$, where $e$ collects the classical stages before the placement $L$ and $g$ those after it. The first comparison replaces $f_{\theta}$ with a classical module $c_{\varphi}$ of matched output size and budget, retrains, and reports for a metric $a$ over $N_{\mathrm{s}}$ paired runs
\begin{equation}
\begin{gathered}
\bar{\Delta}=\frac{1}{N_{\mathrm{s}}}\sum_{r=1}^{N_{\mathrm{s}}}\bigl[a_r(g\circ f_{\theta}\circ e)-a_r(g\circ c_{\varphi}\circ e)\bigr],\\
\mathrm{se}(\bar{\Delta})=\sigma_{\Delta}/\sqrt{N_{\mathrm{s}}},
\end{gathered}
\label{eq:replacement}
\end{equation}
where $\sigma_{\Delta}$ is the sample standard deviation of the paired differences. The margin is resolved when $\lvert\bar{\Delta}\rvert$ exceeds the two-sided 5 per cent Student-$t$ multiple of $\mathrm{se}(\bar{\Delta})$ with $N_{\mathrm{s}}-1$ degrees of freedom, about 2.1 for twenty runs and 2.8 for five. An ablation compares with $g\circ e$ instead, and a comparison with other models changes $e$ and $g$ as well.

The $t$ criterion assumes independent pairs and approximately normal paired differences, which is most plausible for training runs that differ only in the random seed. Cross-validation folds share training data, so their differences are correlated and the naive test tends to be anti-conservative; a corrected resampled $t$-test, or seeds reported separately on a fixed split, is preferable. For geographic generalisation the independent units are scenes or regions rather than spatially autocorrelated pixels, and a scene- or region-level (block) bootstrap confidence interval for $\bar{\Delta}$ is more appropriate than a test that treats pixels as independent.

Most studies run at most one of the two comparisons. Matching parameter counts alone leaves memory use, optimisation effort, and inference cost unmatched: a frozen encoder with 300 million parameters processes every input, however few weights are updated, so total and trainable parameters should be reported separately.

\subsection{Findings of the comparative analysis}

\paragraph{Controls} Of the \Nfull\ full-text studies, \Nanycmp\ report at least one classical comparator. Of these, \Nrepl\ contain a classical replacement of the quantum module at the same placement and on the same inputs, the control this survey treats as the minimum for attributing a difference to the quantum component; \Nabl\ contain only an ablation that removes the module, which confounds its contribution with the capacity it adds; and \Nother\ compare only with other classical models, in many cases with figures taken from the literature rather than retrained.

\paragraph{Directions} Against their strongest control, \Ndb\ studies report a better result, \Ndc\ a comparable one, \Ndm\ a mixed one, and \Ndw\ a worse one (Table~\ref{tab:controls}); of the \Nrepl\ replacement studies, \Nrb\ are better, \Nrc\ comparable, \Nrm\ mixed, and \Nrw\ worse. The fractions reporting a gain are \Nrb/\Nrepl{} for replacement, 7/\Nabl{} for ablation, and 13/\Nother{} for other classical comparisons. Different studies contribute to each fraction, so these counts cannot measure the effect of tightening a control. The descriptive categories in Section~\ref{sec:selection} give each study equal weight. Restricting the replacement studies to the \Nreplstat\ that also report dispersion or a test across runs or folds gives \Nreplstatb\ gains, \Nreplstatc\ comparable results, \Nreplstatm\ mixed results, and none worse. The share of gains is \Nrb/\Nrepl{} (46 per cent) overall and 6/\Nreplstat{} (43 per cent) in this subset. The share of comparable results rises from \Nrc/\Nrepl{} (29 per cent) to 6/\Nreplstat{} (43 per cent). The subset is small and not a random sample, so the comparison is descriptive. Four of the six gains belong to one line of work on quantum convolution over small register-encoded images \citep{fan2024tnnls,fan2024lcz,fan2025superpixel,multitask2026hq}, and in the two of those papers that also run deeper classical networks the margins against them fall to within one point on seven of eight datasets. When test data disjoint from the training data are required as well, \Nreplstatdisj\ studies remain: \Nreplstatdisjc\ kernel studies, all level \citep{miroszewski2023cloud,wijata2024soil,delilbasic2026kernels}, and \Nreplstatdisjb\ that report a gain \citep{fan2024lcz,sarinsar2026qcbm}. Only \Nallfour\ study combines a replacement control, dispersion across runs, disjoint test data, and a device result \citep{sarinsar2026qcbm}, and its repeatability and disjoint-data results come from simulation, so those checks do not validate the hardware gain.

\paragraph{Margins and their uncertainty} Where dispersion is reported, it is of the order of the margins, as in the two kernel comparisons of Table~\ref{tab:comparative} \citep{miroszewski2023cloud,delilbasic2026kernels} and for a quanvolution filter on SAR targets, 0.95$\pm$0.017 against 0.96$\pm$0.012 \citep{naik2024sar}. Where it is not reported, margins well under one point are common: 0.1 to 0.3 points over an ablation in hyperspectral change detection \citep{lin2024qiegnn}, 0.002 AUC in anomaly detection \citep{lin2026had}, and the fourth decimal of RMSE in NDVI forecasting \citep{sun2025qcllnf}. A single-run margin of that size is consistent with feasibility but provides no evidence of utility.

\paragraph{Reporting} Of the \Nfull\ studies, \Nstat\ report repeated runs or folds with a dispersion measure or a test, \Nstatmean\ report repetition as a mean only, and \Nstatnone\ report a single run or do not say. At least one result with finite shots, a noise model, or a device is given by \Nreal\ studies; the others rest on analytic or unspecified simulation, and \Nnx\ do not state how their circuits were executed. Test data disjoint from the training data in space, time, or sensor are used by \Ndisj\ studies, and \Ncode\ studies give a code location, including one for data extraction and splits \citep{tanner2025maritime} (\citet{sebastianelli2026review} report that only 4 per cent of the articles they surveyed provide code or circuit specifications, a figure with a different denominator and a broader definition than ours). The encoding is named in all but \NEns\ studies and the circuit width in most; what is usually missing is the cost side: shots, transpiled depth, total circuit calls, and run time. No full-text study combines a replacement control, dispersion or a test, disjoint test data, a finite-shot, noisy or device result, and a code location.

\paragraph{Unfavourable results} The reviewed literature contains results against the quantum model, stated plainly by their authors. The quantum model is behind its strongest control in \Ndw\ studies: annealer-trained regression \citep{pasetto2022qsvr}, annealer-trained local SVMs that trail classically trained ones by one to six points in four of eight comparisons and are within a point in the rest \citep{delilbasic2024binary}, a single-step annealer SVM against a standard solver \citep{delilbasic2024qmsvm}, a random quanvolution filter in front of VGG16 \citep{miller2023saropt}, a fixed row-wise feature extractor that is level with cited CNNs on two datasets and 5.7 points behind on the third \citep{chalumuri2021qip}, and a change-detection classifier that was also run on a device \citep{rybotycki2025xqml}. Mixed results include projected quantum features that lose 25 points on real labels \citep{gupta2025potential}, a feature stage that increases accuracy for three classifiers but lowers AUC for all six \citep{siddiqui2025qbn}, and a four-qubit model that wins in-domain and loses under sensor transfer while its two-qubit variant is level in-domain and best under transfer \citep{volcanicthermal2026}. These results are informative because the comparator and the conditions are stated. Systematic reporting of unfavourable outcomes is essential for establishing the practical limitations and applicability of QML methods.

\subsection{Comparisons stated with their conditions}

Two gains of the same size can mean different things if one comes from replacing a mixer and the other from changing the whole model. Table~\ref{tab:comparative} follows eleven comparisons, including device examples, from their inputs to the reported result. The last column states what each control permits attributing to the quantum component.

\begin{table*}[!t]
\centering
\caption{Eleven comparisons from the reviewed studies, stated with their conditions. Figures are as reported by the authors; no accuracies are pooled.}
\label{tab:comparative}
\begin{tabularx}{\linewidth}{B{1.5cm}P{3.9cm}P{2.7cm}P{4.2cm}Y}
\studyheader
\tableheading{Study} & \tableheading{Data and quantum intervention} & \tableheading{Control} & \tableheading{Reported outcome} & \tableheading{What the comparison can attribute} \\
\midrule
\citet{miroszewski2023cloud}
& Landsat-8 38-Cloud, four features per superpixel; 4-qubit feature maps tuned by kernel-target alignment; simulated
& RBF-kernel SVM on the same four features
& 0.911$\pm$0.031 against 0.919$\pm$0.010 at $N{=}1280$, 20 training sets; no significant difference; RBF ahead at small $N$
& Both kernels receive the same features. The test leaves the accuracy difference unresolved. Finite-shot and device performance remain open. \\
\citet{delilbasic2026kernels}
& Indian Pines and methane spectra; fidelity kernel with one qubit per band, tabulated at 50 and 75 bands and simulated up to 426, tensor-network contraction
& RBF-kernel SVM on the same bands, same tuning budget
& 78.0$\pm$6.2 against 72.0$\pm$5.0\% (binary), 83.3 against 82.6\%, 58.5 against 55.1\%; Wilcoxon $p\ge0.06$
& A kernel comparison at a spectral width no reviewed state-vector study reaches, level within dispersion; the kernel is classically simulable by construction. \\
\citet{gupta2025potential}
& Sentinel-2 pixels, PCA to 4; projected features from Trotterised Hamiltonian evolution, 5 qubits, ideal simulation
& The same classifiers on the PCA features
& SVM 0.68 against 0.93 on the original labels; 0.91 against 0.68 on labels engineered for the quantum map
& A stated loss on the EO task, and a constructive description of the label structure a quantum map would need. \\
\citet{zhang2026dqfe}
& TreeSatAI five-genus subset, 1000 training and 200 test samples; Hamiltonian feature extraction on IBM devices, 120 and 156 qubits
& Random forest on the ResNet features that parameterise the circuits
& 86.0 and 87.0 on two devices against 84.0\% (120 qubits), 81.0 against 79.5\% (156); 82.0 against 81.0\% at 15 simulated qubits, where the ResNet-50 classifier itself reaches 82.5\%
& A reported gain on hardware beyond state-vector width. One value per configuration on 200 samples, no dispersion, no classical feature map of equal size, and no classical simulation of the circuits. \\
\citet{fan2025superpixel}
& Overhead-MNIST, So2Sat LCZ42, SAT-6; superpixel register encoding, 12 qubits, 144 circuit parameters; analytic simulation
& CNN layers in place of the circuit in the same pipeline (218 parameters); deeper CNNs
& 0.913 against 0.886, 0.914 against 0.882, 0.952 against 0.920 over three runs; within one point of DenseNet
& A gain over a same-placement CNN across three runs on $32\times32$ inputs in noiseless simulation. The margin narrows against deeper classical models. \\
\citet{qucnet2026}
& Seven scene datasets; sixteen 4-qubit circuits between encoder and classifier; trained in simulation, inference on two IBM devices at 512 shots
& The same network without the circuits
& $+0.5$ to $+3.5$ points in simulation; on AID 77.5 and 76.2\% on the devices against 88.8\% simulated and 86.3\% without the circuits
& An ablation gain in simulation that does not survive execution on the devices, where accuracy falls below that of the network without the circuits. \\
\citet{rybotycki2025xqml}
& ONERA change pairs; amplitude embedding, 8 qubits; inference on \texttt{ibm\_brisbane}, 1815 samples at 1024 shots
& A classical network from the literature; the same model simulated
& 0.74 in simulation, about 15 points below the classical network; 56.7\% on the device against 67.4\% simulated, with an untrained layer
& The same untrained layer ran on both backends. After relabelling, hardware accuracy was 10.7 points lower. The run took 14 hours for 6\% of the test set. \\
\citet{boyda2017treecover}
& NAIP aerial, 4 bands; boosting weights over 108 and 508 stumps chosen on a D-Wave 2X
& Simulated annealing on the same embedded problem; an MLP on the same features
& Validation error 9.0\% (108 stumps), level with simulated annealing, and 8.3\% (508); 16\% and 10.0\% on a held-out tile; the MLP is better in validation and worse on the tile
& The device optimises a classical ensemble as well as a classical heuristic does; nothing is attributed to a quantum representation. \\
\citet{pasetto2022qsvr}
& SeaBAM chlorophyll regression, 25 training samples; SVR dual as a 150-variable QUBO on a D-Wave Advantage
& Classical SVR with the same kernel and data
& Test MSE 10.7--11.4 against 8.4, mean of ten runs
& A stated loss on the same problem in the conference report; the training set is bounded by what the annealer can embed. The letter version of the study describes the results as comparable \citep{pasetto2022grsl}. \\
\citet{ghosh2025sounder}
& Radar-sounder radargrams from two ice sheets; fixed 4-qubit filters and a bottleneck variant; 512 shots, simulated
& Dense layers in place of the bottleneck circuit; for the filter variant, the same network without the quantum feature maps
& Across ice sheets, OA gains of 3.6 and 6.1 points for the four-layer filter, 5.7 and 0.3 for the bottleneck. Within 1.2 points on single-site and pooled splits
& A finite-shot comparison with a same-position control for the bottleneck variant and an ablation for the filter variant, with a geographic transfer test; single runs. \\
\citet{sarinsar2026qcbm}
& Capella SAR pair and an InSAR pair; 20-qubit Born machine as background estimator, trained and run on trapped ions
& Two classical estimators at the same position in the pipeline
& Maximum F1 0.32 on the device and 0.41 simulated against 0.16 and 0.24 on sparse data; level on Gaussianised SAR and InSAR
& The device gain is specific to sparse SAR data. The model is refitted for each image pair. Repeated runs and transfer were tested in simulation. \\
\bottomrule
\end{tabularx}
\end{table*}

Four observations follow from a critical reading of the reviewed studies.
\begin{enumerate}[leftmargin=*]
\item With the same input features, \NKrc\ kernel studies report comparable results \citep{miroszewski2023cloud,wijata2024soil,rodriguez2024nqk,delilbasic2026kernels}. The SARFish study reports higher vessel-classification accuracy with a quantum kernel than with an RBF kernel on one test split \citep{tanner2025maritime}.
\item Annealer-trained models carry most of the hardware evidence and, with one exception on a single test image, are level with or behind classical solvers of the same problem (Section~\ref{sec:hw}).
\item Variational and local-filter models report most of the gains, in simulation, typically by a few points on small or downscaled data, with margins that narrow against stronger classical baselines; the two full-text studies of variational classifiers on gate-model devices report accuracy losses of 9 to 13 points relative to simulation \citep{qucnet2026,rybotycki2025xqml}. The abstract-level vehicle study reports a five-point loss on 20 chips \citep{gunasekar2026polsar}.
\item Dense prediction, generation, and self-supervision are architecturally richer and evidentially thinner: their controls are mostly ablations or other models rather than replacements, and gains arrive together with large classical backbones.
\end{enumerate}

\subsection{Recommended evidence framework}

The minimum experimental and reporting standards are listed with the recurring pitfalls they address in Table~\ref{tab:evidence} (Section~\ref{sec:challenges}). Table~\ref{tab:assessment} complements them with a qualitative guide for judging the evidence a study provides: each of ten criteria is described at inadequate, partial, and strong levels, without a numerical score or a ranking of the reviewed studies. The comparative analysis above applies its baseline, resource-matching, statistics, noise-and-hardware, and reproducibility criteria to every full-text study; the remaining criteria require case-by-case judgement by authors and reviewers. An item a paper does not give should be marked \emph{not stated}, and a criterion that does not apply to the study's declared claim \emph{not applicable}; neither should be converted into a low judgement of the study's quality. The criteria are not compensatory: a strong dataset or clear circuit does not offset an unmatched classical baseline, and the level of claim is set by the comparison and resource controls, not by an aggregate label.

\begin{table*}[t]
\centering
\caption{Qualitative guide for assessing the completeness of evidence. The columns describe conditions rather than scores; assessment requires reading the full source. Reporting items are listed in Table~\ref{tab:evidence}.}
\label{tab:assessment}
\begin{tabularx}{\linewidth}{B{2.25cm}P{3.8cm}P{4.25cm}Y}
\studyheader
\tableheading{Criterion} & \tableheading{Inadequate} & \tableheading{Partial} & \tableheading{Strong} \\
\midrule
EO relevance & Generic imagery presented as EO & EO data used as a generic image set & EO task with a stated operational or scientific motivation \\
Dataset realism & Toy subset or a single small scene & One standard benchmark at benchmark resolution & Multiple scenes, sensors, or operational tiles with geographic diversity \\
Quantum module clarity & Circuit not specified & Qubit count and layer count given & Circuit can be reconstructed from the paper alone \\
Placement transparency & Placement inferable only from a figure & Placement stated & Placement stated and compared with at least one alternative placement \\
Baseline strength & No classical baseline, or a weak one & Reasonable baseline, but on different inputs & Current baseline with the hybrid's inputs, splits, and tuning effort \\
Resource matching & Quantum parameters counted alone & Full parameter count including the backbone & Replacement at the same placement matched in capacity and compute \\
Statistics & Single run & Repeated runs, mean only & Margin resolved by an interval or test suited to the resampling scheme (Eq.~\ref{eq:replacement}) \\
Noise and hardware & Ideal state-vector simulation & Finite-shot or noise-model simulation & Physical device, repeated across calibration cycles \\
Reproducibility & Nothing released & Code or configurations released & Released material sufficient to rerun the experiment \\
Claim discipline & Advantage claimed from a simulated comparison & Claims partly separated & Claim limited to the level its controls support, with limits stated \\
\bottomrule
\end{tabularx}
\end{table*}

Replacement controls should sit at the same placement $L$: MLP, bilinear, and random-feature heads for classifiers; for a variational classifier, also the kernel machine built on the same quantum embedding, since for a fixed embedding, kernel training is guaranteed to reach a model at least as good on the regularised training objective as the variational readout \citep{schuld2021kernels}, which separates what the embedding contributes from what the trained measurement adds; RBF and learned kernels for quantum kernels; low-rank, attention, and compact convolution for bottlenecks; cosine, CKA, HSIC, and learned similarities for fidelity losses.

\subsection{Synthesis by research question}
\label{sec:answers}

Table~\ref{tab:rqs} states the principal finding for each of the eight research questions of Section~\ref{sec:scope}, with at most two key figures and the section that develops it.

\begin{table*}[t]
\centering
\caption{Synthesis of findings for RQ1--RQ8. Counts on controls and reporting refer to the \Nfull\ full-text studies; detailed counts are given in the sections cited. Device times are illustrative shot-execution estimates, not measured processing times.}
\label{tab:rqs}
\begin{tabularx}{\linewidth}{>{\bfseries}lYl}
\studyheader
\tableheading{RQ} & \tableheading{Finding supported by the reviewed studies} & \tableheading{Section} \\
\midrule
1 & Six design philosophies are represented among the \Ncore\ reviewed studies, led by variational models (\NPV) and local filters (\NPF); three quantum-inspired classical studies form a separate contextual branch. How often a philosophy is used reflects ease of implementation more than strength of evidence. & \S\ref{sec:tree}, \S\ref{sec:methods} \\
2 & Scene, patch, and sample classification dominates (\Ncatscene\ studies), followed by pixel-wise mapping (\Ncatdense); multispectral and RGB imagery predominate. The reviewed studies provide limited evidence on object detection, instance segmentation, retrieval, learned registration, long time series, regression, representation learning, and foundation-model adaptation. & \S\ref{sec:apps}, \S\ref{sec:data} \\
3 & Observations are reduced classically (PCA, autoencoders, pretrained backbones, downscaling, patches, or per-band statistics) before encoding; angle encoding is the most common (\NEangle\ studies), and \NEns\ studies do not state the encoding. & \S\ref{subsec:encoding} \\
4 & Ten placements recur; placement determines what a comparison can attribute to the circuit and the device time required. Illustrative shot-execution estimates for inference on one Sentinel-2 tile (1,000 shots per circuit, 10,000 shots per second, one device) are about 50 minutes for an encoder bottleneck, 35 days for a local filter, 140 days for a per-pixel circuit, and 38 years for a pixel-wise kernel with 100 support vectors (Table~\ref{tab:throughput}). & \S\ref{sec:tree}, \S\ref{subsec:resources} \\
5 & Feasibility is documented for all six philosophies; evidence for utility is limited. Of the \Nrepl\ studies with a same-placement replacement (a control that is not by itself resource-matched), \Nrb\ report a gain, concentrated in simulations on small or downscaled data. No reviewed comparison establishes quantum advantage under information- and resource-matched controls. & \S\ref{sec:evidence} \\
6 & Ideal or unspecified simulation predominates. Device results are reported by \Nhw\ of the \Ncore\ studies, mostly on annealers used for fitting or selection rather than inference; device execution dates from the earliest reviewed study (2017). & \S\ref{sec:hw} \\
7 & Reporting of uncertainty and cost (shots, transpiled depth, circuit calls, run time) is incomplete: \Nstat\ studies report dispersion or a test across runs or folds. No full-text study combines this with a replacement control, disjoint test data, a finite-shot, noisy, or device result, and a code location. & \S\ref{sec:evidence} \\
8 & Proposed priorities: replacement experiments at a fixed placement with repeated runs and resource matching; device inference reported with shots and its classical counterpart; a compact latent interface for dense prediction; decision-level quantum fusion; and a shared benchmark with geographic transfer. & \S\ref{subsec:fusion}, \S\ref{sec:open}, \S\ref{sec:agenda} \\
\bottomrule
\end{tabularx}
\end{table*}

\section{Challenges and research agenda}
\label{sec:challenges}

\subsection{Recurring pitfalls and recommended standards}

Table~\ref{tab:pitfalls} pairs pitfalls that recur in the reviewed studies with the experimental and reporting standards that prevent them and with a test or correction for each; Table~\ref{tab:assessment} describes the corresponding levels of evidence. Computational complexity is a cross-cutting reporting weakness: \citet{aburaed2026review} note that it is stated as a formal asymptotic analysis in some studies, as empirical run time in others, and only as relative performance in many.

\begin{table*}[t]
\centering
\caption{Recommended experimental and reporting standards for QML remote-sensing studies.}
\label{tab:pitfalls}
\label{tab:evidence}
\begin{tabularx}{\linewidth}{B{2.0cm}P{5.4cm}P{4.6cm}Y}
\studyheader
\tableheading{Standard} & \tableheading{What to do or report} & \tableheading{Pitfall prevented (typical manifestation)} & \tableheading{Test or correction} \\
\midrule
Dataset and task & Version, classes, bands, resolution; an unsaturated task. & Saturated benchmark: sub-point gains where EuroSAT baselines exceed $98\%$. & Geographic holdout, class imbalance, sensor transfer, calibration under shift. \\
Split & Geographic or temporal split; seed and split indices released. & Spatial leakage: random tile or pixel splits on autocorrelated imagery. & Leave-one-region-out or year-out splits; reduction fitted on training folds. \\
Classical reduction & Normalisation, PCA, autoencoder, backbone, patching, superpixels. & Confounding: encoder capacity credited to the circuit. & Retained variance and separability of the circuit input. \\
Encoding and circuit & Encoding equation and dimension, qubit map, re-uploading, normalisation; layers, gates, entanglement, observables, parameters; optimiser, gradient method, training schedule. & Unreported loading cost: amplitude encoding presented as compression. & Transpiled state-preparation gate count (\S\ref{subsec:encoding}); barrier diagnostics (Table~\ref{tab:barriers}). \\
Backend and shots & Simulator type and precision, noise model, device, calibration, transpilation, shots. & Ideal-simulation margin: no stated shot budget at which it holds. & Finite-shot curve; precision $\delta$ needs $S \gtrsim \delta^{-2}$ shots (\S\ref{subsec:resources}). \\
Baseline parity & Same reduced inputs, splits, budget, and tuning; replacement at the same placement. & Asymmetric baseline: untuned control or different inputs. & Parameter- or compute-matched replacement; an unmatched replacement permits assessment, not a utility claim. \\
Resource accounting & Total and trainable parameters; circuit calls, shots, run time, access time. & ``Twelve quantum parameters'' beside a frozen backbone of hundreds of millions; unstated $\mathcal{O}(N^2)$ kernel cost. & Total parameter count; circuit calls as a function of $N$; off-diagonal kernel spread. \\
Statistics & Multiple seeds, mean and dispersion, interval or test where justified. & Single-run margin within seed-to-seed variation. & Paired differences and their standard error, Equation~\eqref{eq:replacement}. \\
Reproducibility & Code, environment, processing scripts, configurations, split indices. & Experiment that cannot be re-run. & Stated code location. \\
Claim discipline & Feasibility, utility, and advantage separated; simulator and scaling limits stated. & Advantage inferred from a simulated comparison. & Claim matched to the controls run (Section~\ref{sec:evidence}). \\
\bottomrule
\end{tabularx}
\end{table*}

\subsection{Structural constraints}

Four structural constraints limit the claims that near-term studies can support. First, aggressive reduction may remove the structure that made the EO problem difficult, and where a backbone already separates the classes linearly, a quantum head adds only a further nonlinearity; spectral distortion and downstream separability should therefore be quantified \emph{before} the circuit (Section~\ref{subsec:encoding}). Second, useful depth on NISQ devices is small, and limited connectivity increases the depth after transpilation \citep{preskill2018nisq,bharti2022nisq}, so logical width without transpiled gate counts is an incomplete report (Table~\ref{tab:devices}); \citet{sebastianelli2026review} report usable qubit counts after error mitigation one to two orders of magnitude below the more than 1,000 qubits of announced processors, single- and two-qubit gate fidelities of 99 to 99.5 per cent, coherence times of 100\,$\mu$s to 1\,ms on superconducting platforms, and fewer than 20 parameterised gates in most EO prototypes. Third, the feasibility of classical simulation is bounded by state-vector memory, which grows exponentially with width, whereas its efficiency also depends on depth, gate structure, shots, and gradient evaluations; tensor-network simulation should state its topology assumptions \citep{delilbasic2026kernels}. A model that is costly to simulate does not thereby offer a practical quantum advantage, nor does the classical simulability of the small instances studied exclude an asymptotic one. A fourth constraint follows from Section~\ref{subsec:trainability} for any branch that trains circuit parameters \emph{and} claims that the circuit computes something a classical model cannot: the ansatz must be shown both to train and not to be efficiently classically simulable, and no reviewed study argues both. A feasibility or utility study without that claim needs only the first (Table~\ref{tab:barriers}).

Claims should match the level that the controls support (Section~\ref{sec:evidence}); ESA's QC4EO and QA4EO framing, which treats readiness as use-case-specific and time-dependent, remains an appropriate standard \citep{esa2024qc4eo,esa2024qa4eo,otgonbaatar2024review}. Negative and mixed results, which identify encodings and tasks not yet suited to quantum processing, seldom appear in titles or abstracts, where subsequent studies could find them.

\subsection{Open problems}
\label{sec:open}

\paragraph{Placement of the quantum module}
Replacing the classifier head tests a decision made after feature extraction, whereas a circuit in a bottleneck or fusion path can change the representation itself. Each placement therefore requires its own classical replacement; no placement-matched ablation suite on a shared dataset was identified among the reviewed studies.

\paragraph{Information retained by encoding}
Unless studies report the mutual information, retained variance, or linear separability of the vector that enters the circuit, claims of Hilbert-space advantage lack an empirical basis.

\paragraph{Kernels versus variational circuits}
In kernel methods the optimisation is solved classically and fair kernel baselines are available; VQCs permit representation learning but carry barren-plateau risk. No reviewed EO study compares the two on the same reduced features, $n$, and shot budget.

\paragraph{Annealing versus gate-model optimisation for EO}
Every QUBO in the reviewed studies is also a QAOA instance \citep{farhi2014qaoa}, yet no reviewed study runs both on the same objective. The comparison requires no new formulation, only a shared classical baseline and complete end-to-end timing.

\paragraph{Quantum utility in dense prediction}
A compact bottleneck allows a classical decoder to retain fine boundaries while limiting circuit calls. Testing a circuit and a classical block at that bottleneck on the same held-out scenes would show whether either improves the result enough to justify its cost.

\paragraph{Performance against strong classical baselines}
Whether the \Nrb\ gains over a same-placement replacement (Section~\ref{sec:evidence}) persist under resource matching, repeated runs, and disjoint test data remains open, as does whether the device gain on sparse SAR data extends to new scenes \citep{sarinsar2026qcbm}.

\paragraph{Scaling beyond small patches and reduced spectra}
Large-scale HSI kernels \citep{delilbasic2026kernels} and $128\times128$ hyperspectral GANs \citep{lin2025hyperking} extend the scale of the reviewed experiments. Operational tiles, full Sentinel-2 footprints, and unreduced cubes remain open.

\paragraph{Practical benefit on quantum hardware}
\Nhw\ of the \Ncore\ studies trace a task result to hardware (Section~\ref{sec:hw}). Whether the device gains on tree-genus classification and sparse SAR change detection persist across repeated measurements and calibration cycles remains open \citep{zhang2026dqfe,sarinsar2026qcbm}; device access time and cost, substantial where reported \citep{rybotycki2025xqml}, should be reported alongside such measurements.

\paragraph{Criteria for a genuine EO quantum advantage}
A claim of practical quantum advantage requires a stated resource model; a task whose structure is plausibly suited to quantum computation (high-order spectral interactions, combinatorial assignment, sampling of heavy-tailed SAR statistics); a classical algorithm that is the state of the art for the task, rather than the first baseline that the reduced features admit \citep{li2014indian}; and an end-to-end cost that includes loading the pixels.

\subsection{Research agenda}
\label{sec:agenda}

Some of these problems can be addressed with datasets and hardware already used in the reviewed studies. Others, particularly the cost of repeated device calls in a mapping pipeline, require experiments at a different scale.

\subsubsection{Near term: rigorous hybrid utility}

A near-term study would start from a computational role that a circuit could plausibly perform, such as comparing spectra or estimating similarity across sensors, and test a small circuit designed for that role against a resource-matched classical replacement on the same geographic split. Repeating the comparison across seeds, with finite shots and calibrated noise, would show whether a gain persists and at what cost.

\subsubsection{Medium term: dense, multimodal, and hardware-facing learning}

For segmentation and change detection, a compact adapter could keep device calls affordable while a classical path preserves fine boundaries. Multisensor models permit a related test at the fusion placement, after each encoder has compressed its own modality (Table~\ref{tab:floodbench}). Generative models could operate on a compact latent representation, while self-supervised objectives could use the device only during training.

\subsubsection{Longer term: fault-tolerant subroutines and operational systems}

Fault-tolerant machines may make deeper circuits, amplitude estimation, and algorithms with complexity guarantees practicable \citep{bharti2022nisq,cerezo2022challenges}. An EO resource estimate must specify the target logical error rate, physical gate error rate, code distance, and logical circuit depth before translating logical qubits into physical qubits \citep{fowler2012surface}. An end-to-end advantage claim must still account for data loading \citep{aaronson2015readthefineprint}. Operational systems are likely to be distributed, with HPC for ingestion and large encoders and QPUs for selected subproblems; orchestration, latency, energy, failure handling, and provenance then become research problems in their own right.

\subsubsection{A decision procedure for practitioners}

The suitability of quantum computation for a given EO task can be assessed using the following criteria, applied in order.
\begin{enumerate}[leftmargin=*]
\item \textbf{Survival of the diagnostic signal under reduction to a few dozen scalars.} If the \emph{whole} task depends on detail that reduction destroys (fine boundary delineation, small-object detection, pansharpening), a quantum module cannot perform it alone. An architecture in which a classical high-resolution path preserves the detail and a quantum module operates on compact context remains admissible; what is excluded is routing the detail-bearing signal through the encoding bottleneck of Section~\ref{subsec:encoding}.
\item \textbf{Latency constraints on inference.} If remote device access would exceed the latency budget, two designs remain plausible: using the device during training only, or caching a reusable quantum result offline (Section~\ref{sec:hw}).
\item \textbf{Circuit calls per delivered product.} They should be counted in advance, separately for training and inference (Table~\ref{tab:throughput}), and compared against the shot throughput actually available rather than a fixed threshold. At an illustrative $10^3$ shots per call and $10^4$ shots per second, $10^{6}$ calls per tile correspond to about a day of shot execution (an estimate, not a measured time); a study at that scale should state whether it ran on a device or a simulator and at what throughput.
\item \textbf{Combinatorial or continuous problem structure.} Assignment, selection, coverage, and tasking map onto a QUBO and onto the branch with the most hardware evidence. Continuous representation learning maps onto the branch with the least attributable evidence.
\item \textbf{Strength of the matched classical control.} If the control is untuned, or is a linear model where a nonlinear one is standard for the task, the experiment cannot support a utility claim irrespective of its outcome.
\end{enumerate}

\subsubsection{A proposed community benchmark}
\label{sec:community-benchmark}

Because accuracies obtained on different splits and inputs cannot be compared across studies, and EuroSAT is saturated, we propose six tracks with fixed splits, fixed reduced inputs, matched classical modules, and a stated hardware budget: (i)~small-image classification on EuroSAT or SAT-6, for continuity; (ii)~geographically held-out multispectral classification; (iii)~hyperspectral classification or change detection with a frozen band-reduction protocol; (iv)~semantic segmentation with a frozen compact latent interface; (v)~SAR--optical fusion, retrieval, or alignment with missing-modality tests; and (vi)~a noise-aware hardware track with fixed qubit, depth, and shot budgets. Submissions would report task metrics with circuit calls, shots, wall time, parameters, and energy or monetary cost where available.

Table~\ref{tab:floodbench} specifies the fusion track for radar--optical flood mapping, a task that combines complementary modalities, boundary-sensitive output, and cloud-induced missing data. A quantum mixer that exceeds every resource-matched classical mixer on held-out events, with intervals excluding zero, would establish empirical hybrid utility at the fusion placement, though not quantum advantage (Section~\ref{sec:evidence}). A level or negative outcome would indicate that the circuit cost is not justified at this placement and scale, and would equally inform where quantum components are placed in subsequent EO architectures.

\begin{table}[t]
\centering
\caption{Proposed specification of a radar--optical flood-mapping benchmark for quantum fusion. All entries are proposals.}
\label{tab:floodbench}
\begin{tabularx}{\linewidth}{B{2.75cm}Y}
\studyheader
\tableheading{Component} & \tableheading{Proposed specification} \\
\midrule
Modalities & Sentinel-1 SAR and Sentinel-2 optical; registration accuracy and acquisition interval reported. \\
Dataset & Public paired Sentinel-1/2 flood dataset with pixel-level masks, e.g.\ Ombria (Section~\ref{sec:data}). \\
Evaluation & Geographically disjoint flood events. \\
Classical controls & MLP, bilinear, gated, and cross-attention fusion at the same placement, matched in parameters or compute. \\
Quantum comparator & Parameterised quantum feature mixer. \\
Input parity & Identical reduced modality representations for all mixers; fixed decoder. \\
Unimodal controls & SAR-only and optical-only models. \\
Segmentation performance & IoU, Dice, precision, recall. \\
Boundary preservation & Boundary F1, boundary IoU. \\
Robustness & Missing modalities; cloud contamination. \\
Uncertainty & Calibration and predictive uncertainty. \\
Computational resources & Shots, circuit evaluations, latency, end-to-end cost. \\
Statistics & Repeated seeds with dispersion; region-level bootstrap intervals. \\
\bottomrule
\end{tabularx}
\end{table}

\section{Discussion}
\label{sec:discussion}

Across the reviewed studies, the placement of the quantum component, more than the choice of circuit, determines both what can be claimed and what is feasible. Placements that invoke the circuit once per compressed representation, or only during training as in annealer-based optimisation, are compatible with scene-scale processing under the illustrative estimates of Section~\ref{subsec:resources}. Per-pixel and sliding-window placements are substantially less practical under these assumptions. The compression that makes a placement feasible also limits the information available to the circuit, so the architectures that are currently practicable are those in which the classical encoder carries most of the representational burden. A quantum classifier placed after a frozen image encoder indicates whether a circuit separates the classes in the features it receives; it reveals little about whether a circuit could help align radar and optical observations before those features are pooled.

The comparative evidence does not yet separate quantum-specific effects from generic nonlinear feature transformation. Under same-placement replacement, \NKrc\ of the \NKrepl\ kernel comparisons fall in the comparable category, the combinatorial comparisons mostly match or favour the classical solver, and most gains reported under replacement arise from small simulated circuits on reduced data (Section~\ref{sec:evidence}). Circuits of that size can be simulated classically, and a replacement control does not by itself match capacity or resources, so a reported gain is consistent with the circuit acting as an additional nonlinear feature map. Attributing a gain to entanglement or interference would require controls that vary those properties while inputs, parameter counts, and training budgets are held fixed, in addition to the replacement tests of Section~\ref{sec:evidence}.

The physics of EO sensors should inform the design of quantum architectures. Radar observations may contain complex-valued and polarimetric information. Hyperspectral pixels are high-dimensional and strongly correlated across bands, and multisensor observations differ in resolution, geometry, and acquisition time. Encodings that map polarimetric or complex-valued measurements directly to quantum states \citep{otgonbaatar2022stokes,tanner2025maritime} exploit a structural correspondence between the measurement and the state space, but the available results do not show that this correspondence improves generalisation. Aggressive spectral or spatial reduction, by contrast, removes much of the structure that distinguishes EO data from generic image benchmarks (Section~\ref{subsec:substrate}).

The strongest scientific motivation for quantum computation in EO arises where problem structure, rather than data volume, is the obstacle. Combinatorial formulations posed as QUBO problems admit an unambiguous control, because a classical solver can be given the identical optimisation problem. Multisensor fusion offers a second case: the benefit of any joint operator depends on target-relevant complementarity between the sources (Section~\ref{subsec:fusion}), and a classical operator can be given the same modalities at the same resolution. In both cases the EO task defines the comparison, and a gain on compressed samples merits further investigation when it persists under geographic separation and when the cost of processing a scene leaves room to use it.

The synthesis has four limitations. The reviewed literature may not exhaustively represent all published studies, so a sparse cell in Table~\ref{tab:occupancy} describes the reviewed studies and not necessarily the field. The \Nabs\ abstract-level studies do not enter the full-text comparisons, and results for preprints refer to the version cited. Each study contributes one comparison direction regardless of its size, so the counts in Section~\ref{sec:evidence} describe how the literature reports its comparisons and are not pooled effect estimates. Finally, the assignment of a study to a design philosophy follows its principal contribution, which introduces some subjectivity into the per-philosophy counts (Section~\ref{subsec:archetypes}).

\section{Conclusion}
\label{sec:conclusion}

This review examined \Ncore\ studies of quantum machine learning for Earth observation within a six-attribute framework that separates the computational role of the quantum component from its architectural placement and its execution environment. Three findings follow. First, \Nhw\ studies report task results from physical devices, including \Nhwann\ studies using annealers. We assessed \Nhwfull\ of these studies in full text and \Nhwabs\ from abstracts alone. Second, attribution is possible in only part of the literature. In \Nrepl\ of the \Nfull\ full-text studies, a classical module replaced the quantum component at the same position. Of the \NKrepl\ kernel comparisons, \NKrc\ gave comparable results and \NKrb\ favoured the quantum kernel on a single test split. Of the \NCrepl\ combinatorial comparisons, one favoured the hybrid, \NCrc\ gave comparable results, and \NCrw\ favoured the classical solver. Most gains under replacement came from small simulated circuits on reduced data. No reviewed study establishes quantum advantage under matched information and resource budgets. Third, architectural placement largely determines feasibility at EO scale: under illustrative shot-execution estimates, device time for one tile ranges from minutes for an encoder bottleneck to months or years for per-pixel placements.

These findings motivate the evidence-assessment framework and reporting standards of Sections~\ref{sec:evidence} and~\ref{sec:challenges}. Among the \Nfusion\ multisource studies, the only documented case of direct quantum fusion involves two bands from the same sensor. Under our fusion-role definitions, no reviewed study documents direct cross-sensor quantum fusion. To test this role (R2), we propose a radar--optical flood-mapping benchmark (Table~\ref{tab:floodbench}). A quantum mixer and a classical mixer receive the same paired features and share a fixed decoder. Comparing flood-boundary accuracy on geographically held-out events alongside processing cost per scene would show whether any gain generalises and what it costs.

\section*{Acknowledgements}
The authors acknowledge the researchers whose publications, datasets, and open-source software enabled this review. The authors also thank their colleagues at the Space Applications Centre (SAC), Indian Space Research Organisation (ISRO), the Indian Institute of Science Education and Research (IISER) Bhopal, and the Indian Institute of Technology (IIT) Bombay for valuable discussions on quantum machine learning and remote sensing.

\section*{Funding}
This research did not receive any specific grant from funding agencies in the public, commercial, or not-for-profit sectors.

\section*{Declaration of competing interest}
The authors declare that they have no known competing financial interests or personal relationships that could have appeared to influence the work reported in this paper.

\section*{Data availability}
The study-level literature database (one entry per reviewed study, with its six-tuple, circuit resources, execution, control level, direction of the comparison, reporting flags, and supporting source passages with page locators where available) and the analysis scripts that generate the tables and figures from it accompany the article as supplementary material. Figure~\ref{fig:tile-placement} uses a crop of a public Copernicus Sentinel-2 product; the script that retrieves it is included with the analysis scripts.

\section*{CRediT authorship contribution statement}
\textbf{Md Aminur Hossain:} Conceptualization, Methodology, Validation, Formal analysis, Investigation, Data curation, Visualization, Writing -- original draft, Writing -- review \& editing.
\textbf{Rajeev Ranjan Dwivedi:} Conceptualization, Methodology, Validation, Formal analysis, Investigation, Data curation, Visualization, Writing -- original draft, Writing -- review \& editing.
\textbf{Vinod K. Kurmi:} Validation, Supervision, Writing -- review \& editing.
\textbf{Sanjay K. Singh:} Supervision, Writing -- review \& editing.
\textbf{Biplab Banerjee:} Supervision, Writing -- review \& editing.

\section*{Declaration of generative AI and AI-assisted technologies in the manuscript preparation process}
During the preparation of this work the authors used Claude (Anthropic) and Codex (OpenAI) for language editing, table layout, and figure preparation. After using these tools, the authors reviewed and edited the content as needed and take full responsibility for the content of the published article.

\section*{Abbreviations}
\noindent AUC, area under the curve; AUROC, area under the receiver operating characteristic curve; CKA, centred kernel alignment; CNN, convolutional neural network; EO, Earth observation;
FID, Fr\'echet inception distance; FRQI, flexible representation of quantum images; GAN, generative adversarial network; HSI, hyperspectral imagery;
HSIC, Hilbert--Schmidt independence criterion; InSAR, interferometric SAR; IoU, intersection over union; JEPA, joint-embedding predictive architecture; KID, Kernel Inception Distance;
LCZ, local climate zone; LSTM, long short-term memory; MLP, multilayer perceptron; MoE, mixture of experts; MSE, mean squared error;
NDVI, normalised difference vegetation index; NEQR, novel enhanced quantum representation; NISQ, noisy intermediate-scale quantum; OA, overall accuracy;
PCA, principal-component analysis; PQC, parameterised quantum circuit; PSNR, peak signal-to-noise ratio; QAOA, quantum approximate optimisation algorithm;
QCBM, quantum circuit Born machine; QCNN, quantum convolutional neural network; QML, quantum machine learning; QPU, quantum processing unit;
QRAM, quantum random-access memory; QRC, quantum reservoir computing; QSVM, quantum support-vector machine;
QUBO, quadratic unconstrained binary optimisation; RBF, radial basis function; RBM, restricted Boltzmann machine; RMSE, root-mean-square error; RS, remote sensing;
SA, simulated annealing; SAR, synthetic aperture radar; SSIM, structural similarity index; SSL, self-supervised learning; SVM, support-vector machine;
SVR, support-vector regression; ViT, vision transformer; VQC, variational quantum circuit.

\appendix
\renewcommand*{\theHtable}{appendix.\thesection.\arabic{table}}
\ifqmltwocol\onecolumn\fi
\begin{landscape}
\ifdefined\pdfpageattr\pdfpageattr{/Rotate 90}\fi
\setlength{\LTcapwidth}{0.96\linewidth}
\section{Study characterisation fields}\label{app:fields}

The supplementary database links each study to its citation key, companion reports, evidence basis, six classification attributes, datasets, circuit resources, and fusion level where applicable. For full-text studies it records the strongest classical control, comparison direction, and indicators for uncertainty reporting, execution with finite shots, noise or hardware, disjoint test data, and code availability. Additional fields give reported metrics, device and simulator details, and supporting passages with page locators where available. The \texttt{reviewed\_study} field separates the \Ncore\ reviewed studies from the \Nsep\ contextual entries.

\section{The reviewed studies as six-tuples}
\label{sec:tables}
\setcounter{table}{0}

Table~\ref{tab:studies} lists the reviewed studies. Each row gives one study as a six-tuple, with the circuit resources its source reports, the comparison it draws against the strongest classical control it contains, and four reporting flags. The same information, with supporting source passages and page locators where available, is provided in the study-level database (supplementary material).

{\tablelayout\scriptsize
\setlength{\tabcolsep}{3pt}
\begin{longtable}{P{1.8cm}P{3.25cm}P{1.7cm}P{1.5cm}P{2.5cm}P{2.4cm}P{1.6cm}P{6.1cm}P{1.2cm}}
\caption{The reviewed studies as six-tuples $\mathcal{M}=(P,E,L,T,D,X)$, one row per study, grouped by design philosophy. Unmarked rows are full-text studies; \emph{n.s.}: not stated in the source; $\dagger$: abstract-level study, characterised from the published abstract and not included in the comparative analysis (Section~\ref{sec:selection}). A dash denotes unavailable detail. \emph{q}: logical qubits; \emph{var.}: logical QUBO variables. Simulator settings are given where the source states them. The comparison column reports the hybrid or quantum model against the strongest classical control the study contains, named in the last column: \emph{Repl.}, a classical module in place of the quantum one at the same placement and on the same inputs; \emph{Abl.}, an ablation that removes the quantum module; \emph{Other}, other classical models only; \emph{None}, no classical comparator. Flags: S, repeated runs or folds with a dispersion measure or a significance test; N, a result obtained with finite shots, a noise model or on hardware; D, test data disjoint from the training data in space, time or sensor; C, code location given. The final block lists the contextual entries of Section~\ref{sec:selection}, which are not counted.}\label{tab:studies}\\
\studyheader
\tableheading{Study} & \tableheading{$T$ / $D$: task and data} & \tableheading{$P$: philosophy} & \tableheading{$E$: encoding} & \tableheading{$L$: placement} & \tableheading{$X$: execution} & \tableheading{Circuit resources} & \tableheading{Reported comparison against the strongest control} & \tableheading{Controls} \\
\midrule
\endfirsthead
\studyheader
\tableheading{Study} & \tableheading{$T$ / $D$: task and data} & \tableheading{$P$: philosophy} & \tableheading{$E$: encoding} & \tableheading{$L$: placement} & \tableheading{$X$: execution} & \tableheading{Circuit resources} & \tableheading{Reported comparison against the strongest control} & \tableheading{Controls} \\
\midrule
\endhead
\bottomrule
\endfoot
\midrule
\rowcolor{tablesum}\multicolumn{9}{l}{\textbf{Philosophy 1 --- quantum as kernel or fixed feature map}}\\
\midrule
\citet{delilbasic2026kernels} & HSI pixel classification; Indian Pines, methane (AVIRIS-NG) & Kernel (fidelity) & Angle, one qubit per band & Kernel & Simulator (tensor network) & 50--75 q in the tabulated results; up to 426 simulated & vs RBF SVM on the same bands: 78.0$\pm$6.2 vs 72.0$\pm$5.0\%, 83.3 vs 82.6\%, 58.5 vs 55.1\%; not significant (Wilcoxon $p\ge0.06$). & Repl.; S D C \\
\citet{gupta2025potential}; other report \citep{gupta2022friendly} & Pixel-wise binary land cover; Sentinel-2, PCA to 4 & Kernel (projected quantum features) & Hamiltonian evolution (Trotterised) & Fixed feature map before classical classifiers & Simulator (ideal, analytic) & 5 q (4 features plus one); 10 Trotter steps & Original labels: SVM 0.68 on quantum features vs 0.93 on the same PCA features; the order reverses (0.91 vs 0.68) only on labels engineered to favour the quantum map. & Abl.; S C \\
\citet{miroszewski2023cloud} & Cloud detection; Landsat-8 38-Cloud, superpixel statistics reduced to 4 features & Kernel (trained feature map) & Rotation feature map tuned by kernel-target alignment & Kernel & Simulator (PennyLane default.qubit) & 4 q & vs RBF SVM on the same 4 features, 20 training sets per size: 0.911$\pm$0.031 vs 0.919$\pm$0.010 at $N{=}1280$, no significant difference; RBF ahead for small $N$ (0.820 vs 0.769 at $N{=}10$). & Repl.; S D \\
\citet{raut2024cyclone} & Cyclone-intensity classification (binary); infrared satellite images, CNN to 16 features & Fixed feature map & IQP/ZZ-type & Feature stage between a CNN and a dense network & Simulator (Qiskit state vector) & 16 q; depth 139 & 88.7\% vs 47--53\% for three classical classifiers whose inputs are not described; no version without the quantum stage. & Other \\
\citet{rodriguez2024nqk} & Solar-panel scene classification; high-resolution satellite RGB crops, U-Net features, PCA to 2--3 & Kernel (neural quantum kernel) & Data re-uploading (trained embedding) & Kernel & Simulator, settings n.s. & 2--3 q kernels (up to 8 q) & vs SVC and random forest on the same features, 10-fold: 86.5$\pm$2.5 vs 86.2$\pm$2.5\% ($p{=}2$), 85.6 vs 88.1\% ($p{=}3$); a tuned SVC on 45 components reaches 89.4\%. & Repl.; S \\
\citet{shaik2022pseudo} & Pine-tree mapping with QSVM pseudo-labels; PRISMA HSI, PCA to 16 & Kernel (QSVM pseudo-labelling) & n.s. & Pseudo-labelling stage & Simulator (ibmq\_qasm\_\allowbreak simulator) & 16 q & No classical comparator for the quantum step: eleven classical classifiers are trained on the QSVM pseudo-labels (best about 86\%); the accuracy of the labels themselves is not reported. & None \\
\citet{siddiqui2025qbn} & Oil-spill patch classification; pre-extracted features of satellite ocean images & Fixed feature map (quantum Bayesian network) & Angle, one qubit per feature & Feature stage before classical classifiers & IBM Kyiv (inference) + Aer simulator & 48 q & Adding the quantum stage lowers AUC for all six classical classifiers (random forest 1.00 to 0.98); accuracy rises for three of them (0.72 to 0.99 at most); the circuit alone gives AUC 0.58 on simulator and device. & Abl.; N \\
\citet{tanner2025maritime} & Vessel and fishing classification; SARFish & Kernel (fidelity) & Angle on PCA scores & Kernel & Ideal simulator & 1--12 q; 2--4 layers & Vessel classification on one test split. With the same 12 PCA features, an SVM reached 89.2\% with Ry1DSt vs 85.6\% with RBF. & Repl.; C \\
\citet{wijata2024soil} & Bare-soil detection; HYPERVIEW airborne HSI, four vegetation indices or four bands per pixel & Kernel (projected quantum kernel) & ZZ feature map & Kernel & Simulator (Qiskit, noiseless) & 4 q; 3 repetitions & vs RBF SVM on the same four vegetation indices, spatially separated folds: 0.882$\pm$0.035 vs 0.904$\pm$0.034; both fail on raw bands (0.46 vs 0.47). & Repl.; S D \\
\citet{zhang2026dqfe} & Tree-genus classification, 5 classes; TreeSatAI (aerial, Sentinel-2, Sentinel-1), ResNet-50 features & Fixed feature map (Hamiltonian dynamics) & Hamiltonian (counterdiabatic evolution) & Feature stage before a random forest & IBM Heron devices (feature extraction) + Aer simulator & 15 q simulated; 120 and 156 q on devices & Quantum-only features 86.0 and 87.0\% on two devices (120 q) vs 84.0\% for a random forest on the same 120 ResNet features; 81.0 vs 79.5\% at 156 q; 82.0 vs 81.0\% at 15 simulated qubits (ResNet-50 classifier 82.5\%); one accuracy per configuration on 200 test samples; evaluation over several seeds is stated, without dispersion. & Abl.; N \\
\citet{miroszewski2024utility}$^{\dagger}$ & Run time of projected-kernel estimation under value concentration; hyperspectral data & Kernel (projected quantum kernel) & --- & Kernel & --- & --- & Methodological analysis: the severity of kernel concentration, and with it the number of circuit runs needed, depends strongly on the data; concentration alone does not rule out utility. & n.a. \\
\citet{pai2023qsvm}$^{\dagger}$ & Built-up sub-class classification (residential, highway, industrial); six GLCM texture features of a multispectral image & Kernel (QSVC) & --- & Kernel & --- & --- & Overall accuracy described as comparable to that of a classical SVC, and in the summary as better. & n.a. \\
\citet{pasetto2024kernelapprox}$^{\dagger}$ & Chlorophyll-concentration regression in water; two real-world datasets & Fixed feature map (adiabatic quantum kitchen sinks) & --- & Kernel approximation for support-vector and Gaussian-process regression & D-Wave Advantage (parallel annealing) & --- & On average comparable to classical kernel regression and to classical random kitchen sinks. & n.a. \\
\citet{shaik2022tradeoffs}$^{\dagger}$ & Holm-oak tree classification; PRISMA hyperspectral imagery & Kernel (QSVM) & --- & Kernel & IBM superconducting processor and simulator & Up to 16 q & The abstract reports a 5\% gain and 2845--5243\,s for 400 pixels. It names an IBM device and a simulator without assigning the accuracy or times to either backend. & n.a. \\
\midrule
\rowcolor{tablesum}\multicolumn{9}{l}{\textbf{Philosophy 2 --- quantum as variational model}}\\
\midrule
\citet{altareslopez2026sequential} & NDVI forecasting; Sentinel-2 & Variational & Data re-uploading & Before neural readout & Ideal simulator & Up to 8 q and 8 layers; 32 circuit parameters & Full-image mean absolute percentage error 17.0 vs 24.2\% for random forest and 25.8\% for gradient boosting. Similar test $R^2$. & Other \\
\citet{chang2022qconv} & Pairwise binary scene classification; EuroSAT, SAT-4; autoencoder to 16 or 30 features & Variational (QCNN) & Angle (dense and hybrid variants) & QCNN classifier on autoencoder features & Simulator, settings n.s. & 8 q & No classical model is run: accuracy 0.66--0.98 across class pairs and circuit designs; only a literature figure for ResNet-50 is quoted. & None \\
\citet{danish2026hqdl} & Fire detection (binary); FLAME UAV frames and two further datasets; MobileViT features & Variational (quantum convolution and dense layers) & Angle & Layers on backbone features & Simulator (PennyLane, ideal) & 5 q; 2 layers & FLAME accuracy 87.1\% vs 78.8\% without the quantum layers and 73.2\% for a same-depth classical counterpart; precision lower (75.6 vs 81.8\%), recall higher. & Repl. \\
\citet{defonte2023contrastive} & Unsupervised segmentation by contrastive learning; Pl\'eiades patches (Toulouse, Montpellier) & Variational (contrastive pretraining) & Angle & Representation head of a contrastive encoder & Simulator (PennyLane), settings n.s. & 8 q & F1 0.63 vs 0.64 for the same encoder with a dense layer in place of the circuit; by class 0.66 / 0.76 / 0.30 vs 0.69 / 0.77 / 0.26. & Repl.; D \\
\citet{duchal2024qdl} & Scene classification, 10 classes; EuroSAT (TIFF and JPEG versions) & Variational & Angle & Layer between the dense layers of a LeNet-type CNN & n.s. & 4 q & Validation accuracy 0.96 / 0.95 / 0.93 for three circuits vs 0.95 for the same network without the quantum layer (TIFF); text and table disagree on the JPEG figures. & Abl. \\
\citet{fan2024lcz}; other report \citep{fan2023jurse} & Land-cover patch classification, 5 classes; So2Sat LCZ42 Sentinel-2 (4 bands, $8\times8$) & Variational (quantum convolution) & FRQI/MCQI & Feature extractor (quantum convolution) & Simulator (TFQ, analytic) & n.s. (register formula only) & 0.884$\pm$0.009 vs 0.839$\pm$0.010 for a CNN with matched parameters, five-fold; leave-one-city-out OA 0.828 vs 0.744. & Repl.; S D C \\
\citet{fan2024tnnls}; other report \citep{fan2022qccnn} & Scene classification on $8\times8$ downscaled images; Overhead-MNIST, So2Sat LCZ42, PatternNet, RSI-CB256, NaSC-TG2 & Variational (QC-CNN) & FRQI & Feature extractor (quantum convolution) & Simulator (TFQ, noiseless) & 10 q (from the register formula); 2 conv. layers & vs a CNN of similar size and feature count: higher on all five sets (0.672 vs 0.620; 0.704 vs 0.694; 0.861 vs 0.797), $p{=}0.031$; within one point of the best deeper CNN on four sets and 3.4 points ahead on PatternNet. & Repl.; S N \\
\citet{fan2025superpixel}; other report \citep{fan2024urban} & Scene classification; Overhead-MNIST, So2Sat LCZ42, SAT-6 & Variational (SEQNN) & Superpixel register & Feature extractor (quantum convolution) & Simulator (TFQ, analytic) & 12 q; 144 parameters & vs a CNN replacing the circuit in the same pipeline (218 parameters): 0.913 vs 0.886, 0.914 vs 0.882, 0.952 vs 0.920. & Repl.; S C \\
\citet{hossain2026hqf} & Semantic segmentation; LandCover.ai, OpenEarthMap, SeasoNet & Variational (expert fusion) & Angle & Skip paths and bottleneck & Simulator (PennyLane lightning.gpu, state vector) & 16 q & LandCover.ai mIoU 0.86 vs 0.78 for the same network without the quantum modules; 71.8 vs 70.8\% and 55.3 vs 53.9\% against the best tabulated baselines elsewhere. & Abl. \\
\citet{hossain2026hqunet} & Semantic segmentation, 5 classes; LandCover.ai & Variational & Angle & U-Net bottleneck & Simulator (noiseless), software n.s. & 16 q & mIoU 0.805 vs 0.645 for a classical U-Net and 0.752 for the best tabulated classical model; no ablation isolates the bottleneck. & Other \\
\citet{khalid2025fusion} & Scene and disaster-type classification; EuroSAT, disaster image pairs & Variational & Amplitude & Classifier head on pretrained backbones & n.s. & n.s. & Mixed across four backbones: higher with SwinT and Inception-V3 (0.92 vs 0.88), lower with ViT-L/32 and ResNet-50 (0.89 vs 0.90). & Abl. \\
\citet{li2025bitcut} & Scene classification, 3 and 10 classes; EuroSAT RGB, ResNet-18 features & Variational (MPS circuit) & Angle & Classifier head (tensor-network circuit with qubit cutting) & Simulator (PennyLane lightning.qubit, noise-free) & 8, 10 q (5 after cutting) & Three-class OA 98.4\% vs 96.9\% for ResNet-18; the ten-class result (86.9\%) has no comparator; one seed. & Other \\
\citet{liliopoulos2025agri} & Crop classification (rice, cotton); parcel features from Sentinel-1 and Sentinel-2 & Variational (quantum neurons) & ZZ feature map & Neurons or layers inside a small MLP & Qiskit Estimator and Sampler primitives; backend n.s. & 2--4 q & F1 0.985--1.0 vs 0.976--0.980 (rice) and 0.871--0.879 vs 0.862--0.863 (cotton) for MLPs of the same layout; tree ensembles reach 0.89 on cotton. & Repl.; S \\
\citet{lin2024qiegnn} & HSI change detection; Yancheng, Hermiston, Jiangsu (Hyperion) & Variational (graph) & Angle & Feature and classifier modules in a graph network & Simulator (PennyLane), settings n.s. & 4 q & OA 0.969 / 0.986 / 0.943 vs 0.967 / 0.983 / 0.938 for the best classical network; 0.1--0.3 points above the ablation without quantum modules; 10 runs, no dispersion. & Abl. \\
\citet{lin2025prime} & Blind multispectral unmixing, 6 sources from 4 bands; images synthesised from AVIRIS and PRISMA scenes & Variational (virtual prism) & Angle & Bottleneck of a spectral super-resolution network that precedes convex-geometry unmixing & n.s. & 4 q per circuit, in parallel groups & Whole algorithm vs VCA and NMF on four scenes (Tables II and IV). On Pavia, SAM 7.80 vs 17.22 (VCA) and 21.85 (NMF); RMSE 0.112 vs 0.207 and 0.164. No same-placement classical replacement. & Other \\
\citet{lin2025qgnet} & HSI change detection; Yancheng, Hermiston (Hyperion) & Variational (graph) & Angle & Feature branch and classifier in a graph network & Simulator (PennyLane), settings n.s. & 4 q per circuit & OA 97.07 / 98.75\% vs 96.84 / 98.61\% for the best classical network; mean of 10 runs, no dispersion. & Other \\
\citet{lin2025queen}; other report \citep{lin2025hydroqueen} & Inland waterbody detection; CYGNSS delay--Doppler maps, Amazon basin (training 2021, test 2023) & Variational & Angle & Feature block between a transformer and an MLP & Simulator (PennyLane, no noise model) & $16\times4$ q; 448 parameters & vs the same network with a depthwise-convolution block in place of the circuits: F1 0.46 vs 0.43, $\kappa$ 0.43 vs 0.40; precision slightly lower (0.45 vs 0.47). & Repl.; D C \\
\citet{lin2026had} & HSI anomaly detection; eight airborne scenes & Variational & n.s. & Decision module (defuzzifier) & Simulator (PennyLane), settings n.s. & 4 q; 12 parameters & Mean AUC 0.9930 vs 0.9893 for the best classical detector; the classical branch of the same model alone reaches 0.9914. & Abl.; C \\
\citet{mahendra2026sprawl} & Pixel-wise land use for urban-sprawl analysis; LISS-III Mysuru, 2004--2024 & Variational (QCNN) & Angle & Quantum convolutional layer on reduced features & Simulator (MATLAB), settings n.s. & 4 q & OA 95.6\% vs 92.9--93.5\% for CNN, ResNet-18, EfficientNet-B0 and ViT as tabulated; single run. & Other \\
\citet{mia2026effectivedimension} & Land-cover classification; EuroSAT & Variational & Angle after projection & Between frozen features and readout & Ideal simulator & 4--16 q; 1--4 layers & With EfficientNet-B0, accuracy rises from about 75\% at 4 q to 81\% at 12 q. No classical replacement for the circuit. & None; S \\
\citet{multitask2026hq} & Scene classification with auxiliary reconstruction; SAT-6, LCZ42, EuroSAT, PatternNet & Variational (multitask) & Superpixel register & Feature extractor (quantum convolution) & Simulator (TFQ, analytic) & 12 q & vs the identical network with classical convolution at matched parameters: 0.958 vs 0.935, 0.941 vs 0.910, 0.954 vs 0.917, 0.969 vs 0.921; wider margins with 10\% of the training data. & Repl.; S C \\
\citet{otgonbaatar2022pqc} & Binary scene classification; EuroSAT RGB class pairs, autoencoder to 16 binary features & Variational (energy-based circuit) & Basis (thresholded features) & Classifier on reduced features & Simulator (TFQ), settings n.s. & 17 q (16 + readout) & vs a dense layer on the same reduced inputs: lower on three of four pairs with autoencoding (0.949 vs 0.979 at worst), higher on all four with plain downsampling (0.53--0.71 vs 0.50). & Repl. \\
\citet{otgonbaatar2023transfer} & Scene classification, 2--3 classes; UC Merced, EuroSAT; frozen VGG16 features & Variational (transfer) & Angle (re-uploading variants) & Classifier head on a frozen backbone & Simulator (PennyLane), settings n.s. & 3--4 q; 3--9 layers & No classical head is evaluated. Strongly entangling ansatz 0.81--0.83 vs real-amplitude 0.64--0.72; data re-uploading lowers both. & None \\
\citet{papa2024design} & Pairwise binary scene classification; EuroSAT RGB & Variational & n.s. & Single-qubit layer after the dense layers (CNN, ViT) & Simulator (Qiskit, PennyLane), settings n.s. & 1 q & vs the same networks without the circuit, 10 seeds: 90.90 vs 90.87, 92.56 vs 92.66, 93.47 vs 93.00, 88.78 vs 88.37\%; all within one point. & Abl.; S \\
\citet{priyanka2024hsi} & HSI classification; Indian Pines, Pavia, Salinas; PCA/KPCA to 4 & Variational & Amplitude & Classifier on reduced components & Simulator (TFQ), settings n.s. & 8 q; 6 layers & vs a small dense network on the same components: 0.82--0.87 vs 0.75--0.81 (Indian Pines), 0.75--0.86 vs 0.73--0.80 (Pavia), 0.78--0.85 vs 0.77--0.82 (Salinas); single runs. & Repl. \\
\citet{qucnet2026} & Scene classification; AID, UC Merced, NWPU-RESISC45, EuroSAT, AIDER, two smoke datasets & Variational (multi-circuit) & Angle & Bank of circuits between encoder and classifier & Simulator (PennyLane default.qubit) for training; ibm\_torino, ibm\_fez for inference & $16\times4$ q; depth 12 (43 transpiled); 512 shots & With vs without the circuit bank: $+0.5$ to $+3.5$ points on seven datasets (EuroSAT 97.6 vs 96.8\%); hardware inference falls below noiseless simulation. & Abl.; S N \\
\citet{rawal2026quantumfederated} & Dominant object per UAV frame; AU-AIR & Variational & Angle & After gated fusion, before readout & Simulator & 6 q; 4 layers & Across five seeds vs MLP, accuracy 0.452 vs 0.437, F1 0.174 vs 0.263. Majority accuracy is 0.626. & Repl.; S \\
\citet{rybotycki2025xqml} & Pixel-wise change detection; ONERA Sentinel-2 pairs & Variational & Amplitude & Classifier after a classical perceptron & Simulator (PennyLane, noiseless); ibm\_brisbane for inference on 6\% of the test set & 8 q; depth 44 transpiled; 1024 shots & Trained model 0.74 in simulation, about 15 points below a classical network from the literature. After relabelling, both runs used the same untrained layer (weight-loading fault): 56.7\% vs 67.4\% for the same model simulated. & Other; N C \\
\citet{rybotycki2026aqml} & Pixel-wise change detection; ONERA Sentinel-2 pairs, PCA to 4 features per date & Variational (automated search) & Amplitude & Classifier after a shared feature extractor & n.s. & 8 q; 8 parameters (best model) & Best searched circuit 0.743 vs 0.752 for the best MLP (384 parameters) in the same position; averages 0.730 vs 0.728 over 26--41 runs. & Repl.; S C \\
\citet{sebastianelli2022circuit} & Scene classification, 10 classes; EuroSAT (Sentinel-2) & Variational & Angle & Hidden layer of a CNN & Simulator (Qiskit), settings n.s. & 4 q & vs the same CNN with a dense layer in place of the circuit (0.83): 0.92 with a real-amplitudes circuit, 0.84 Bell-type, 0.79 without entanglement; single runs. & Repl.; C \\
\citet{sebastianelli2023hyper} & Volcanic-eruption scene classification (binary); Sentinel-2 patches & Variational & Angle & Layer between the dense layers of a CNN & Simulator (Qiskit), settings n.s. & 8 q, 7 layers selected (2--10 q explored) & F1 0.96 vs 0.62--0.85 for the four classical CNNs tabulated (0.85 and 0.83 for the two CNNs of the dataset paper, with 50 and 5 times more weights; 0.83 AlexNet; 0.62 LeNet-5); five-fold mean; no classical replacement of the circuit. & Other; C \\
\citet{singh2025hybrid} & Binary scene classification (annual crop vs sea/lake); EuroSAT RGB, autoencoder to 8 & Variational & Angle & Classifier on autoencoder latents & Simulator (PennyLane), settings n.s. & 8 q; 6 layers & Accuracy 0.900 vs 0.928 for an RBF SVM on the same latents, AUROC 0.982 vs 0.975; the paper's tables disagree on the parameter-matched MLP (0.867 and 0.939). & Repl. \\
\citet{sun2025qcllnf} & NDVI forecasting to 36 months; 1\,km NDVI, precipitation and temperature over China & Variational (CNN--LSTM) & Angle & Feature stage after Conv1D and LSTM & Simulator (PennyLane), settings n.s. & 8 q & RMSE 0.0710 vs 0.0714 for the same model without the circuit and 0.0722 for the best classical baseline; the authors call the ablation gain modest. & Abl. \\
\citet{volcanicclouds2026} & Volcanic-cloud detection and discrimination; SEVIRI Ash RGB composites & Variational & ZZ feature map & Layer after an AlexNet-type CNN & Simulator (Qiskit, noiseless) & 2, 4 q & F1 0.97 / 1.00 vs 0.95--1.00 for dense replacements of 16--1024 nodes (a 2-node one fails); on the harder task 0.85 / 0.90 with no classical variant reaching 0.90. & Repl. \\
\citet{volcanicthermal2026} & Volcanic thermal-activity classification, 4 classes; Sentinel-2 composites, also tested on Landsat-9 & Variational & ZZ feature map & Layer after an AlexNet-type CNN & Simulator (Qiskit), settings n.s. & 2, 4 q & In-domain F1 0.92 (4 q) vs 0.89 for the best dense replacement; cross-sensor 0.88 (2 q) vs 0.80, but 0.60 for the 4-q model, below eight of nine classical variants. & Repl.; D \\
\citet{wang2025hqsan} & Scene classification; PatternNet, RSI-CB256, RSI-CB128 & Variational (self-attention) & Angle & Processing and self-attention layers after a CNN & Simulator (PennyLane, noise-free) & 4 q; depth 10--14 & 98.1 / 98.6 / 98.5\% vs 94.4--97.4\% for VGG-16 and ViT-B/16 and 98.2--99.6\% for Swin-type models, all as cited; no replacement control. & Other \\
\citet{wang2026queennet} & HSI classification; WHU-Hi-HongHu, Pavia University, Laoyu River & Variational (QueenNet) & Controlled-gate patch encoding & Feature extractor (quantum convolution) & Simulator (TFQ/Cirq), settings n.s. & 12 q; 2 conv. layers & OA 97.03 / 94.49 / 96.05\% vs 96.45 / 92.00 / 95.48\% for the best classical network, with far fewer parameters; single runs. & Other \\
\citet{xu2024cropland} & Cropland (corn) classification per unit area; NDVI and EVI time series, three years & Variational (sliding sub-circuit) & Amplitude & Circuit classifier on the index vector & Simulator (Paddle Quantum), settings n.s. & 5 q & F1 0.911 vs 0.886 (LSTM) in 2020, 0.900 vs 0.921 (1D CNN) in 2021, 0.880 vs 0.762 on the resampled 2022 set; far fewer parameters. & Repl. \\
\citet{zaidenberg2021advantages} & Pairwise binary scene classification; EuroSAT RGB & Variational & Angle ($R_y$) & One quantum node in the second hidden layer of a CNN & Simulator (Qiskit Aer) & One quantum node & Mean accuracy over class pairs 94.7\% vs 93.6\% for the classical counterpart; 5--10 points higher on the pairs hardest for the CNN; single runs. & Repl.; C \\
\citet{zhang2023transfer} & Small-sample scene classification; EuroSAT RGB, AID; pretrained ResNet-34 features & Variational (transfer) & Angle (H then $R_y$) & Classifier head on a pretrained backbone & Simulator (PennyLane), settings n.s. & 4 q; depth 6 & EuroSAT 95.8 / 96.6\% vs GoogLeNet 77.4 / 91.0\% at 10 and 20\% training data; AID level with the best cited model (98.82 vs 98.85\%); no classical head on the same features. & Other \\
\citet{zollner2024representation}; other report \citep{zollner2022classifiers} & Binary and one-vs-rest scene classification; EuroSAT, NWPU-RESISC45; nine reductions to 16 values & Variational & Angle & Classifier on reduced representations & Simulator (TFQ/Cirq) & 16 q (17 with readout); depth 9--39 & vs a 37-parameter dense baseline on the same representations, 5 runs: best hybrid 0.96 vs 0.98 and 0.92 vs 0.96 (EuroSAT pairs), 0.99 vs 0.97 and 0.90 vs 0.89 (RESISC45 pairs); a ten-class one-versus-rest variant reaches a mean overall accuracy above 50\%, with no dense-baseline figure. & Repl.; S C \\
\citet{gawron2020multispectral}$^{\dagger}$ & Land-cover classification of multispectral data & Variational & --- & Classifier & --- & --- & Proof of concept, as stated in the abstract. & n.a. \\
\citet{ghosh2026refkunqnet}$^{\dagger}$ & Optical--SAR change detection & Quantum neural network & --- & Relation tokens before cross-attention & --- & --- & The variational classification is provisional. The abstract specifies neither circuit training nor the first optical--SAR merge. & n.a. \\
\citet{gunasekar2026polsar}$^{\dagger}$ & Vehicle recognition; polarimetric SAR & Variational (graph) & --- & Edge and whole-target circuits & IBM Quantum and simulator & 4 and 6 q; 94 circuit parameters & Frozen model on 20 chips: 75\% accuracy on the device vs 80\% in exact simulation. & n.a. \\
\citet{kashtan2025building}$^{\dagger}$ & Building segmentation in high-resolution aerospace images & Variational (hybrid QCNN) & --- & Hybrid quantum convolutional network & --- & --- & Validation accuracy 0.97 and IoU 0.89; described as effective against U-Net, CNN and FCN, without comparator figures in the abstract. & n.a. \\
\citet{lv2025qscdnet}$^{\dagger}$ & HSI change detection; three public datasets & Variational (dual branch) & --- & Quantum spectral-change branch fused with a CNN branch & --- & --- & Compared with state-of-the-art methods on three datasets; effect of quantum depth analysed. & n.a. \\
\citet{otgonbaatar2022stokes}$^{\dagger}$ & Learning on PolSAR images; Stokes parameters embedded directly as qubit states & Variational (hybrid network) & Natural embedding (polarisation state as qubit state) & Quantum network with a classical layer & IBM Quantum device and simulator & --- & Sections V--VI identify an IBM Armonk result for synthetic data. The authors also report PolSAR classification, but do not assign its scores to a backend. & n.a. \\
\midrule
\rowcolor{tablesum}\multicolumn{9}{l}{\textbf{Philosophy 3 --- quantum as local filter}}\\
\midrule
\citet{chalumuri2021qip} & Scene classification; UC Merced, AID, NWPU-RESISC45 (greyscale rows) & Local filter (fixed) & Amplitude & Row-wise feature extractor before a dense network & Simulator (PennyLane); one 2-q demonstration circuit on ibm\_santiago & 7--9 q & 95.9 / 86.1 / 79.3\% vs ResNet-50 95.7 / 91.8 / 79.4\% as cited, with fewer parameters; comparators not on matched inputs or splits. & Other \\
\citet{chalumuri2022sensors} & Scene classification with quantum data augmentation; UC Merced subsets (greyscale) & Local filter (fixed) with a variational layer & Angle & $2\times2$ block filter for augmentation; hybrid CNN layer & Simulator (PennyLane); augmentation circuit also run on ibm\_santiago & 4 q & CNN test accuracy 76.0\% with quantum vs 68.7\% with classical augmentation; hybrid CNN 85.3--92.1\%; validation accuracy favours the classical CNN at 3--10 classes. & Repl. \\
\citet{dixit2026flood} & Flood change mapping; Ombria (Sentinel-1 + Sentinel-2) & Local filter (trained, attention) & Angle & Quanvolution with cross-attention fusion & Simulator (Qiskit, noise-free) & 1, 2, 4 q & Accuracy 96.9\% vs 95.5\% for the best classical network as tabulated; no classical replacement of the quantum layers. & Other \\
\citet{ghosh2025sounder}; other reports \citep{ghosh2024igarss,ghosh2024m2garss} & Radargram segmentation, bedrock vs noise; MCoRDS-1 and MCoRDS-3 radar sounder & Local filter (fixed) and bottleneck & Angle & Input filter; bottleneck variant & Simulator (Qiskit Aer, 512 shots) & 4 q & Best quantum variant against its classical counterpart over ten experiments (dense layers in place of the bottleneck circuit; for the filter variant, the network without the quantum feature maps): within 1.2 points in four single-site and two pooled-site experiments. Across ice sheets the filter gains 3.6 and 6.1 points at matched depth, the bottleneck 5.7 and 0.3. & Repl.; N D \\
\citet{henderson2021geospatial} & Scene classification, 4 classes; SAT-4, 10,000 four-band $28\times28$ patches & Local filter (fixed, QAOA-structured) & Angle (pixel values as rotation angles) & Quanvolution layer in place of the first convolution and pooling & Rigetti Aspen-7-25Q-B (feature extraction) & 25 q; 5 filters; QAOA $p{=}1$, depth about 40; shots n.s. & vs the same CNN with a convolution and pooling layer in place of the quanvolution layer: both reach about 70\% test accuracy as means of 10 networks, the CNN ahead on average; blocks not processed in the access window are mapped to the nearest processed block. & Repl.; N \\
\citet{hossain2026qmc} & Scene classification; EuroSAT, SAT-6 (bands plus NDVI, EVI and a texture map) & Local filter (trained, band-specific) & Angle & Patch-wise filters, one circuit per band & n.s. & 4--8 q per band circuit & EuroSAT 93.8\% vs 84.5\% for the same model without the circuits; standard CNNs are tabulated at 98.0\%; SAT-6 99.3\%. & Abl. \\
\citet{kashtan2025fusion} & Pixel-level fusion of two WorldView-3 bands & Local filter (fixed, per pixel) & Per-pixel $R_y$ rotations & Per-pixel fusion operator & n.s. & 3, 4 q & Against six classical fusion methods on one band pair: higher gradient and spatial-frequency scores, higher MSE, mixed SSIM and PSNR; no learning involved. & Repl. \\
\citet{lin2025mangrove} & Mangrove mapping; Sentinel-2, 12 bands; training and test scenes in different countries & Local filter (trained) & Angle & Parallel quantum branch (patch and channel filters) & n.s. & 4 q (3 q fusion) & OA 98.95 / 89.33 / 90.12\% vs 97.97 / 85.69 / 86.76\% for the best classical method; with a CNN branch in place of the quantum branch OA is 88.78\%, and 89.34\% for the CNN track alone. & Repl.; D \\
\citet{mahendra2026qcnn} & Land-use classification, 7 classes; LISS-III (Hunsur) & Local filter (trained) & FRQI & Quantum convolution layer in a CNN & Simulator (MATLAB, state vector) & 6 q & OA 96.5$\pm$0.6 vs 90.7$\pm$0.9\% for a CNN (ResNet-18 93.1\%); 30 runs, McNemar $p{=}0.001$. & Other; S N \\
\citet{maity2026qvit} & Flood detection (binary tile classification); SEN12-FLOOD (Sentinel-1 and Sentinel-2 tiles) & Local filter (training n.s.) & Angle & Quanvolution branch parallel to a ViT & Simulator (PennyLane, noiseless) & 4 q & Accuracy 94.5\% vs 84.5\% for the ViT without the quantum branch; no classical branch of equal size is tested. & Abl. \\
\citet{majji2022fusion} & SAR--optical fusion before a CNN classifier; own Sentinel-1/2 pairs & Local filter (fixed, per pixel) & Angle & Per-pixel circuit in an image-fusion pipeline & n.s. & 1, 4 q & CNN test accuracy was 95.4\% with QPT8, 83.9\% with wavelet fusion, 83.8\% with weighted averaging and 82.6\% with raw SAR. No same-placement classical replacement was reported for QPT8. & Other \\
\citet{mauro2024qspeckle} & SAR despeckling; Sentinel-1 GRD with synthetic speckle & Local filter (quanvolution) & Angle & $3\times3$ quanvolution before a residual CNN & n.s. & 9 q & PSNR 21.7 vs 19.2\,dB and SSIM 0.81 vs 0.75 for the same group's CNN filter without the quanvolution stage. & Abl. \\
\citet{miller2023saropt} & Scene classification, 4 classes; SEN1-2 SAR patches & Local filter (random quanvolution) & n.s. & Quanvolution layer before VGG16 or an RNN & Simulator, settings n.s. & 4 q & Test accuracy 0.51--0.59 vs 0.725 for VGG16 without the quanvolution layer; the authors report the quantum variant as lower. & Abl. \\
\citet{miller2024qfusion} & SAR--optical fusion before a VGG16 classifier; SEN1-2 subsets, 4 classes & Local filter (fixed) & n.s. & Fixed circuit on the SAR channel before fusion & Simulator (Qiskit); FakeVigo noise model in one test & 4 q; 2 layers & Mean validation accuracy 86.8\% (best quantum fusion) vs 83.8\% (Brovey); like-for-like fusion rule 75.4 vs 68.8\%; by subset the sign changes (89.1 / 77.5 / 93.8 vs 93.2 / 85.1 / 73.2\%). & Abl.; N \\
\citet{naik2024sar} & SAR target recognition, 10 classes; MSTAR & Local filter (fixed random) & Angle & $2\times2$ quanvolution before a CNN & Simulator (PennyLane, ideal) & 4 q & 0.95$\pm$0.017 (5 runs) vs 0.96$\pm$0.012 (20 runs) for a CNN with a classical convolution in the same position. & Repl.; S \\
\citet{qattunet2025} & Building segmentation; Sentinel-1 over Tunis & Local filter (fixed) & Angle & Quanvolution before an Attention U-Net & n.s. & 9 q; 2 layers & OA 0.934--0.938 vs 0.949 for the classical Attention U-Net, with 2.1M vs 34.8M trainable parameters; no size-matched classical model. & Other \\
\citet{sebastianelli2025quanv4eo} & Scene classification and SAR despeckling; EuroSAT, Sentinel-1 & Local filter (fixed) & n.s. & Input filter (untrained quanvolution) & Simulator (PennyLane), settings n.s. & 16 q; 2 quanvolution layers & vs classical convolution feature maps in the same pipelines: mean accuracy 0.96 vs 0.94 (clustering), 0.91 vs 0.89 (AutoML) and 0.93 vs 0.88 (AutoDL); despeckling PSNR 21.7 vs 19.2\,dB against the earlier CNN filter of the same group, without quanvolution. & Repl.; C \\
\citet{singh2026pseudolabels} & Land-cover pseudo-labels; DFC2020, Sentinel-1 and -2 & Local filter & Angle on patch means & Local filters in encoder and decoder & Simulator & 6 q; 4 layers; $2\times2$ windows & Five classes: OA 0.8314 vs 0.7993, mIoU 0.6434 vs 0.5998 with classical blocks (about 170k vs 2M parameters). & Repl. \\
\citet{kumar2024qip}$^{\dagger}$ & Remote-sensing image classification and segmentation & Local filter (three hybrid CNNs) & --- & Quantum convolution stages & --- & --- & Best hybrid 53.3\% accuracy, 8 points above the classical CNN; the other two hybrids underperform, and U-Net is ahead on segmentation. & n.a. \\
\citet{mauro2025water}$^{\dagger}$ & Turbidity regression for coastal water quality; simulated $\Phi$Sat-2 bands with Copernicus Marine products & Local filter (quanvolution) & --- & Quanvolution preprocessing before a regression model & --- & --- & RMSE 7.3\% lower than the classical baseline with up to 98\% fewer parameters, as stated in the abstract. & n.a. \\
\midrule
\rowcolor{tablesum}\multicolumn{9}{l}{\textbf{Philosophy 4 --- quantum as combinatorial optimiser}}\\
\midrule
\citet{boyda2017treecover} & Tree-cover detection on $8\times8$-pixel squares; NAIP aerial, 4 bands, 1\,m & Combinatorial (QBoost) & QUBO & Optimiser (boosting weights) & D-Wave 2X (training) & 108, 508 var.; 500--2000 anneals & Validation error 9.0\% (108 var.) vs 10.1\% for SA on the original objective and level with SA on the embedded problem; 8.3\% with 508 var. On a held-out tile 16\% (108 var.) and 10.0\% (508 var.). An MLP on the same features is better in validation and worse on that tile. & Repl.; N D \\
\citet{delilbasic2021qsvm} & Binary building classification; SemCity Toulouse, 50 training pixels & Combinatorial (SVM); kernel variant & QUBO; ZZ feature map (circuit variant) & Optimiser (SVM training); kernel & D-Wave Advantage (training); circuit variant on ibmq\_qasm\_simulator & 100 var. ($K{=}2$, $N{=}50$); 8 q circuit & Annealer-trained SVM OA 0.874, F1 0.734 vs 0.876, 0.697 for the classical SVM; the circuit QSVM reaches OA 0.609 on a 225-pixel subset. & Repl.; N C \\
\citet{delilbasic2024binary} & Pixel-wise land cover, binary and 3-class; SemCity Toulouse, ISPRS Potsdam & Combinatorial (SVM) & QUBO & Optimiser (local SVM training) & D-Wave Advantage (training) & 144, 160 var.; 1000 reads & Quantum-trained vs classically trained local SVMs in the same scheme: 89.8 vs 92.4\% and 70.4 vs 69.8\% (binary); within $-6.0$ to $+0.2$ points (3-class). & Repl.; N D C \\
\citet{delilbasic2024qmsvm} & Pixel-wise land cover, 3 classes; SemCity Toulouse, ISPRS Potsdam & Combinatorial (SVM) & QUBO & Optimiser (multiclass SVM training) & D-Wave Advantage (training) & 60 samples per QUBO; 1000 reads & Best accuracy over five runs 0.880 / 0.781 vs 0.912 / 0.856 for a one-vs-one SVM trained on all samples, with a shorter run time; the authors describe the accuracy as comparable, not higher. & Other; S N D C \\
\citet{kashtan2025qaoa} & Fusion of visible and infrared channels; WorldView-3 & Combinatorial (QAOA) & Ising cost Hamiltonian & Optimiser (fusion weights) & n.s. & 6 q (from the circuit figure) & Lowest MSE among nine fusion methods (191.8 vs 192.5 for a CNN) but PSNR and SSIM below wavelet and high-pass fusion. & Other \\
\citet{liu2023annealsvm} & Binary classification on 16 HyperLabelMe benchmark sets (Landsat, MERIS) & Combinatorial (SVM) & QUBO & Optimiser (SVM training) & D-Wave annealing solver (device and settings n.s.) & 50 samples per QUBO & AUROC above the best of sixteen classical algorithms run by the authors on 9 of 16 datasets and below it on 7; most gaps are under 0.02. & Other \\
\citet{misra2024annealsvm} & Cloud detection; INS-2B Nano-MX, one $500\times500$ test image & Combinatorial (SVM) & QUBO & Optimiser (SVM training) & D-Wave Advantage 4.1 (training) & n.s. & OA 0.922 vs 0.885 and F1 0.882 vs 0.837 for a classical SVM on the same $20\times20$ training sample; QUBO size, reads and kernel not reported. & Repl.; N D \\
\citet{otgonbaatar2022coreset}; other report \citep{otgonbaatar2021assembly} & Binary HSI pixel classification on a coreset; Indian Pines, PCA to 2 & Combinatorial (SVM on a coreset) & QUBO & Optimiser (weighted SVM training) & D-Wave annealer (training) & Coresets of 33--125 points; variables n.s. & Same weighted SVM solved classically on the same coreset: identical accuracy on five class pairs (0.70--0.96), 0.92 vs 0.90 on the sixth. & Repl.; N \\
\citet{pasetto2022qsvr}; other report \citep{pasetto2022grsl} & Chlorophyll-concentration regression; SeaBAM, 25 training samples & Combinatorial (SVR) & QUBO & Optimiser (SVR training) & D-Wave Advantage (training) & 150 var. ($2KN$ with $K{=}3$, $N{=}25$) & Test MSE 10.7--11.4 vs 8.4 for the classical SVR with the same kernel and data, mean of 10 runs; the annealer is ahead in single runs only. The letter version, which adds a hybrid solver, describes the results as comparable and in some cases better (abstract). & Repl.; N C \\
\citet{cavallaro2020ensemble}$^{\dagger}$ & Multispectral image classification with ensembles of SVMs & Combinatorial (SVM ensembles) & QUBO & Optimiser (SVM training on disjoint subsets) & D-Wave 2000Q (training) & --- & Weak SVMs are trained on disjoint subsets small enough for the annealer and their solutions fused; code released. & n.a. \\
\citet{otgonbaatar2020sarqa}$^{\dagger}$ & Feature extraction and segmentation of SAR images & Combinatorial (Markov random field) & QUBO & Optimiser (energy minimisation of a Markov random field) & --- & --- & A Markov random field written as an Ising model is minimised by quantum annealing to extract the features used for segmentation. & n.a. \\
\citet{otgonbaatar2021bands}$^{\dagger}$ & Band-subset selection and binary and multilabel classification; Indian Pines (AVIRIS) & Combinatorial (band selection, boosting) & QUBO & Data selection and optimiser (boosted classifiers) & D-Wave annealer & --- & Accuracy reported as on a par with conventional classifiers, better in some instances. & n.a. \\
\midrule
\rowcolor{tablesum}\multicolumn{9}{l}{\textbf{Philosophy 5 --- quantum as generative prior}}\\
\midrule
\citet{defalco2024qldm} & Unconditional image synthesis; EuroSAT RGB (2 classes, $28\times28$) beside MNIST-type sets & Generative (latent diffusion) & Angle & Denoiser of a latent diffusion model & Simulator (PennyLane, noiseless) & 10 q; depth 3--4 & vs a dense denoiser of similar size on the same 10-d latents (EuroSAT): FID 20.1 vs 30.6, KID 0.011 vs 0.018. & Repl. \\
\citet{lin2025hyperking} & HSI restoration (inpainting, mixed noise); AVIRIS $128\times128\times172$, Hyperion & Generative (GAN) & Angle (generator), amplitude (discriminator) & Generator and discriminator cores & Simulator (PennyLane), settings n.s. & 4 q circuits & Mixed-noise PSNR 30.2 vs 27.4\,dB for the best classical method; no classical replacement of the quantum modules. & Other \\
\citet{mauro2026qcdm} & Class-conditioned image synthesis; EuroSAT RGB & Generative (conditioned diffusion) & Angle & Denoiser bottleneck and quanvolution & Simulator (PennyLane/JAX, noiseless) & 12 q & vs the classical U-Net of similar size: FID 2.57 vs 7.22 and KID 0.0008 vs 0.0034, Inception Score lower (1.77 vs 1.88); with the bottleneck circuits alone FID is 7.60. & Repl.; C \\
\citet{sarinsar2026qcbm} & SAR amplitude and InSAR coherence change detection; Capella image pairs & Generative (QCBM, copula) & None (sampler; no data encoding) & Background estimator & IonQ Forte and Forte Enterprise (training and inference) + ideal simulator & 20--22 q; 50 one- and 28 two-qubit gates; 5000 shots & Max. F1 0.32 on the device and 0.41 simulated vs 0.16 and 0.24 for two classical estimators on sparse data; level on Gaussianised SAR (0.54--0.56) and InSAR (0.66). & Repl.; S N D \\
\citet{hsu2024hyperqueenmf}$^{\dagger}$ & Single-image HSI super-resolution & Generative (restoration core) & --- & Multi-scale restoration core & --- & --- & Multi-scale quantum feature fusion on the HyperQUEEN design; feasibility claim. & n.a. \\
\citet{lin2023hyperqueen}$^{\dagger}$ & Blind HSI restoration & Generative (restoration core) & --- & Restoration core & --- & --- & Feasibility demonstration; the authors state that they do not aim at state-of-the-art results. & n.a. \\
\citet{lin2024qal}$^{\dagger}$ & Adversarial learning for HSI processing & Generative (adversarial) & --- & Generator and quantum discriminator & --- & --- & Qubit budget and measurement collapse treated as the design constraints; feasibility claim. & n.a. \\
\midrule
\rowcolor{tablesum}\multicolumn{9}{l}{\textbf{Philosophy 6 --- quantum as training objective}}\\
\midrule
\citet{hossain2026hqjepa} & Cross-modal self-supervised pretraining; BigEarthNet Sentinel-1/2, GEO-Bench downstream tasks & Objective (SWAP-test fidelity) & Angle & Training objective & Simulator (PennyLane) & 11 q & Above its own ablation without the quantum loss on every downstream task (69.9 vs 68.6, 61.9 vs 60.0, 85.8 vs 84.0 when fine-tuned); best of the tabulated foundation models on 3 of 6 tasks; no classical similarity is substituted for the quantum loss. & Abl. \\
\pagebreak
\midrule
\rowcolor{tablesum}\multicolumn{9}{l}{\textbf{Contextual entries, not counted among the reviewed studies (Section~\ref{sec:selection}): method origin, adjacent problems, non-EO data, and quantum-inspired classical methods}}\\
\midrule
\citet{henderson2020quanvolution} & Generic imagery & Method origin & --- & Local filter & Simulator & --- & Method origin: quanvolution on generic imagery, cited for the design. & --- \\
\citet{piatkowski2022bundle} & Bundle adjustment; satellite image series & Adjacent EO geometry & --- & Combinatorial & D-Wave Advantage, IBM Falcon + simulation & --- & Keypoint-extraction QUBOs on $8\times8$ patches on the annealer return worse energies than simulated and digital annealing on all ten instances; a quantum kernel on the gate device is shown qualitatively. & --- \\
\citet{qsoofield2026} & Sensor planning; capability records & Adjacent EO operations & --- & Grover search & Simulator (noise-free, 1024 shots) & --- & 23-qubit encoding of sensor capabilities queried by Grover search; the classical method is compared by complexity only. & --- \\
\citet{meyer2024cognitive} & Spotlight-beam steering for ship detection; Sentinel-1 scenes & Adjacent EO operations & --- & Variational (reinforcement learning) & n.s. & --- & Concept paper: a variational circuit with three qubits per candidate ship as the policy of a reinforcement learner; no results are reported. & --- \\
\citet{mazur2025annealseg} & HSI segmentation; forensic scenes & Not EO data & --- & Annealer-sampled RBM & D-Wave Advantage (training) & --- & RBM trained by QA vs contrastive divergence and SA: adjusted Rand 0.31 vs 0.16, 0.18; homogeneity 0.51 vs 0.49, 0.51. & --- \\
\citet{martinez2026radar} & Aircraft radar-echo classification & Not EO data & --- & Variational & Simulator (Qiskit Aer) & --- & Accuracy 60\% vs about 65\% (SVM), 70\% (small MLP) and 89\% (random forest) on the same six features; the authors report the quantum model as lower. & --- \\
\citet{quasar2026} & RF fingerprinting of SAR satellites & Not EO data & --- & Variational & Simulator (PennyLane) & --- & 8-q circuit in a skip branch: accuracy 0.969 vs 0.894 for the same CNN without it, 25 seeds. & --- \\
\citet{otgonbaatar2023tensor} & Compression of HSI cubes; Indian Pines, Pavia & Quantum-inspired & --- & Tensor decomposition & Classical & --- & Compression ratios 60--140 at $R^2$ 0.945--0.996; no quantum circuit. & --- \\
\citet{qiemamba2025} & HSI--LiDAR classification; Houston2013, MUUFL, Augsburg & Quantum-inspired & --- & Complex-valued state-space fusion & Classical & --- & OA 99.6 / 96.3 / 96.3\% reported; evidence about inductive bias, not about quantum hardware (abstract). & --- \\
\citet{zhou2026superpixel} & Unsupervised land-cover classification; Landsat-8 & Quantum-inspired & --- & Entanglement-coefficient clustering & Classical & --- & OA 90.6--93.9\%, above $k$-means and ISODATA and below SVM and maximum likelihood. & --- \\
\end{longtable}
}
\end{landscape}
\ifqmltwocol\twocolumn\fi

{
\footnotesize
\setlength{\bibsep}{1pt plus 0.3pt}

}

\end{document}